\documentclass[11pt,letterpaper]{article}
\usepackage[margin=1.03in,top=1.03in,bottom=1.04in,headheight=15pt,headsep=14pt,footskip=28pt]{geometry}
\usepackage[T1]{fontenc}
\usepackage[utf8]{inputenc}
\usepackage{amsmath,amsthm,amssymb}
\usepackage{mathpazo}
\usepackage[scaled=.91]{helvet}
\usepackage{microtype,graphicx,booktabs,xcolor,array,caption,fancyhdr,titlesec,enumitem}
\usepackage[authoryear,round,sort]{natbib}
\usepackage{tikz}
\usepackage[unicode]{hyperref}

\definecolor{ink}{HTML}{182D40}
\definecolor{accent}{HTML}{006B63}
\definecolor{muted}{HTML}{52687B}
\hypersetup{colorlinks=true,citecolor=accent,linkcolor=accent,urlcolor=accent,
pdftitle={Visibility Patterns as a Source of Identifiability in Causal Representation Learning},
pdfsubject={Causal representation learning with known measurement access},
pdfauthor={Shang Gao, Bernhard Sick},
pdfkeywords={causal representation learning, identifiability, partial observability, innovation analysis}}

\newcommand{\dd}{\mathop{}\!d}
\newcommand{\R}{\mathbb R}
\newcommand{\E}{\mathbb E}
\newcommand{\cov}{\operatorname{Cov}}
\newcommand{\diag}{\operatorname{diag}}
\newcommand{\Var}{\operatorname{Var}}
\newcommand{\np}{\ensuremath{N^{\prime}}}
\newcommand{\rsmall}{\small\renewcommand{\arraystretch}{1.12}}
\newcommand{\na}{\textemdash}

\newcommand{\loss}{\mathcal L}
\newcommand{\weaker}{R^2_{\mathrm{axis}}}
\newcommand{\joint}{R^2_{\mathrm{pair}}}
\newcommand{\ind}{\mathbf{1}}
\newcommand{\teal}[1]{\textcolor{accent}{#1}}
\titleformat{\section}{\sffamily\bfseries\Large\color{ink}}{\teal{\thesection}}{.65em}{}
\titleformat{\subsection}{\sffamily\bfseries\large\color{ink}}{\thesubsection}{.65em}{}
\ExplSyntaxOn
\NewDocumentCommand{\RunInHeading}{m}{#1\regex_match:nnF{[?!.]\s*\Z}{#1}{.}}
\ExplSyntaxOff
\titleformat{\paragraph}[runin]{\bfseries\color{ink}}{}{0pt}{\RunInHeading}
\titlespacing*{\section}{0pt}{13pt plus 3pt minus 3pt}{6pt}
\titlespacing*{\subsection}{0pt}{10pt plus 2pt minus 2pt}{4pt}
\titlespacing*{\paragraph}{0pt}{6pt plus 1pt minus 1pt}{.55em}
\newtheorem{theorem}{Theorem}
\newtheorem{proposition}[theorem]{Proposition}
\newtheorem{corollary}[theorem]{Corollary}

\setlist{itemsep=2pt,topsep=3pt,parsep=0pt,leftmargin=1.7em}

\title{Visibility Patterns as a Source of Identifiability\\[3pt]in Causal Representation Learning}
\author{Shang Gao and Bernhard Sick}
\date{}
\makeatletter
\renewcommand{\maketitle}{%
  \thispagestyle{plain}
  \begingroup\centering
  {\fontsize{20.5}{24.3}\selectfont\bfseries\color{ink}
   \@title\par}
  \vskip 10pt
  {\large\@author\par}
  \vskip 2pt
  {\sffamily\small\color{muted}University of Kassel, Germany\par}
  \endgroup\vskip 10pt}
\makeatother
\renewenvironment{abstract}
 {\begin{list}{}{\leftmargin=.18in\rightmargin=.18in\topsep=3pt}\item\small\textbf{Abstract.}\enspace\ignorespaces}
 {\end{list}}
\begin{document}
\maketitle
\begin{abstract}
Partial observability can make a system's current state harder to estimate. Yet the pattern of partial observations can help identify the causal factors that make up that state. We show that changing which factors are measured together can make them individually identifiable even when each factor is measured just as often as before.
We study a class of nonlinear systems in which each channel measures a known subset of factors. The channels sometimes cover the full state, and the noise terms are independent Gaussians given their scales. We characterize exactly which changes of coordinates preserve the distribution of two consecutive records. After normalization, factors can rotate freely within a group precisely when the same channels measure them and their noise variances agree at each step.
Our method groups coordinates using paired observations, then uses one-step prediction errors to choose axes within each group. In Crossing-R, we use an instance mask to erase the cyclist from an image and train the decoder to reconstruct the result with the cyclist's coordinates masked. This concentrates speed information in the cyclist's group. We test speed edits separately in numerical simulations with linear dynamics. With either speed shocks or a speed-only sensor, axis selection reduces the median unintended change in other factors at the instant of the edit by about 85\%. Across five Voronoi systems, changing which factors two images share at a fixed measurement budget raises median single-coordinate $R^2$ from 0.868 to 0.984, with little change in full-code $R^2$.
\end{abstract}

\section{Introduction}
A cyclist passes behind a truck while a traffic light remains in view. The occlusion makes it harder to tell where the bicycle is. Yet knowing that the cyclist disappeared while the light stayed visible gives us a clue about how to represent the scene.

We turn this clue into a training signal using two views of the same instant. We use an instance mask to erase the cyclist from a clear image, then ask the decoder to reconstruct this second view from the original code with the cyclist's coordinates masked. The remaining coordinates must still explain the traffic light and the rest of the scene.

In causal representation learning, intervention targets \citep{citris} and actions \citep{biscuit} can help identify factors by revealing how a system changes. Here we vary what we can observe while the state stays fixed. We know \emph{which factors each channel measures}, but neither their values nor how the channel mixes them.

How far can visibility take us? A mask distinguishes the cyclist from the light, but speed and position disappear together. Suppose an encoder stores speed $v$ and a mixture $p+cv$ of position and speed. A decoder can recover both quantities exactly. Yet increasing the first coordinate by $\delta$ while holding the second fixed shifts the bicycle's starting position by $-c\delta$. A faster cyclist should travel farther over the next second while starting from the same place.

\begin{figure}[!ht]
\centering\includegraphics[width=.83\linewidth]{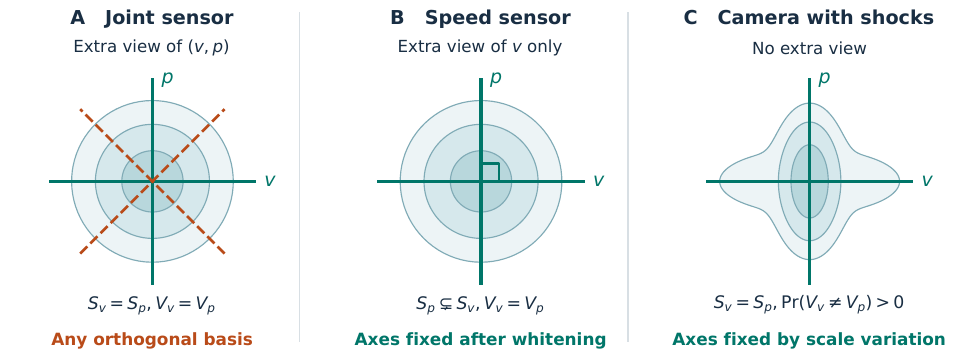}
\caption{\textbf{Separating a cyclist's speed and position.} Contours show whitened innovations. \textbf{A} Joint measurements leave the axes free to rotate when the variance profiles coincide. \textbf{B} Measuring speed separately fixes one direction. \textbf{C} Even with joint visibility, a variance shock to speed alone distinguishes the axes.}
\label{fig:idea}
\end{figure}

A separate speed measurement singles out $v$ but still allows $p+cv$. To recover $c$, consider the parts of speed and position that the preceding state cannot predict, their \emph{innovations}. With an exact mean predictor and uncorrelated innovations, regressing the prediction error for $p+cv$ on the error for $v$ gives $c$. Even if every channel measures both factors together, shocks that make speed alone more variable can reveal its direction (Figure~\ref{fig:idea}).
\clearpage

In a two-variable simulation, we allocate 11,520 extra readings to speed alone or to two mixtures of speed and position half as often. Under Gaussian innovations, the second design admits a $45^\circ$ rotation that reproduces every reading after transforming the sensors and dynamics. Measuring speed alone rules out this rotation.

\paragraph{Contributions}
We characterize exactly which factors can still mix when two models in our class agree on the distribution of consecutive records. Within the region where all factors can be observed, normalization leaves only rotations among factors with identical visibility and innovation variance profiles, up to translation and relabeling. We construct an equivalent model for every such rotation. Guided by this result, we learn groups from paired observations and use prediction errors to select coordinates within groups. We test the resulting coordinates through speed edits in simulation and controlled changes to the information shared across images.

\section{Related work}
\paragraph{Partial measurements}
Multiple views can identify shared content up to a smooth bijection \citep{yaoview}. We ask when this content separates into individual factors and when dynamics also identify a private factor. Other methods infer changes across pairs \citep{weakpairs} or exploit sparsity under unknown masks \citep{xu}. We combine known measurement structure \citep{moran,moriokagroup,huang,lachapelle} with symmetries of the innovation law \citep{xi}.

\paragraph{Dynamics and access}
\citet{hasan} obtain identification up to isometry for a discretized diffusion. \citet[Theorem~2]{tolle} derive affine identification for smooth injective emissions and Gaussian transitions. Their masking result \citep[Proposition~7]{tolle} requires each mask and each pairwise intersection to distinguish the full state. Here a partial channel need only distinguish the factors it measures, given one common full view. Hidden factors continue to evolve here, whereas intermittent processes allow them to become inactive \citep{li}.

\paragraph{Sources of variation}
Changing variances can identify structural shocks \citep{rigobon,lut,hyv}. Nonlinear ICA exploits time segments \citep{tcl}, structured dependence \citep{snica} or innovations \citep{iia,tdrl,caring}. \citet{tco} maintain a given representation under uncertain access. We use known access patterns to learn the representation itself.
\clearpage

\section{Identification from consecutive records}\label{sec:theory}
Two models can assign different states to the same observations. To find out when the data distinguish them, we compare the distributions they assign to two consecutive records. Each record includes which channels reported, since the state itself can affect whether a measurement arrives.

\subsection{State, measurements and access}
Let $Z$ have full support on $\R^d$ and write $Z^+$ for its successor. In each model the transition has a continuous, possibly nonlinear and many-to-one mean $F$,
\begin{align}
 Z^+ &= F(Z)+\epsilon, \qquad \epsilon\perp Z, \label{eq:dyn}\\
 \epsilon\mid H &\sim \mathcal N(0,\diag(V_1(H),\ldots,V_d(H))),\qquad
 0<c_-\le V_i(H)\le c_+<\infty,\quad \E V_i=1 . \label{eq:gsm}
\end{align}
The innovation $\epsilon$ is the part of the next state that $F(Z)$ cannot predict. Given $H$, its coordinates are independent Gaussians with variances $V_i(H)$. We set $\E V_i=1$ to fix units. Two factors may experience large shocks equally often. Their variance profiles agree only if their variances coincide almost surely \emph{on the same draw} of $H$.

\paragraph{Measurement channels}
A mode $m$ lists the active channels $j\in J_m$. Each can return a vector, and the record $O=(M,X)$ gives both the mode and the readings,
\begin{equation}
 \Pr(M=m\mid Z=z)=w_m(z),\qquad
 X=G_m(z)=\big(g_{mj}(P_{mj}z)\big)_{j\in J_m}\quad\text{if }M=m .
 \label{eq:access}
\end{equation}
The known diagonal zero--one projection $P_{mj}$ specifies which factors a channel measures. Its unknown readout is continuous and injective on those coordinates. Each of the finitely many modes has an unknown continuous probability $w_m$ that is positive on a nonempty open set. At each step the same rule uses the current state and a fresh draw independent of the state process.

The \emph{visibility signature} $S_i=\{(m,j):(P_{mj})_{ii}=1\}$ lists the channels that measure factor $i$ in each mode. Two sensors can report at the same times yet distinguish factors by measuring different subsets.

\paragraph{A common full view}
Both models use the same dimension and labeled projections. Tildes denote the second model. In one mode $\star$, the active channels together cover every factor. We call this a \emph{full view}. On $D=\{z:w_\star(z)>0\}$ and $\widetilde D$ the two full readouts are homeomorphisms onto the same image. Matching the same full record gives a map $h=\widetilde G_\star^{-1}G_\star$ on $D$. We require that
\begin{equation}
 D\cap F(D)\ \text{contains a nonempty open ball}. \label{eq:overlap}
\end{equation}
This overlap lets us vary the predicted mean within a region where full records are possible. For $D=\R^d$, it suffices that $F$ is $C^1$ with full rank at one point. For example, $F(u,v)=(u^2,v+\sin u)$ maps $(u,v)$ and $(-u,v+2\sin u)$ to the same mean, yet its image contains the open right half-plane.

\subsection{The remaining changes of coordinates}
A pair can rotate freely only if no channel separates its members and their normalized variances coincide under the same shocks. These two tests define the blocks of $\mathcal B$,
\begin{equation}
 i\sim j\quad\Longleftrightarrow\quad S_i=S_j
 \quad\text{and}\quad \Pr\{V_i(H)=V_j(H)\}=1 .
 \label{eq:partition}
\end{equation}

\newpage
\begin{theorem}[Identification from adjacent records]\label{thm:main}
Under the assumptions above, suppose the two models give the same joint distribution of $(O,O^+)$, including the mode probabilities. There is an affine map $\Psi z=Tz+b$ such that
\begin{equation}
 h(z)=\Psi z\ (z\in D),\quad
 \widetilde F(\Psi z)=\Psi(F(z))\ (z\in\overline D),\quad
 \widetilde\epsilon\ \stackrel{d}{=}\ T\epsilon. \label{eq:affinity}
\end{equation}
For every mode, $\widetilde w_m(\Psi z)=w_m(z)$ everywhere and $\widetilde G_m(\Psi z)=G_m(z)$ wherever $w_m(z)>0$. The attainable linear parts are precisely
\begin{equation}
 \boxed{\displaystyle T=\Pi\!\left(\bigoplus_{B\in\mathcal B}Q_B\right),\qquad Q_B\in O(|B|).}
 \label{eq:answer}
\end{equation}
Here $\Pi$ relabels coordinates within signatures and carries their variance profiles with them. Conversely, every such $T$ and every translation admit a model in this class giving identical records, sample by sample.
\end{theorem}

Equation~\eqref{eq:answer} gives a test for any pair. A channel that measures just one member rules out a continuous rotation between them. So does a difference in their variance profiles. If neither distinction exists, every rotation of the pair gives an observationally equivalent model.

A singleton block fixes a direction up to sign and admissible relabeling. A block of size $k$ retains $k(k-1)/2$ continuous degrees of freedom. Splitting a block of size $r+s$ into two of sizes $r$ and $s$ removes $rs$ of them. Physical names and coordinate origins require calibration.

\begin{corollary}[Linear dynamics]\label{cor:linear}
If $F(z)=Az$ and $\widetilde F(z)=\widetilde A z$ with invertible matrices, then $\widetilde A=TAT^{-1}$ and $\widetilde A b=b$. In particular $b=0$ for stable dynamics. The law of the entire latent pair is determined up to the same affine change.
\end{corollary}
For nonlinear means the extent of the full view matters. If $D$ is dense, continuity extends~\eqref{eq:affinity} to the whole space. Otherwise even smooth stationary systems can agree on every observed pair and differ in their dynamics outside $\overline D$ (Appendix~\ref{app:past}).

\subsection{Proof outline}
Let $p$ and $q$ be the two innovation densities. Given a full record $G_\star(x)$, the density of the next state $y$ together with the event that it is fully observed is $w_\star(y)p(y-F(x))$. Its integral gives the probability of receiving another full record. Keeping this mass, we compare the same successor record under two predecessors $x,x_0\in D$. The ratio of their measures agrees in both models,
\begin{equation}
 \frac{p(y-F(x))}{p(y-F(x_0))}
 =
 \frac{q(h(y)-\widetilde F(h(x)))}{q(h(y)-\widetilde F(h(x_0)))},
 \qquad y\in D . \label{eq:ratio}
\end{equation}
The access weight $w_\star(y)$ cancels because it depends only on the candidate successor. Conditioning on both views being full would divide each measure by a selection probability that can vary with the predecessor, leaving an unknown factor in the ratio (Appendix~\ref{app:selection}).

Fix $y$ in the overlap in~\eqref{eq:overlap} and vary the predicted mean. The numerator peaks when the mean reaches $y$, so the two models must match the locations of these peaks. Their curvature defines a distance that $h$ preserves locally, forcing it to be affine on a ball. Analyticity of the innovation densities in their centers extends the same map to every component of $D$. Deconvolution then recovers the partial channels. The argument in Appendix~\ref{app:identification} uses neither derivatives of $h$ nor an inverse for $F$.

\newpage
\paragraph{Restricting the linear part}
Within an open region where a channel with projector $P$ can report, varying the hidden coordinates leaves its reading unchanged. Injectivity in the second model therefore forces $PT(I-P)=0$. For a candidate linear code $Bz$, the same argument characterizes exactly which mixtures each channel allows,
\begin{align}
 PBz&=r_P(Pz)\quad\text{on a nonempty open set for each channel}, \label{eq:readable}\\
 \Longleftrightarrow\quad PB(I-P)&=0\ \text{for all channels}
 \quad\Longleftrightarrow\quad \big[B_{ij}\ne0\ \Rightarrow\ S_i\subseteq S_j\big]\ \text{for all }i,j . \label{eq:zero}
\end{align}
Thus a coordinate can draw on another factor only if every channel that sees the first also sees the second. Normalizing both innovation covariances gives $TT^\top=I$, so signature inclusion becomes equality. Within one signature, rotating a pair by $45^\circ$ reduces the contrast $C_a(e)=\sum_i\E\cos(a e_i)$ by
\begin{equation}
 C_a(\epsilon)-C_a(R_{\pi/4}\epsilon)
 =\E\!\left[\left(e^{-a^2 V_1/4}-e^{-a^2 V_2/4}\right)^2\right] .
 \label{eq:gap}
\end{equation}
Both rotated conditional variances equal $(V_1+V_2)/2$. For $a\ne0$ the drop is positive precisely when the profiles differ, though it can be arbitrarily small. Convexity gives the same ordering for any rotation, so applying it to $T$ and its inverse forces equality. Within each surviving block we can absorb every rotation into the readouts, access probabilities and transition.

\subsection{Measurement design and physical interventions}
A camera paired with a speed-only sensor gives $S_p\subsetneq S_v$, so~\eqref{eq:zero} permits $v'=a v$ and $p'=b p+c v$ with $ab\ne0$. Uncorrelated innovations in both systems require $ac\Var(\epsilon_v)=0$ and hence $c=0$. If the second device also measures the pair jointly, the signatures coincide and a variance shock to speed can still distinguish the directions by~\eqref{eq:gap}.

\begin{table}[!ht]
\caption{\textbf{Ambiguity for an isolated pair after innovation whitening.} A speed-only channel distinguishes the two factors even when their innovation variances agree.}
\label{tab:sensor-ambiguity}
\centering\begingroup\small
\renewcommand{\arraystretch}{1.17}
\begin{tabular*}{\linewidth}{@{\extracolsep{\fill}}lll@{}}
\toprule
Measurements of $(v,p)$ & Normalized variance profiles & Remaining ambiguity\\
\midrule
Always together & Equal & Any orthogonal map\\
Always together & Different & Signs and relabeling\\
Speed also measured alone & Either & Signs\\
\bottomrule
\end{tabular*}
\endgroup
\end{table}
Additional factors that share both a signature and a variance profile enlarge the corresponding block in Table~\ref{tab:sensor-ambiguity}.

\paragraph{Persistent outages}
An external schedule can produce arbitrarily long outages. If the mode pair is independent of the latent pair and the full mode can precede every mode, including itself, with positive probability, conditioning on these pairs preserves the transition law. The same ambiguity then holds under the remaining assumptions with $D=\R^d$, even if the schedule has memory (Appendix~\ref{app:schedule}).

\paragraph{Physical interventions}
In the simulator each row of~\eqref{eq:dyn} is a structural assignment. We replace the speed assignment at one instant and keep all other assignments and future noise draws fixed. In a rotated basis this edit can require changing both coordinates. When both bases explain the records, choosing the intended intervention requires further information. Section~\ref{sec:edits} tests this ambiguity directly.

\clearpage
\section{Learning groups and selecting coordinates}\label{sec:method}
\begin{figure}[!ht]
\centering
\includegraphics[width=\linewidth]{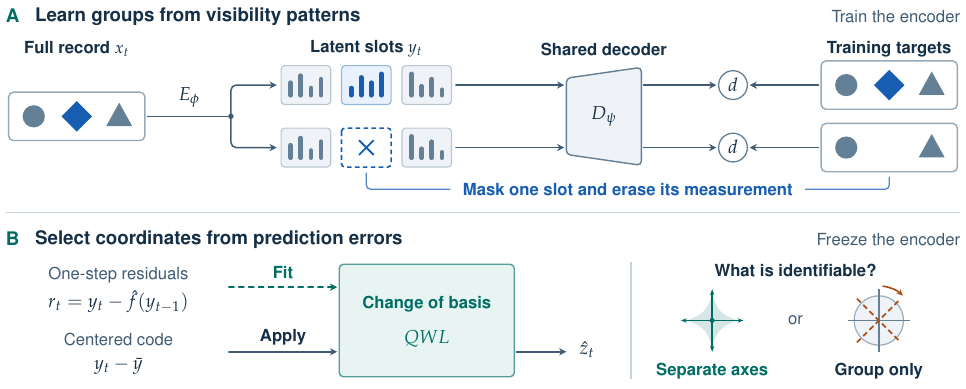}
\caption{\textbf{From visibility to coordinates.}
\textbf{A} Mask the blue slot and train the same decoder to reconstruct the record with the blue measurement removed.
\textbf{B}~Predict from the full code, then use the errors to choose axes within each group. For equal signatures in Table~\ref{tab:worlds}, the rank test~\eqref{eq:rank} determines whether to report axes or a group.}
\label{fig:method}
\end{figure}

A traffic light can help predict a cyclist's speed even when separate sensors measure the two. We therefore let the predictor use the full code. To find individual factors, we restrict the search for rotations to coordinates that the sensors cannot distinguish (Figure~\ref{fig:method}).

\subsection{Training with visible records}
The encoder $y_t=E_\phi(x_t)$ assigns a group of coordinates, or \emph{slot}, to each measurement group. A slot may have more coordinates than factors. The access pattern $m$ determines which slots $M_m$ passes to the decoder and which readings enter the loss.

At a naturally complete training window, we remove one eligible group $o$ to create a record $x_t^{-o}$ of the same state. We omit a sensor or replace a masked object with background estimated from training images (Section~\ref{sec:vision}). We encode $x_t$ once, suppress slot $o$ with $M_{-o}$ and train the same decoder $D_\psi$ to reconstruct the second record with loss $d$,
\begin{equation}
 \loss_{\rm erase}
 =\E_{t,o}\big[d(D_\psi(M_{-o}E_\phi(x_t)),x_t^{-o})\big].
 \label{eq:erase}
\end{equation}

The remaining slots must explain all retained measurements. We test this correspondence by shuffling which slot we suppress while keeping the targets fixed (Section~\ref{sec:correspondence}). Erasing a measurement leaves the physical trajectory intact. Section~\ref{sec:transfer} adapts the loss to image pairs that share a subset of factor values.

For numerical data we reconstruct each partial target twice, from its own code and from the masked complete code. The objective is
\begin{equation}
 \loss_{\rm enc}=\loss_{\rm obs}+\loss_{\rm pair}
              +0.2\,\loss_{\rm pred}+0.1\,\loss_{\rm scale}.
 \label{eq:loss}
\end{equation}
Here $\loss_{\rm obs}$ reconstructs observed readings and $\loss_{\rm pair}$ uses~\eqref{eq:erase}. The squared error of an affine predictor on valid successors of complete records also trains the encoder. The scale term regularizes the code covariance. Theorem~\ref{thm:main} instead normalizes the innovation covariance, which we estimate after freezing the encoder.

\subsection{Selecting a basis with the encoder frozen}\label{sec:frozenmap}
Speed and position can be correlated for physical reasons. To isolate mixing introduced by the encoder, we refit the affine predictor $\hat f$ on consecutive complete training windows and center its residuals \mbox{$r_t=y_t-\hat f(y_{t-1})$}.

\paragraph{Removing a shear}
Consider an isolated pair with an invertible linear code satisfying~\eqref{eq:zero} with $S_2\subsetneq S_1$. After rescaling, $y_1=z_1$ and $y_2=z_2+cz_1$. With an exact conditional mean predictor, $r_1=\epsilon_1$ and $r_2=\epsilon_2+c\epsilon_1$. Uncorrelated innovations give the two regression slopes
\[
  \underbrace{\frac{\cov(y_2,y_1)}{\Var(y_1)}}_{\text{state slope}}
    = c + \frac{\cov(z_2,z_1)}{\Var(z_1)}
  \qquad\qquad
  \underbrace{\frac{\cov(r_2,r_1)}{\Var(r_1)}}_{\text{residual slope}}
    = c .
\]
Regressing the states would remove some physical dependence along with the mixing. Regressing the prediction errors isolates $c$, so we can recover $z_2=y_2-cy_1$.

\paragraph{Projection and whitening}
For several factors, a linear map $L$ removes mixing across nested signatures. We then whiten residuals within each signature block using $W$ and choose a rotation $Q$ there. For a block $I$ with signature $S_I$, let $J=\{j:S_I\subsetneq S_j\}$. If $J$ is nonempty, we estimate
\begin{equation}
 r_I^\perp=r_I-\cov(r_I,r_J)\cov(r_J)^{-1}r_J .
 \label{eq:partial}
\end{equation}
Otherwise $r_I^\perp=r_I$. We apply $L$ within the supplied object groups, which gives the full projection when all relevant mixing occurs within groups. We use symmetric whitening for multidimensional blocks.

\begin{proposition}[Population justification]\label{prop:ols}
Suppose the centered code is $y=Bz$ with $B$ invertible and satisfying~\eqref{eq:zero}. Assume the sampled transitions preserve the conditional mean and unit innovation covariance. With the full set $J$ and the exact mean predictor, the residual in~\eqref{eq:partial} is $B_{II}\epsilon_I$. Whitening it leaves an orthogonal image of $\epsilon_I$.
\end{proposition}
\begin{proof}
Ordering signatures by inclusion gives a block triangular matrix with invertible diagonal blocks. The set $J$ is closed under taking supersets, hence $r_J=B_{JJ}\epsilon_J$ with $B_{JJ}$ invertible. Also $r_I=B_{II}\epsilon_I+B_{IJ}\epsilon_J$. As $\cov(\epsilon)=I$, the second term is precisely the population linear projection onto $r_J$. The covariance of the remainder is $B_{II}B_{II}^\top$, giving the result.
\end{proof}

\paragraph{Rotation $Q$}
Within a signature, distinct variance profiles can still distinguish directions (Figure~\ref{fig:idea}C). For each whitened block $u_t$, we use the Student negative log density $\ell_\theta$ to choose an orthogonal $Q$ by minimizing
\begin{equation}
 \widehat F(Q)=\sum_i \min_{\theta_i\in\Theta}
       \frac1n\sum_{t=1}^n\ell_{\theta_i}((Qu_t)_i).
 \label{eq:student}
\end{equation}
If sampling preserves the innovation law and $u=O\epsilon$ for an orthogonal $O$ within signatures, every global population minimizer has $QO$ of the form~\eqref{eq:answer} (Appendix~\ref{app:student}). We fit the degrees of freedom in $[2.05,1000]$ per standardized axis and refine a $0.5^\circ$ grid search for pairs. For larger blocks we stop after 20 Jacobi sweeps or when all angle updates fall below $0.1^\circ$. We apply $\hat z_t=QWL(y_t-\bar y)$ with training mean $\bar y$ to every evaluation trajectory.

\paragraph{Directional evidence}
Even isotropic innovations yield a fitted basis. To assess whether the data favor it, we compare its held-out Student loss with that of a further $45^\circ$ rotation, fitting nuisance parameters on training residuals. Let $D$ be the rotated minus selected loss per transition, aggregated by the median over two initializations per world. With scores $D_b^0$ from 19 Gaussian calibration worlds, we compute
\begin{equation}
 p_{\rm rank}=\frac{1+\sum_{b=1}^{19}\ind\{D_b^0\ge D\}}{20}.
 \label{eq:rank}
\end{equation}
For the simulations with calibrated null distributions, we report directional evidence if $p_{\rm rank}\le .10$ and otherwise retain the group. This interpretation requires exchangeability with the calibration worlds under the null. Section~\ref{sec:worlds} compares two calibration designs. For nested signatures, second moments already determine the shear.

\subsection{Prediction errors and physical innovations}\label{sec:bridge}
Theorem~\ref{thm:main} compares models of the observations. Our learner works with residuals, which can reflect either a physical shock or a predictable change the model missed. We now give a condition under which these residuals recover the physical innovations up to a linear map.

Consider the invertible linear dynamics of Corollary~\ref{cor:linear} under the unselected transition law. Write $Y=h_{\rm enc}(Z)$ for the code a fixed full view would produce at any state and use the same map at both times. For an affine predictor $CY+b$, define $R=Y^+-CY-b$.
Suppose $A$ is stable, $Z$ has finite second moment and $h_{\rm enc}$ is continuous with at most linear growth. Proposition~\ref{prop:mean} then gives
\begin{equation}
 \E[R\mid Z]=\E R
 \quad\Longrightarrow\quad
 h_{\rm enc}(z)=Bz+e,\qquad R-\E R=B\epsilon .
 \label{eq:bridge}
\end{equation}
In words, even an observer who knows the entire preceding state could improve the mean prediction only by adding a constant. The code can still lose information. If state and code have equal dimension and the code covariance is nonsingular, $B$ is invertible. Compatibility with the channels in~\eqref{eq:zero} remains a separate requirement.

For an affine encoder $h_{\rm enc}(z)=Bz+e$, direct expansion gives
\[
 R=B\epsilon+(BA-CB)Z+(I-C)e-b .
\]
Any mismatch between $BA$ and $CB$ leaves part of the preceding state in the residual. Equation~\eqref{eq:bridge} goes further by deriving the affine form of the encoder from the conditional mean.

The premise makes the span of the code coordinates and constants invariant under prediction. Smoothing by innovations and contraction then force a polynomial code, whose linear growth limits its degree to one.

A least-squares fit makes residuals orthogonal to the regressors, a weaker condition than~\eqref{eq:bridge}. For standard Gaussian $Z$ and $R=Z^2-1$, the linear regression slope vanishes even though $Z$ determines $R$ exactly. Appendix~\ref{app:rigidity} gives a nonlinear mixing with unchanged prediction loss and a separate sufficient condition based on residual independence for an invertible encoder.

We examine the conditional mean using a Gaussian kernel on the preceding physical state and a linear kernel on the residual (Appendix~\ref{app:frozencheck}). To measure how much temporal order contributes to selecting a basis, we also repeat selection on the same frozen codes with predecessors taken from other trajectories.
\clearpage

\section{Separating a cyclist's speed and position}\label{sec:num}
\subsection{Joint readout and individual coordinates}
A high readout score tells us that a coordinate predicts a chosen label. Identifiability asks whether another system could produce the same observations with different axes. Our simulator lets us test both and examine the effect of editing one coordinate.

The six factors are a traffic light $s$, a cyclist's speed and position $(v,p)$, an oncoming vehicle's speed and position $(u,x)$ and a truck's position $b$. With linear dynamics and a fixed nonlinear camera, we introduce variance shocks to $s$ and $v$, or add a channel measuring speed alone or two mixtures of speed and position.

For each of ten seeds we train on 512 trajectories of 100 windows. The selector receives no physical values or shock labels. We fit probes and name coordinates on 80 validation trajectories and score fully visible windows on the remaining 80. Section~\ref{sec:worlds} uses independent test trajectories.

We compare reading both factors from a pair $J$ with reading each from one matched coordinate. With the assignment $\pi$ fixed before scoring, we measure
\begin{equation}
 \joint=\min_{i\in\{v,p\}}R^2(z_i\mid y_J),\qquad
 \weaker=\min_{i\in\{v,p\}}R^2(z_i\mid y_{\pi(i)}).
 \label{eq:score}
\end{equation}
Each score keeps the weaker of the two quadratic ridge readouts. We report medians across runs and require $\joint\ge .95$ for a pair and $\weaker\ge .90$ for separate axes.

\begin{table}[!htbp]
\caption{\textbf{Grouping and single-coordinate readout.} Median $\joint$ / $\weaker$ over ten seeds per condition, on the same fully visible validation windows. Adjacent rows in each pair use the same encoder. Bold denotes the two conditions with a predicted split under the structured model.}
\label{tab:arms}\centering\rsmall
\setlength{\tabcolsep}{4.2pt}
\begin{tabular*}{\linewidth}{@{\extracolsep{\fill}}lcccc@{}}
\toprule
& Camera & Camera & Speed only & Joint sensor\\
Encoder and basis & Gaussian & Shocks & Gaussian & Gaussian\\
\midrule
\np{}, raw & .744 / .698 & .670 / .654 & .732 / .711 & .724 / .701\\
\np{}, selected & .696 / .493 & .726 / .690 & .694 / .503 & .866 / .432\\
\addlinespace[2pt]
Structured, raw & .980 / .480 & .980 / .541 & .981 / .874 & .985 / .850\\
Structured, selected & .980 / .465 & \textbf{.980 / .975} & \textbf{.981 / .980} & .985 / .361\\
\bottomrule
\end{tabular*}
\end{table}

The control \np{} shares the architecture, initialization, prediction pairs, scale penalty and budget. It omits slot gating and paired reconstruction, allowing selection across the whole whitened code. We standardize raw coordinates individually in both arms.

With shocks, a nonlinear probe reads both factors from the full control code with $R^2$ above .98, yet its two matched coordinates miss the joint criterion. The structured encoder meets it in every run before selection (Table~\ref{tab:arms}).

With shocks, selection raises the weaker axis from .541 to .975. With a speed sensor, speed stays at .992 while decorrelating the residuals raises position from .874 to .980. In each setting, the number of fits meeting both thresholds rises from 0/10 to 10/10 (Table~\ref{tab:extra-num}, Appendix~\ref{app:precision}).

The multi-view method of \citet{yaoview} recovers shared speed in all ten dense speed-sensor fits. Position is private to the camera. \citet{xu} recover both axes with two variables and a speed sensor. With dense nonlinear measurements outside their linear model, both median axis scores fall below .90 (Table~\ref{tab:fullbaseline}).
\clearpage
\subsection{Distinguishing a preferred direction from a chance alignment}\label{sec:worlds}
We keep the encoder and its outputs fixed and rotate the scoring labels by $45^\circ$. Under joint Gaussian sensing the weaker axis rises from .361 to .964. Under shocks it falls from .975 to .235. A label can therefore make a direction look convincing even when another basis explains the observations equally well. We need a test that uses no physical labels.

\begin{figure}[!ht]
\centering\includegraphics[width=.79\linewidth]{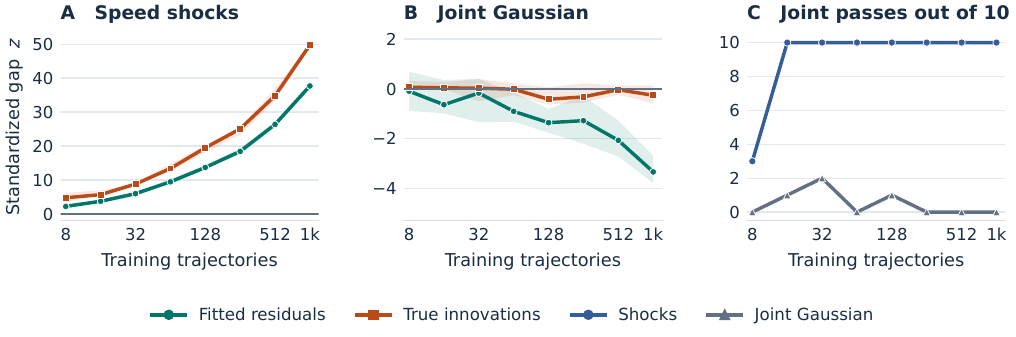}
\caption{\textbf{Sampling error and systematic bias.} A--B show median standardized Student gaps and interquartile bands over ten seeds, on different vertical scales. C counts runs passing both criteria. We use 2,000 bootstrap samples per fit. Under shocks, three runs pass at eight trajectories and all ten at every larger size.}
\label{fig:scaling}
\end{figure}

For diagnosis we use the true states to locate the reference direction after fitting and standardize the loss gap to a $45^\circ$ rotation by its bootstrap standard error.

With shocks the standardized gap grows fourfold from 64 to 1,024 trajectories (Figure~\ref{fig:scaling}). Under joint Gaussian sensing it stays within two standard errors of zero in all 80 seed--size combinations using true innovations, but in only 59 using learned residuals. Increasing the sample can amplify a small prediction bias, which motivates calibration with fitted models.

We now redraw the nonlinear sensors in five worlds with the same causal graph. Each has 512 training, 160 validation and 160 test trajectories. We summarize two initializations per world and use the held-out loss in~\eqref{eq:rank}, which compares the selected direction with a rotated alternative without using physical labels.
\begin{table}[htbp]
\caption{\textbf{Independent sensor mixtures.} Each row summarizes five new worlds with two initializations per world. Passes require both readout thresholds. Flags use Eq.~\eqref{eq:rank}.}
\label{tab:worlds}\centering\rsmall
\begin{tabular*}{\linewidth}{@{\extracolsep{\fill}}lccccc@{}}
\toprule
& Pair & \multicolumn{2}{c}{Weaker axis} & Both & Direction\\
\cmidrule(lr){3-4}
Condition & Selected & Raw & Selected & passes & flags\\
\midrule
Camera, shocks & .985 & .743 & .980 & 5/5 & 5/5\\
Speed only, Gaussian & .987 & .881 & .986 & 5/5 & \na\\
Joint sensor, Gaussian & .991 & .659 & .854 & 0/5 & 0/5\\
\bottomrule
\end{tabular*}
\end{table}

Calibration on 19 joint-sensor Gaussian worlds flags all five shock worlds and none of the joint-sensor controls. Repeating the comparison with 19 Gaussian camera worlds gives the same shock decisions and no flags in five new Gaussian camera controls. With shocks, replacing the predecessor by a frame from another trajectory or using only current states leaves no world above both readout thresholds (Appendix~\ref{app:updates}).
\clearpage
\subsection{Changing speed while holding the starting position fixed}\label{sec:edits}
We calibrate the factor names and a common affine readout on the original validation fit split. For each condition and seed, we then take one fully visible anchor from each of 160 fresh trajectories. In the simulator we set $v$ or $p$ to $-.5$ and $+.5$ while keeping all other assignments and future innovations fixed. In the learned representation we move only the matched coordinate, scaling the step to reach the requested value under the calibrated readout.

\begin{figure}[htbp]
\centering\includegraphics[width=.98\linewidth]{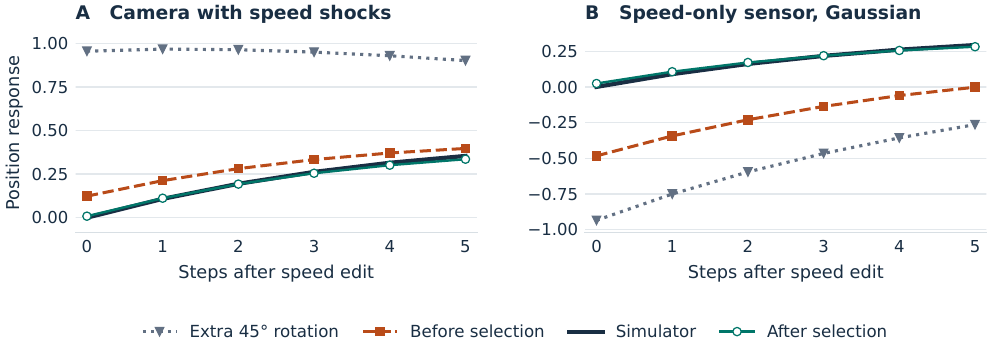}
\caption{\textbf{Position should respond after a speed edit.} Median signed position change per unit speed change over ten seeds. The simulator response is zero at the edit time. The selected coordinates closely follow later propagation. Reorienting them by another $45^\circ$ shifts position immediately. The vertical ranges differ to accommodate opposite signs.}
\label{fig:edits}
\end{figure}

Increasing the cyclist's speed should leave the bicycle in place at the instant of the edit and move it farther along the road one step later. Figure~\ref{fig:edits} shows both parts of this test.

We measure immediate \emph{spillover} as the joint root mean squared change in the other factors divided by the RMS true target change. In these linear simulations, selection reduces spillover in all ten paired runs in each setting. The median falls from .333 to .051 with shocks and from .490 to .075 with a speed sensor, about 85\% in each case. With the same calibration, median speed target errors remain at .131 and .073, respectively (Table~\ref{tab:moreedits}, Appendix~\ref{app:use}). Under shocks the position response per unit increase in speed reaches .336 after five steps, close to the simulator's .355.

\paragraph{An edit in two equivalent systems}
Changing the labels alone only tests sensitivity to the probe target. To build two systems with identical records we rotate in innovation units. For diagonal innovation covariance $\Lambda^2$ with $\Lambda$ positive diagonal, an orthogonal rotation $R$ in those units acts as $T=\Lambda R\Lambda^{-1}$ on the physical pair. We transform the dynamics and access probabilities with $T$ and absorb its inverse into the sensor readouts. Across the five new worlds, the pair score changes little while the weaker axis changes substantially (Appendix~\ref{app:precision}).

In the ten-seed editing study with joint sensing and Gaussian innovations, the two equivalent systems reverse the ranking of the bases. Selection increases median speed-edit spillover from .177 to .674 with the original labels, yet reduces it from .845 to .134 with the rotated labels (Table~\ref{tab:moreedits}, Appendix~\ref{app:use}). The records agree even though the physical edits differ. In the equal-budget control of Figure~\ref{fig:idea}A, the largest discrepancy after replay is $6.7\times10^{-16}$.
\clearpage
\subsection{Nonlinear dynamics with the same affine predictor}\label{sec:nonlinear}
Theorem~\ref{thm:main} allows a nonlinear transition mean, whereas the numerical learner fits an affine predictor. If a nonlinear term affects both speed and position, both residuals can inherit a common error. To measure the effect on selection, we add a scaled cosine of twice the current speed to the two transition equations while leaving the sensor family and learner unchanged. We vary the amplitude of this term in ten new worlds, each with its own measurement maps and trajectories but the same graph (Appendix~\ref{app:nd}).

\begin{figure}[!ht]
\centering\includegraphics[width=.92\linewidth]{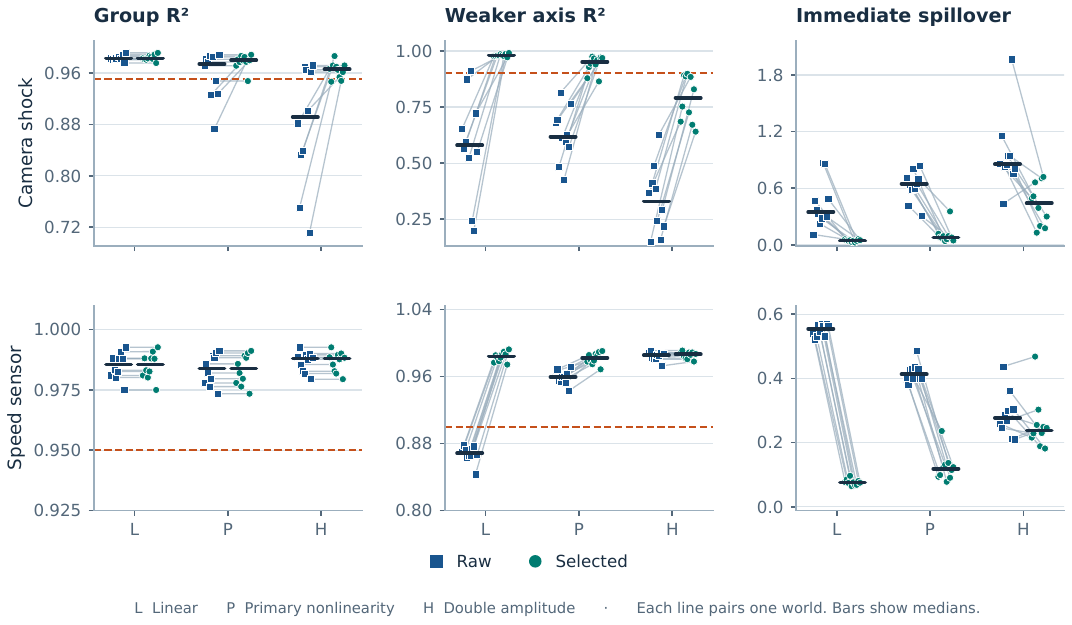}
\caption{\textbf{Varying the nonlinear part of the transition.} The columns give joint readout, the weaker individual axis and unintended changes during speed edits. Each line connects two bases of the same representation, summarized over two initializations per world. Dashed lines mark the readout criteria. The vertical scales vary by panel.}
\label{fig:nonlinear}
\end{figure}

At the primary amplitude, the weaker axis improves from .618 to .951 under shocks. Eight of ten worlds meet both recovery criteria, and immediate spillover from a speed edit falls from .645 to .077. Using the correct predecessor raises the weaker axis by a paired median of .522 over a predecessor from another trajectory. With a speed sensor all ten worlds meet both criteria, and the raw score of .960 leaves little room for improvement (Appendix~\ref{app:ndedit}).

The directional test flags all ten shock worlds and none of the twenty evaluations across the two Gaussian controls, even though half of each control set passes both readout thresholds. In these controls, rotating the full latent system in innovation units preserves every measurement in 156 replays.

Doubling the amplitude separates the two routes to recovery. With shocks, the pair remains readable but no world passes both criteria. With a speed sensor, all ten still pass. Even there, the normalized error in predicting the effect of a speed edit ten steps later reaches 1.33. Isolating the coordinate and predicting how the intervention propagates make different demands on the dynamics model (Appendix~\ref{app:ndedit}).
\clearpage

\section{Learning a cyclist's state from Crossing-R images}\label{sec:vision}
\subsection{Where the encoder stores a cyclist's speed}
The simulator lets us control which channels measure speed and position. In a street scene, both disappear behind the same truck. An instance mask tells us which pixels belong to the cyclist \citep{brady}. We test whether this information groups speed and position together, then ask whether each quantity has its own coordinate.

Each Crossing-R window contains two $128\times128$ RGB exposures taken 0.60 seconds apart. \emph{Jump} introduces variance shocks, \emph{Do} changes a targeted variable and \emph{Click} records an action. The encoder trains with instance masks and visibility flags, without intervention targets or clicks. For each eligible moving object, an estimated background fills the erased region in the reconstruction target (Figure~\ref{fig:pair}). The model sees only the images at test time.
\begin{figure}[htbp]
\centering\includegraphics[width=.91\linewidth]{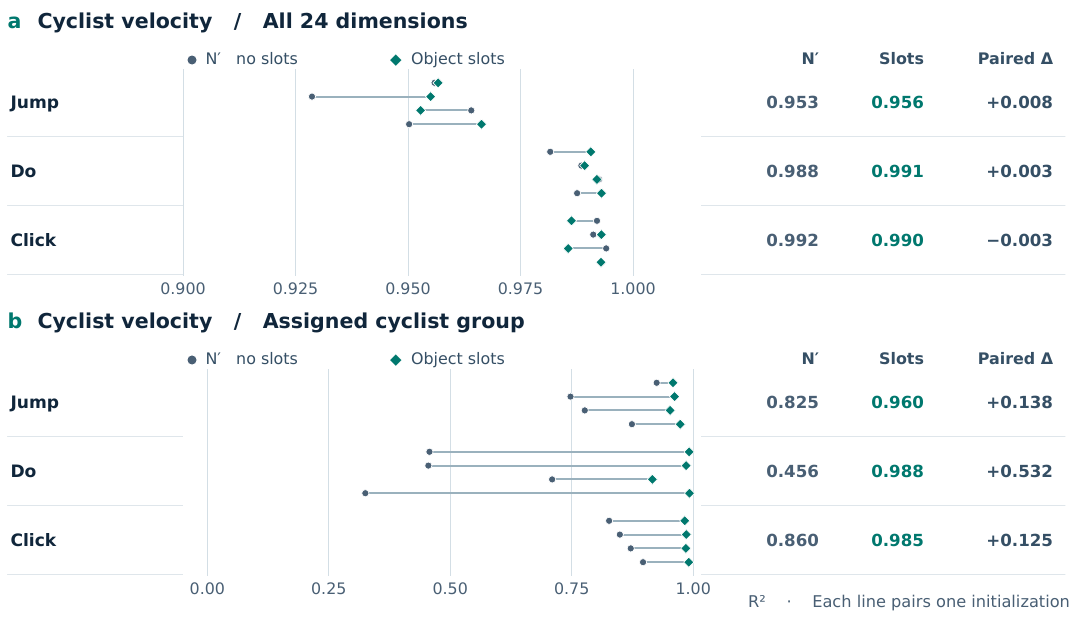}
\caption{\textbf{The full code and the assigned group.} Each line joins the two encoders for one initialization. The horizontal scales differ between panels. The first two numerical columns are medians and the last is the median paired gain. We reuse the same four initializations across regimes.}
\label{fig:crossing}
\end{figure}

We compare the structured model with \np{}, a 24-dimensional control without designated slots or paired reconstruction. For both models we assign each dimension to the object whose factor it best predicts on validation. We fit probes on 10,220 fully visible validation windows and evaluate them on 9,800 fully visible test windows per regime (Appendix~\ref{app:implementation}). Both encoders use fully visible pairs for prediction in Jump. In Do and Click the control uses every adjacent pair, while the structured encoder retains the visibility filter (Appendix~\ref{app:examples}).

Both full codes predict speed about equally well. Restricting the probe to the cyclist group reveals a gain from structured training in all four paired runs in each regime (Figure~\ref{fig:crossing}). The largest gap occurs in Do, where the cyclist group is also larger. Giving each model its eight most predictive dimensions leaves a substantial gap in Do and a smaller one in Click (Table~\ref{tab:extra-vision}).
\clearpage
\subsection{Object correspondence and reconstruction targets}\label{sec:correspondence}
The comparison with \np{} changes both the slot structure and the reconstruction targets. To isolate the role of object identity, we keep the targets fixed and shuffle the indices of the suppressed slots within each batch. Each slot closes as often as before, but its index no longer consistently refers to the erased object.

On 160 fresh Jump trajectories, matching the suppressed slot to the erased object raises the mean score across designated object slots by a paired median of .279 over five initializations. The truck and the oncoming vehicle account for most of this gain. Keeping the erasure pairs and changing only the gate during natural occlusion has little effect. On Interventional Pong, the benefit of matching slots to objects is smaller (Appendix~\ref{app:objects}).

\subsection{Reconstructing one object or the remaining scene}\label{sec:region}
When we erase an object, the remaining slots must reconstruct the rest of the scene. We reverse this task by keeping only the chosen slot and asking it to reconstruct the corresponding region. Both objectives use the same masks, anchors, sampled objects, slot widths and training budget. On a separate Jump holdout, both objectives concentrate speed in the cyclist group. Region reconstruction gives the higher speed score in all four pairs (Table~\ref{tab:region}).
\begin{table}[htbp]
\caption{\textbf{Same masks, different targets.} 10,580 new Jump windows, median over four seeds. The light is never selected for the auxiliary objective. A dash denotes an unavailable score.}
\label{tab:region}\centering\rsmall
\begin{tabular*}{\linewidth}{@{\extracolsep{\fill}}lrrr@{}}
\toprule
Readout & \np{} & Erasure & Region\\
\midrule
Speed, full code & .957 & .960 & .974\\
Speed, cyclist group & .830 & .964 & .977\\
Speed, best other group & .747 & .315 & .259\\
Light, full code & .933 & .958 & $-.182$\\
Light, assigned group & .285 (2/4) & .937 (4/4) & \na{} (0/4)\\
Light, designed slot & \na & .948 & $-.001$\\
All six factors $\ge .90$ in designed slots & \na & 4/4 & 0/4\\
\bottomrule
\end{tabular*}
\end{table}

The light is static, so we never observe the background needed to erase it. Restricting both objectives to moving targets leaves the light in every erasure target but outside every selected region. When we allow the region loss to sample the light as well, all four fits recover all six factors in their designed slots. This follow-up uses the fresh trajectories of Section~\ref{sec:correspondence}.

\subsection{Extracting two axes from eight coordinates}
In four additional fits without shocks, a linear probe reads both speed and position from the eight-dimensional cyclist slot. Keeping only the two directions of greatest variance reduces the speed score from .885 to .300 (Table~\ref{tab:imglinear}). Two physical quantities need not occupy the first two principal components.

Auxiliary sensors help select the speed direction. With equal numbers of scalar readings, measuring speed alone gives a better speed axis than measuring the pair jointly in all four fits. But extracting two coordinates can discard position almost entirely, from .971 to .148 in one fit. Neither sensor reliably recovers both axes (Table~\ref{tab:sensors}).
\clearpage

\section{Separating factors in paired Voronoi images}\label{sec:transfer}
\subsection{Changing which factors two images share}
In Crossing-R, removing the cyclist hides speed and position together. To vary which factors appear together at a fixed measurement budget, we use five four-factor systems from CITRIS--Voronoi \citep{citris}. Each image contains all four factors, and we control which values a pair of images shares.

For each pair we keep a subset of values from a common target state and draw the others from separate donor trajectories before nonlinear color mixing. The two images can thus agree on factors 0 and 1 while differing on 2 and 3. During training we provide the indices of the shared factors and withhold their values. Alongside image reconstruction and prediction on complete transitions, we encourage the corresponding coordinates to agree across the two codes.

\begin{figure}[!ht]
\centering\begingroup
\definecolor{light}{HTML}{E5EDF1}
\definecolor{sea}{HTML}{00786E}
\definecolor{slate}{HTML}{4A647C}
\definecolor{ochre}{HTML}{BB4A15}
\begin{tikzpicture}[x=1pt,y=-1pt,font=\sffamily\fontsize{8.5}{10}\selectfont,inner sep=0pt,text=ink]
\node[font=\sffamily\bfseries\fontsize{9.3}{11}\selectfont,anchor=west] at (2,6) {\textcolor{sea}{A}\quad Four blocks of four frames};
\node[font=\sffamily\bfseries\fontsize{9.3}{11}\selectfont,anchor=west] at (220,6) {\textcolor{sea}{B}\quad Matched single-coordinate $R^2$};
\draw[muted!32] (208,0) -- (208,141);
\node[font=\sffamily\bfseries\footnotesize] at (59,26) {Joint};
\node[text=slate] at (10,48) {$z_0$};
\fill[sea] (23,41) rectangle ++(16.4,14.5);
\fill[light] (41,41) rectangle ++(16.4,14.5);
\fill[sea] (59,41) rectangle ++(16.4,14.5);
\fill[light] (77,41) rectangle ++(16.4,14.5);
\node[text=slate] at (10,64) {$z_1$};
\fill[sea] (23,57) rectangle ++(16.4,14.5);
\fill[light] (41,57) rectangle ++(16.4,14.5);
\fill[sea] (59,57) rectangle ++(16.4,14.5);
\fill[light] (77,57) rectangle ++(16.4,14.5);
\node[text=slate] at (10,80) {$z_2$};
\fill[sea] (23,73) rectangle ++(16.4,14.5);
\fill[light] (41,73) rectangle ++(16.4,14.5);
\fill[light] (59,73) rectangle ++(16.4,14.5);
\fill[sea] (77,73) rectangle ++(16.4,14.5);
\node[text=slate] at (10,96) {$z_3$};
\fill[sea] (23,89) rectangle ++(16.4,14.5);
\fill[light] (41,89) rectangle ++(16.4,14.5);
\fill[light] (59,89) rectangle ++(16.4,14.5);
\fill[sea] (77,89) rectangle ++(16.4,14.5);
\node[text=slate,font=\sffamily\fontsize{7.8}{9}\selectfont] at (31,114) {4};
\node[text=slate,font=\sffamily\fontsize{7.8}{9}\selectfont] at (49,114) {0};
\node[text=slate,font=\sffamily\fontsize{7.8}{9}\selectfont] at (67,114) {2};
\node[text=slate,font=\sffamily\fontsize{7.8}{9}\selectfont] at (85,114) {2};
\node[font=\sffamily\bfseries\footnotesize] at (153,26) {Split};
\fill[sea] (117,41) rectangle ++(16.4,14.5);
\fill[light] (135,41) rectangle ++(16.4,14.5);
\fill[ochre] (153,41) rectangle ++(16.4,14.5);
\fill[light] (171,41) rectangle ++(16.4,14.5);
\fill[sea] (117,57) rectangle ++(16.4,14.5);
\fill[light] (135,57) rectangle ++(16.4,14.5);
\fill[light] (153,57) rectangle ++(16.4,14.5);
\fill[ochre] (171,57) rectangle ++(16.4,14.5);
\fill[sea] (117,73) rectangle ++(16.4,14.5);
\fill[light] (135,73) rectangle ++(16.4,14.5);
\fill[ochre] (153,73) rectangle ++(16.4,14.5);
\fill[light] (171,73) rectangle ++(16.4,14.5);
\fill[sea] (117,89) rectangle ++(16.4,14.5);
\fill[light] (135,89) rectangle ++(16.4,14.5);
\fill[light] (153,89) rectangle ++(16.4,14.5);
\fill[ochre] (171,89) rectangle ++(16.4,14.5);
\node[text=slate,font=\sffamily\fontsize{7.8}{9}\selectfont] at (125,114) {4};
\node[text=slate,font=\sffamily\fontsize{7.8}{9}\selectfont] at (143,114) {0};
\node[text=slate,font=\sffamily\fontsize{7.8}{9}\selectfont] at (161,114) {2};
\node[text=slate,font=\sffamily\fontsize{7.8}{9}\selectfont] at (179,114) {2};
\node[text=slate] at (109,133) {Factors retained per frame};
\draw[fill=slate,draw=slate] (276,26) circle (2.5pt);
\node[anchor=west] at (284,26) {Joint};
\fill[sea] (322,23.3) rectangle ++(5.4,5.4);
\node[anchor=west] at (334,26) {Split};
\node[text=slate,anchor=east] at (452,26) {Gain};
\draw[slate!22] (275.75,39) -- (275.75,121);
\node[text=slate,font=\sffamily\fontsize{7.8}{9}\selectfont] at (275.75,133) {0.70};
\draw[slate!22] (323.25,39) -- (323.25,121);
\node[text=slate,font=\sffamily\fontsize{7.8}{9}\selectfont] at (323.25,133) {0.80};
\draw[slate!22] (370.75,39) -- (370.75,121);
\node[text=slate,font=\sffamily\fontsize{7.8}{9}\selectfont] at (370.75,133) {0.90};
\draw[slate!22] (418.25,39) -- (418.25,121);
\node[text=slate,font=\sffamily\fontsize{7.8}{9}\selectfont] at (418.25,133) {1.00};
\node[text=slate] at (230,48) {42};
\draw[sea!58,line width=1.3pt] (287.2862,48) -- (409.9263,48);
\draw[fill=slate,draw=slate] (287.2862,48) circle (2.5pt);
\fill[sea] (407.176,45.25) rectangle ++(5.5,5.5);
\node[anchor=east,text=sea,font=\sffamily\bfseries\footnotesize] at (454,48) {+.258};
\node[text=slate] at (230,64) {43};
\draw[sea!58,line width=1.3pt] (355.7395,64) -- (409.1712,64);
\draw[fill=slate,draw=slate] (355.7395,64) circle (2.5pt);
\fill[sea] (406.421,61.25) rectangle ++(5.5,5.5);
\node[anchor=east,text=sea,font=\sffamily\bfseries\footnotesize] at (454,64) {+.112};
\node[text=slate] at (230,80) {44};
\draw[sea!58,line width=1.3pt] (360.8375,80) -- (411.1275,80);
\draw[fill=slate,draw=slate] (360.8375,80) circle (2.5pt);
\fill[sea] (408.377,77.25) rectangle ++(5.5,5.5);
\node[anchor=east,text=sea,font=\sffamily\bfseries\footnotesize] at (454,80) {+.106};
\node[text=slate] at (230,96) {45};
\draw[sea!58,line width=1.3pt] (361.021,96) -- (410.7349,96);
\draw[fill=slate,draw=slate] (361.021,96) circle (2.5pt);
\fill[sea] (407.985,93.25) rectangle ++(5.5,5.5);
\node[anchor=east,text=sea,font=\sffamily\bfseries\footnotesize] at (454,96) {+.105};
\node[text=slate] at (230,112) {46};
\draw[sea!58,line width=1.3pt] (267.4717,112) -- (411.1989,112);
\draw[fill=slate,draw=slate] (267.4717,112) circle (2.5pt);
\fill[sea] (408.449,109.25) rectangle ++(5.5,5.5);
\node[anchor=east,text=sea,font=\sffamily\bfseries\footnotesize] at (454,112) {+.303};
\end{tikzpicture}
\endgroup
\caption{\textbf{Changing the shared pairs at a fixed budget.} \textbf{A} Each filled cell indicates a factor shared across the two views for four frames. The split schedule changes pairs on half the trajectories (orange). We order blocks for display. \textbf{B} Lines connect the two schedules for each system, averaging two initializations.}
\label{fig:schedules}
\end{figure}
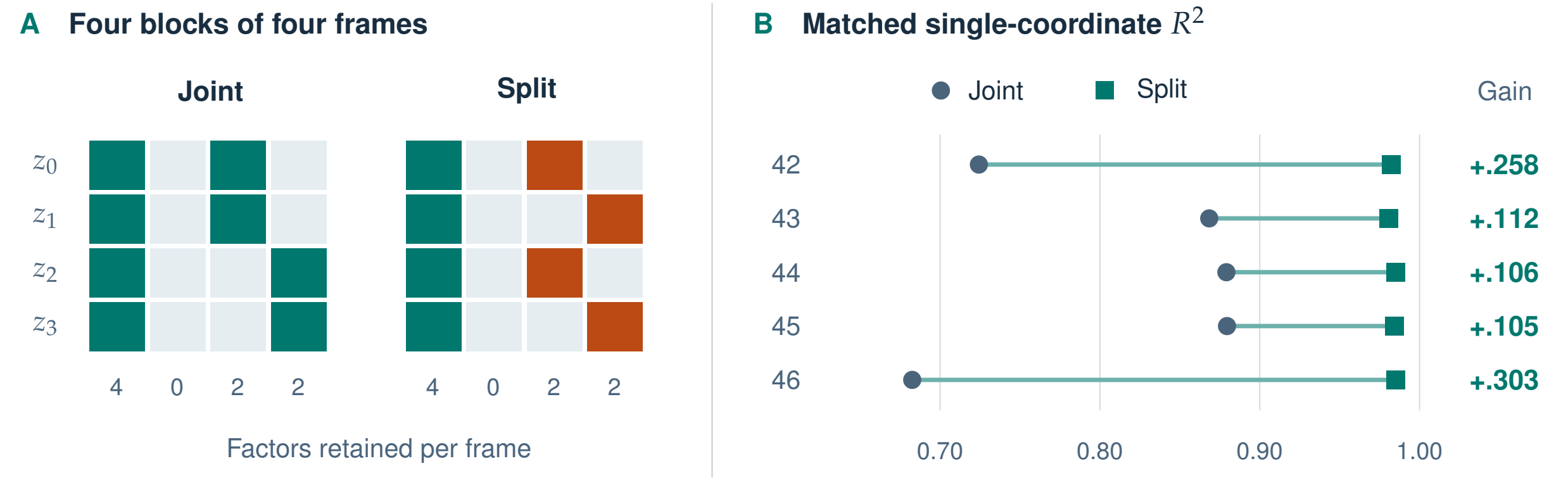

Under the \emph{joint} schedule, two blocks of frames share factors $(0,1)$ and $(2,3)$, respectively. Under the \emph{split} schedule, half the trajectories instead share $(0,2)$ and $(1,3)$. Since factor 0 is the only member common to $(0,1)$ and $(0,2)$, its pattern of visibility distinguishes it from the other three. The same holds for each factor, even though none appears alone.

Both schedules include one fully shared block and one with no shared factors. We keep the trajectories, the number of shared factors per frame and the three complete transitions fixed. Each factor is shared in eight of sixteen frames.

After freezing the encoder, we use validation data to match one coordinate to each factor. On clean test images we compare a quadratic ridge probe that reads each factor from its matched coordinate with one that uses the full code. We average $R^2$ over four factors and two initializations per system (Appendix~\ref{app:transfer}).

Changing the pairs improves single-coordinate readout in all five systems (Figure~\ref{fig:schedules}). The median rises from .868 to .984, while full-code $R^2$ changes from .986 to .988. In a count-only ablation we spread the same loss weight evenly across coordinates. The median paired gain then falls to nearly zero. The gain with identities exceeds the count-only gain in each system, including the four unused in development (Appendix~\ref{app:tfsystems}).
\clearpage

\subsection{Stable correspondence across trajectories}
\begin{figure}[!ht]
\centering\begingroup
\definecolor{light}{HTML}{E5EDF1}
\definecolor{sea}{HTML}{00786E}
\definecolor{slate}{HTML}{4A647C}
\definecolor{ochre}{HTML}{BB4A15}
\begin{tikzpicture}[x=1pt,y=-1pt,font=\sffamily\fontsize{8.5}{10}\selectfont,inner sep=0pt,text=ink]
\node[font=\sffamily\bfseries\fontsize{9.3}{11}\selectfont] at (76,7) {\textcolor{sea}{A}\enspace Joint};
\node[text=muted,font=\sffamily\fontsize{7.8}{9}\selectfont] at (47.5,24) {0};
\node[text=muted] at (27,41) {$z_0$};
\fill[sea!50!white] (38,33) rectangle ++(17.7,15.8);
\node[font=\sffamily\bfseries\footnotesize,text=ink] at (47,41) {5};
\fill[sea!50!white] (57,33) rectangle ++(17.7,15.8);
\node[font=\sffamily\bfseries\footnotesize,text=ink] at (66,41) {5};
\fill[light] (76,33) rectangle ++(17.7,15.8);
\fill[light] (95,33) rectangle ++(17.7,15.8);
\node[text=muted,font=\sffamily\fontsize{7.8}{9}\selectfont] at (66.5,24) {1};
\node[text=muted] at (27,58) {$z_1$};
\fill[sea!50!white] (38,50) rectangle ++(17.7,15.8);
\node[font=\sffamily\bfseries\footnotesize,text=ink] at (47,58) {5};
\fill[sea!50!white] (57,50) rectangle ++(17.7,15.8);
\node[font=\sffamily\bfseries\footnotesize,text=ink] at (66,58) {5};
\fill[light] (76,50) rectangle ++(17.7,15.8);
\fill[light] (95,50) rectangle ++(17.7,15.8);
\node[text=muted,font=\sffamily\fontsize{7.8}{9}\selectfont] at (85.5,24) {2};
\node[text=muted] at (27,75) {$z_2$};
\fill[light] (38,67) rectangle ++(17.7,15.8);
\fill[light] (57,67) rectangle ++(17.7,15.8);
\fill[sea!40!white] (76,67) rectangle ++(17.7,15.8);
\node[font=\sffamily\bfseries\footnotesize,text=ink] at (85,75) {4};
\fill[sea!60!white] (95,67) rectangle ++(17.7,15.8);
\node[font=\sffamily\bfseries\footnotesize,text=white] at (104,75) {6};
\node[text=muted,font=\sffamily\fontsize{7.8}{9}\selectfont] at (104.5,24) {3};
\node[text=muted] at (27,92) {$z_3$};
\fill[light] (38,84) rectangle ++(17.7,15.8);
\fill[light] (57,84) rectangle ++(17.7,15.8);
\fill[sea!60!white] (76,84) rectangle ++(17.7,15.8);
\node[font=\sffamily\bfseries\footnotesize,text=white] at (85,92) {6};
\fill[sea!40!white] (95,84) rectangle ++(17.7,15.8);
\node[font=\sffamily\bfseries\footnotesize,text=ink] at (104,92) {4};
\draw[muted!32] (151,1) -- (151,101);
\node[font=\sffamily\bfseries\fontsize{9.3}{11}\selectfont] at (227,7) {\textcolor{sea}{B}\enspace Split};
\node[text=muted,font=\sffamily\fontsize{7.8}{9}\selectfont] at (198.5,24) {0};
\node[text=muted] at (178,41) {$z_0$};
\fill[sea!100!white] (189,33) rectangle ++(17.7,15.8);
\node[font=\sffamily\bfseries\footnotesize,text=white] at (198,41) {10};
\fill[light] (208,33) rectangle ++(17.7,15.8);
\fill[light] (227,33) rectangle ++(17.7,15.8);
\fill[light] (246,33) rectangle ++(17.7,15.8);
\node[text=muted,font=\sffamily\fontsize{7.8}{9}\selectfont] at (217.5,24) {1};
\node[text=muted] at (178,58) {$z_1$};
\fill[light] (189,50) rectangle ++(17.7,15.8);
\fill[sea!100!white] (208,50) rectangle ++(17.7,15.8);
\node[font=\sffamily\bfseries\footnotesize,text=white] at (217,58) {10};
\fill[light] (227,50) rectangle ++(17.7,15.8);
\fill[light] (246,50) rectangle ++(17.7,15.8);
\node[text=muted,font=\sffamily\fontsize{7.8}{9}\selectfont] at (236.5,24) {2};
\node[text=muted] at (178,75) {$z_2$};
\fill[light] (189,67) rectangle ++(17.7,15.8);
\fill[light] (208,67) rectangle ++(17.7,15.8);
\fill[sea!100!white] (227,67) rectangle ++(17.7,15.8);
\node[font=\sffamily\bfseries\footnotesize,text=white] at (236,75) {10};
\fill[light] (246,67) rectangle ++(17.7,15.8);
\node[text=muted,font=\sffamily\fontsize{7.8}{9}\selectfont] at (255.5,24) {3};
\node[text=muted] at (178,92) {$z_3$};
\fill[light] (189,84) rectangle ++(17.7,15.8);
\fill[light] (208,84) rectangle ++(17.7,15.8);
\fill[light] (227,84) rectangle ++(17.7,15.8);
\fill[sea!100!white] (246,84) rectangle ++(17.7,15.8);
\node[font=\sffamily\bfseries\footnotesize,text=white] at (255,92) {10};
\draw[muted!32] (302,1) -- (302,101);
\node[font=\sffamily\bfseries\fontsize{9.3}{11}\selectfont] at (378,7) {\textcolor{sea}{C}\enspace Split, labels shifted};
\node[text=muted,font=\sffamily\fontsize{7.8}{9}\selectfont] at (349.5,24) {0};
\node[text=muted] at (329,41) {$z_0$};
\fill[light] (340,33) rectangle ++(17.7,15.8);
\fill[ochre!100!white] (359,33) rectangle ++(17.7,15.8);
\node[font=\sffamily\bfseries\footnotesize,text=white] at (368,41) {10};
\fill[light] (378,33) rectangle ++(17.7,15.8);
\fill[light] (397,33) rectangle ++(17.7,15.8);
\node[text=muted,font=\sffamily\fontsize{7.8}{9}\selectfont] at (368.5,24) {1};
\node[text=muted] at (329,58) {$z_1$};
\fill[light] (340,50) rectangle ++(17.7,15.8);
\fill[light] (359,50) rectangle ++(17.7,15.8);
\fill[ochre!100!white] (378,50) rectangle ++(17.7,15.8);
\node[font=\sffamily\bfseries\footnotesize,text=white] at (387,58) {10};
\fill[light] (397,50) rectangle ++(17.7,15.8);
\node[text=muted,font=\sffamily\fontsize{7.8}{9}\selectfont] at (387.5,24) {2};
\node[text=muted] at (329,75) {$z_2$};
\fill[light] (340,67) rectangle ++(17.7,15.8);
\fill[light] (359,67) rectangle ++(17.7,15.8);
\fill[light] (378,67) rectangle ++(17.7,15.8);
\fill[ochre!100!white] (397,67) rectangle ++(17.7,15.8);
\node[font=\sffamily\bfseries\footnotesize,text=white] at (406,75) {10};
\node[text=muted,font=\sffamily\fontsize{7.8}{9}\selectfont] at (406.5,24) {3};
\node[text=muted] at (329,92) {$z_3$};
\fill[ochre!100!white] (340,84) rectangle ++(17.7,15.8);
\node[font=\sffamily\bfseries\footnotesize,text=white] at (349,92) {10};
\fill[light] (359,84) rectangle ++(17.7,15.8);
\fill[light] (378,84) rectangle ++(17.7,15.8);
\fill[light] (397,84) rectangle ++(17.7,15.8);
\end{tikzpicture}
\endgroup
\caption{\textbf{Where each factor appears after training.} Rows are factors and columns are coordinates. Each cell counts validation assignments over ten fits. Empty cells denote zero. Both orders occur within jointly visible pairs. Under split visibility, shifting every index by one shifts every assignment by one.}
\label{fig:assign}
\end{figure}
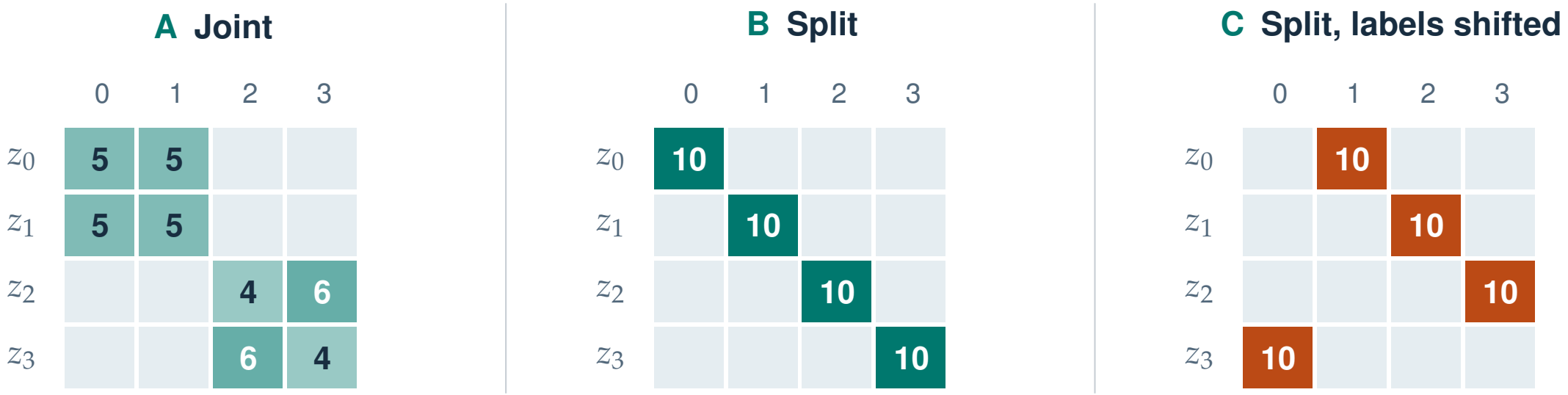

We next separate the role of a factor's name from the consistency of its index. We shift every training index by one place. Under joint visibility, both orders occur within each pair. Once we undo the shift, all 80 assignments across ten original and ten shifted fits remain within their pairs (Figure~\ref{fig:assign}). Under split visibility, every factor follows its assigned index even after the shift.

A fixed shift preserves the correspondence of a factor across trajectories. To test whether this consistency matters, we repeat training on fresh sequences from the same five systems, keeping the split schedule. We compare a global shift with a permutation drawn independently for each trajectory and held fixed throughout training. Both preserve how many factors each pair shares. Within each comparison the images, initial weights, batch order and prediction examples are identical.

We repeat this test on five six-factor Arm-Voronoi systems from BISCUIT \citep{biscuit}, giving the predictor the same action in every condition. One global validation assignment per model allows us to recover any consistent renaming.

\begin{table}[!ht]
\centering\rsmall
\caption{\textbf{Correspondence across trajectories.} Median test $R^2$ over five systems per environment. Designated uses the original indices, matched allows a permutation and full uses all coordinates. The count ablation spreads the consistency weight uniformly. Paired differences appear in Appendix~\ref{app:correspondence}.}
\label{tab:identity}
\begin{tabular*}{\linewidth}{@{\extracolsep{\fill}}lrrrrrr@{}}
\toprule
&\multicolumn{3}{c}{Voronoi}&\multicolumn{3}{c}{Arm-Voronoi}\\
\cmidrule(lr){2-4}\cmidrule(l){5-7}
Training indices & Designated & Matched & Full & Designated & Matched & Full\\
\midrule
Original & .985 & .985 & .988 & .917 & .917 & .953\\
Global shift & .023 & .985 & .988 & .038 & .928 & .965\\
Per trajectory & .194 & .558 & .945 & .202 & .333 & .839\\
Count only & .227 & .575 & .944 & .196 & .354 & .850\\
\bottomrule
\end{tabular*}
\end{table}

After validation matching, a global shift outperforms a different permutation per trajectory in every system. The median paired gains are .428 in Voronoi and .587 in Arm-Voronoi (Table~\ref{tab:identity}). The full code also improves, so consistent indices can affect both how much information a probe recovers and where it finds it. In Arm-Voronoi the identity information improves designated-coordinate readout with or without actions. Adding actions then changes little (Table~\ref{tab:tfmodels}).
\clearpage

\subsection{Separating factors when the pairs stay fixed}\label{sec:within}
What can we recover if we never change the pairs? We return to the ten frozen encoders trained with the joint schedule in Figure~\ref{fig:schedules}. Both factors in a pair have received the same visibility information throughout training. We now use temporal order to look for distinct directions within the pair.

We generate fresh trajectories in the same five systems. An affine predictor uses the entire preceding code to predict all four coordinates, since the factors can influence one another across pairs. We fit it on 1,536 complete transitions per run. We then whiten and rotate the errors separately within each pair, apply the resulting change of basis to the states, and repeat validation matching and single-image testing.

\begin{figure}[!ht]
\centering\begingroup
\definecolor{sea}{HTML}{00786E}
\definecolor{ochre}{HTML}{B44E20}
\begin{tikzpicture}[x=1pt,y=-1pt,font=\sffamily\fontsize{8.4}{10}\selectfont,inner sep=0pt,text=ink]
\fill[sea!7] (0,113) rectangle (452,135);
\node[anchor=west,text=muted] at (3,9) {System};
\node[text=muted] at (19,32) {42};
\node[text=muted] at (19,49) {43};
\node[text=ochre] at (19,66) {44};
\node[text=muted] at (19,83) {45};
\node[text=muted] at (19,100) {46};
\node[anchor=west,font=\bfseries\sffamily\fontsize{8}{9}\selectfont] at (2,124) {Median};
\node[font=\bfseries\sffamily\fontsize{9}{10}\selectfont] at (106,9) {\textcolor{sea}{A}\enspace Original axes};
\draw[muted!18,line width=0.38pt] (41,21) -- (41,136);
\node[font=\sffamily\fontsize{7.6}{9}\selectfont,text=muted] at (41,145) {$ -0.2$};
\draw[muted!18,line width=0.38pt] (65,21) -- (65,136);
\node[font=\sffamily\fontsize{7.6}{9}\selectfont,text=muted] at (65,145) {$ -0.1$};
\draw[muted!80,line width=0.6pt] (89,21) -- (89,136);
\node[font=\sffamily\fontsize{7.6}{9}\selectfont,text=muted] at (89,145) {$ 0.0$};
\draw[muted!18,line width=0.38pt] (113,21) -- (113,136);
\node[font=\sffamily\fontsize{7.6}{9}\selectfont,text=muted] at (113,145) {$ 0.1$};
\draw[muted!18,line width=0.38pt] (137,21) -- (137,136);
\node[font=\sffamily\fontsize{7.6}{9}\selectfont,text=muted] at (137,145) {$ 0.2$};
\draw[muted!18,line width=0.38pt] (161,21) -- (161,136);
\node[font=\sffamily\fontsize{7.6}{9}\selectfont,text=muted] at (161,145) {$ 0.3$};
\draw[sea!70,line width=1.3pt] (89,32) -- (139.15145,32);\fill[sea] (139.15145,32) circle (2.65pt);
\draw[sea!70,line width=1.3pt] (89,49) -- (113.06535,49);\fill[sea] (113.06535,49) circle (2.65pt);
\draw[ochre!70,line width=1.3pt] (89,66) -- (57.80625,66);\fill[ochre] (57.80625,66) circle (2.65pt);
\draw[sea!70,line width=1.3pt] (89,83) -- (103.49142,83);\fill[sea] (103.49142,83) circle (2.65pt);
\draw[sea!70,line width=1.3pt] (89,100) -- (160.55806,100);\fill[sea] (160.55806,100) circle (2.65pt);
\fill[ink] (113.06535,120) -- ++(4,4)--++(-4,4)--++(-4,-4)--cycle;
\node[anchor=west,font=\sffamily\bfseries\fontsize{8.6}{10}\selectfont] at (121.0653,124) {+0.100};
\node[font=\bfseries\sffamily\fontsize{9}{10}\selectfont] at (245,9) {\textcolor{sea}{B}\enspace Unrestricted mixing};
\draw[muted!18,line width=0.38pt] (180,21) -- (180,136);
\node[font=\sffamily\fontsize{7.6}{9}\selectfont,text=muted] at (180,145) {$ -0.2$};
\draw[muted!18,line width=0.38pt] (204,21) -- (204,136);
\node[font=\sffamily\fontsize{7.6}{9}\selectfont,text=muted] at (204,145) {$ -0.1$};
\draw[muted!80,line width=0.6pt] (228,21) -- (228,136);
\node[font=\sffamily\fontsize{7.6}{9}\selectfont,text=muted] at (228,145) {$ 0.0$};
\draw[muted!18,line width=0.38pt] (252,21) -- (252,136);
\node[font=\sffamily\fontsize{7.6}{9}\selectfont,text=muted] at (252,145) {$ 0.1$};
\draw[muted!18,line width=0.38pt] (276,21) -- (276,136);
\node[font=\sffamily\fontsize{7.6}{9}\selectfont,text=muted] at (276,145) {$ 0.2$};
\draw[muted!18,line width=0.38pt] (300,21) -- (300,136);
\node[font=\sffamily\fontsize{7.6}{9}\selectfont,text=muted] at (300,145) {$ 0.3$};
\draw[sea!70,line width=1.3pt] (228,32) -- (266.33024,32);\fill[sea] (266.33024,32) circle (2.65pt);
\draw[sea!70,line width=1.3pt] (228,49) -- (275.45978,49);\fill[sea] (275.45978,49) circle (2.65pt);
\draw[ochre!70,line width=1.3pt] (228,66) -- (216.74100,66);\fill[ochre] (216.74100,66) circle (2.65pt);
\draw[sea!70,line width=1.3pt] (228,83) -- (259.03840,83);\fill[sea] (259.03840,83) circle (2.65pt);
\draw[sea!70,line width=1.3pt] (228,100) -- (238.74249,100);\fill[sea] (238.74249,100) circle (2.65pt);
\fill[ink] (259.03840,120) -- ++(4,4)--++(-4,4)--++(-4,-4)--cycle;
\node[anchor=west,font=\sffamily\bfseries\fontsize{8.6}{10}\selectfont] at (267.0384,124) {+0.129};
\node[font=\bfseries\sffamily\fontsize{9}{10}\selectfont] at (384,9) {\textcolor{sea}{C}\enspace Mismatched time};
\draw[muted!18,line width=0.38pt] (319,21) -- (319,136);
\node[font=\sffamily\fontsize{7.6}{9}\selectfont,text=muted] at (319,145) {$ -0.2$};
\draw[muted!18,line width=0.38pt] (343,21) -- (343,136);
\node[font=\sffamily\fontsize{7.6}{9}\selectfont,text=muted] at (343,145) {$ -0.1$};
\draw[muted!80,line width=0.6pt] (367,21) -- (367,136);
\node[font=\sffamily\fontsize{7.6}{9}\selectfont,text=muted] at (367,145) {$ 0.0$};
\draw[muted!18,line width=0.38pt] (391,21) -- (391,136);
\node[font=\sffamily\fontsize{7.6}{9}\selectfont,text=muted] at (391,145) {$ 0.1$};
\draw[muted!18,line width=0.38pt] (415,21) -- (415,136);
\node[font=\sffamily\fontsize{7.6}{9}\selectfont,text=muted] at (415,145) {$ 0.2$};
\draw[muted!18,line width=0.38pt] (439,21) -- (439,136);
\node[font=\sffamily\fontsize{7.6}{9}\selectfont,text=muted] at (439,145) {$ 0.3$};
\draw[sea!70,line width=1.3pt] (367,32) -- (376.84663,32);\fill[sea] (376.84663,32) circle (2.65pt);
\draw[sea!70,line width=1.3pt] (367,49) -- (412.16392,49);\fill[sea] (412.16392,49) circle (2.65pt);
\draw[ochre!70,line width=1.3pt] (367,66) -- (328.86710,66);\fill[ochre] (328.86710,66) circle (2.65pt);
\draw[sea!70,line width=1.3pt] (367,83) -- (387.12418,83);\fill[sea] (387.12418,83) circle (2.65pt);
\draw[sea!70,line width=1.3pt] (367,100) -- (438.21686,100);\fill[sea] (438.21686,100) circle (2.65pt);
\fill[ink] (387.12418,120) -- ++(4,4)--++(-4,4)--++(-4,-4)--cycle;
\node[anchor=west,font=\sffamily\bfseries\fontsize{8.6}{10}\selectfont] at (395.1242,124) {+0.084};
\node[text=muted] at (245,163) {Difference in single-coordinate $R^2$ \enspace (within-pair selection minus control)};
\end{tikzpicture}
\endgroup
\caption{\textbf{Gains from selecting axes within jointly visible pairs.} Each point is a difference in matched single-coordinate $R^2$, averaged over two initializations of the same system. The three controls use the original coordinates, allow mixing across pairs, or replace the preceding frame with one from another trajectory. Diamonds show medians of paired differences.}
\label{fig:within}
\end{figure}
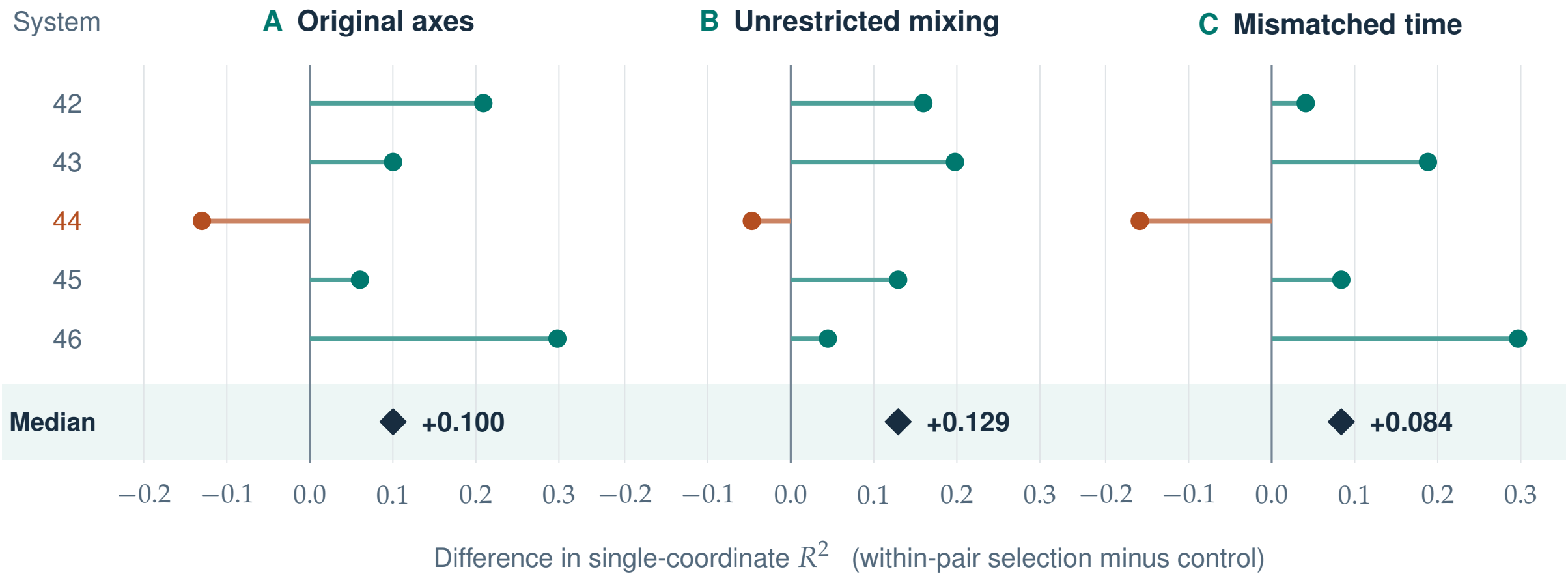

On these fresh trajectories, the original coordinates give a median single-coordinate $R^2$ of .870. Selecting axes within each pair raises it to .937, while full-code $R^2$ stays at .985. Computing the gain separately for each system before taking the median gives .100. The new basis makes information already in the code easier to recover from one coordinate.

Both the grouping and the temporal order matter (Figure~\ref{fig:within}). Rotating all four coordinates together after whitening the same residuals gives .798. Keeping the groups but taking the preceding frame from another trajectory at the same time and visibility pattern gives .853. The same four systems favor within-pair selection in all three comparisons. In system 44 the first pair remains jointly readable at about .98, but the fitted objective is nearly flat and the weaker axis falls below .43.

On the same within-pair residuals, FastICA \citep{fastica} improves on the original coordinates in all five systems (median paired gain .082). Its median $R^2$ is .963 versus .937 for the prespecified Student rule. The median paired difference (Student minus FastICA) is $+.002$, with system 42 favoring Student and 44 favoring FastICA (Tables~\ref{tab:nativearms}--\ref{tab:nativepaired} in Appendix~\ref{app:within}).

Several features of the simulator can distinguish those directions, including interventions. When we vary only the dependence between exogenous noise scales, independent switches give a small additional gain over shared switches, below the prespecified margin (Appendix~\ref{app:scaledependence}).
\clearpage

\section{Discussion}
When choosing an additional sensor, it matters which factors the existing sensors always measure together. Consider a block of $r+s$ factors that still admits arbitrary rotations. Measuring just $r$ of them removes $rs$ continuous degrees of freedom, even if the new sensor reports at exactly the same times as the others. For a fixed block size, a nearly even split removes the most ambiguity.

The corresponding design choice in a dataset is to record which factors a measurement covers. A consistent index can carry this information before anyone assigns it a physical name. Copying an object-level flag to every factor of the object adds no distinction within it.

\paragraph{Prediction errors as evidence}
Theorem~\ref{thm:main} uses both the measurements and how often each mode occurs. Our predictor uses complete transitions. If motion itself affects visibility, selecting those transitions can bias prediction errors even with an accurate model (Appendix~\ref{app:selection}).

For the 40 frozen encoders in Table~\ref{tab:arms}, none of the 70 eligible tests detected dependence between prediction errors and the preceding code after multiplicity correction. We examine the conditional mean given the physical state in~\eqref{eq:bridge} separately. Changing the available channels at a fixed state sometimes shifted shared coordinates, indicating approximate consistency across views (Appendix~\ref{app:frozencheck}).

\paragraph{From shared factors to object masks}
A single mask covers the cyclist's speed and position. Both remain readable from the cyclist slot, but extracting two coordinates can lose one of them. In Voronoi we can change which factors two images share. This finer supervision improves single-coordinate recovery. In Pong, paddles and scores are easier to recover than the ball. Physical readouts from a frozen encoder fail to transfer to new MOVi-C scenes (Appendices~\ref{app:interfaces} and~\ref{app:movi}). Learning the correspondence itself from unannotated video remains open.

\section{Conclusion}
Which factors a sensor measures together can determine whether we recover them individually. In the cycling simulation, separating speed from position lets us change how far the bicycle travels while nearly preserving its starting position. In Voronoi, changing the shared pairs at a fixed measurement budget improved single-coordinate recovery in all five systems. When the pairs stayed fixed, using prediction errors within each pair improved recovery in four.

The distinction between a factor and a group matters for video. A mask distinguishes the cyclist from the truck, but speed and position disappear together. Both quantities are accessible from the cyclist's coordinates in Crossing-R. Editing speed directly in this image representation while preserving position remains an open problem.

\begingroup\footnotesize
\paragraph{Data and code availability}
We use custom simulators, Voronoi and Pong \citep{citris}, Arm-Voronoi \citep{biscuit}, the NG and DMS settings described in Appendix~\ref{app:tfshort}, and Kubric MOVi-C \citep{kubric}. The appendices describe the protocols. We plan to release the custom simulators and the training and evaluation code upon publication.

\paragraph{Acknowledgments}
We thank Franz G\"otz-Hahn for his comments on Shang Gao's doctoral research proposal. We also thank the dataset creators and baseline authors for sharing their data and code.
This research was partly funded by the Hessian State Ministry for Higher Education, Research, Science and the Arts (HMWK) through the DyNaMo project within the LOEWE program (Kapitel 15 02, F\"orderbuchungskreis 2995, F\"orderprodukt 11 -- Landes-Offensive zur Entwicklung Wissenschaftlich-\"okonomischer Exzellenz).

\paragraph{Use of AI tools}
We used AI tools to refine the manuscript’s language and check the mathematical derivations and proofs, preparing code and comparing the text with experimental reports. The authors take responsibility for the paper.
\par\endgroup

\clearpage
\begingroup\footnotesize\setlength{\bibsep}{1.2pt}
\bibliographystyle{abbrvnat}
\bibliography{references}
\endgroup
\clearpage
\appendix
\begingroup
\linespread{0.935}\selectfont\setlength{\parskip}{0.5pt}\setlength{\abovedisplayskip}{7pt plus 2pt minus 2pt}\setlength{\belowdisplayskip}{7pt plus 2pt minus 2pt}
\section{Identification from the observed distribution}\label{app:identification}
We prove Theorem~\ref{thm:main} in four steps. The first two use only the full mode. The third brings the partial channels back into the argument. The last determines the exact set of rotations. The two models may use different scale variables, and their state distributions need not have densities.

\subsection{Comparing two predecessors}
Write $p,q$ for the innovation densities. Both are even, strictly positive, strictly decreasing along any ray from zero and vanishing at infinity. Both are real analytic. Indeed, for a complex argument $z$ the modulus of each Gaussian density in the mixture is bounded by
\[
 (2\pi c_-)^{-d/2}
 \exp\!\left(\frac{\|\operatorname{Im}z\|^2}{2c_-}
             -\frac{\|\operatorname{Re}z\|^2}{2c_+}\right).
\]
The bound permits integration over the mixing variable uniformly on compact sets. It also proves analyticity of convolutions of $p$ or $q$ with a bounded measurable function or a finite measure. A translate of either density is determined by its values on any open set, by analytic continuation and uniqueness of its maximum.

\paragraph{Conditional laws}
A full preceding record $G_\star(x)$ fixes the state at $x$ in one model and $h(x)$ in the other. The two conditional laws of the entire next record agree for almost every such record. In fact they agree for all $x\in D$. To see this, use bounded continuous test functions on the disjoint union of the mode-specific Euclidean record spaces. Each conditional expectation is continuous in $x$ by continuity of the means, readouts and weights and dominated convergence, including after composition with $h$. The past law weighted by $w_\star$ has full relative support on $D$. Equality therefore extends to $D$ for each test function, and these functions determine the laws.

Put $u=F(x)$ and $a(x)=\widetilde F(h(x))$. Restrict the next record to the full mode and use the two full readouts to pull the measures back to state coordinates. With $\#$ denoting pushforward, this gives
\begin{equation}
 h_\#\!\left[w_\star(y)p(y-u)\,\dd y\right]
   =\widetilde w_\star(s)q(s-a(x))\,\dd s . \label{eq:subprob}
\end{equation}
The two measures live on $D$ and $\widetilde D$ before alignment. Divide each side by the corresponding measure at $x_0\in D$ in the Radon--Nikodym sense. The derivative of a pushed-forward measure relative to another pushed-forward measure under the same measurable isomorphism is the original derivative composed with the inverse. The positive weights cancel. Continuity extends equality of the ratios to every $y\in D$, proving~\eqref{eq:ratio} without a Jacobian of $h$.

\paragraph{A mean can have several preimages}
If $F(x)=F(x')$, Eq.~\eqref{eq:ratio} gives identical translates of $q$ on $\widetilde D$. Hence $a(x)=a(x')$. The converse follows from uniqueness of translates of $p$. Thus $k(F(x))=a(x)$ defines an injection on $F(D)$. It is continuous. For $u_n\to u$ in $F(D)$, fix $y\in D$ in~\eqref{eq:ratio}. The numbers $q(h(y)-k(u_n))$ tend to a positive value, so $k(u_n)$ stays bounded. Every subsequential limit satisfies the same equation at every $y\in D$. Uniqueness of the translate on $\widetilde D$ forces the limit to be $k(u)$.

\subsection{Recovering a common affine map}
\paragraph{Matching the peaks}
Choose an open ball $U\subset D\cap F(D)$. The continuous injection $k$ maps $U$ onto an open set by invariance of domain. For fixed $y\in U$, the left side of~\eqref{eq:ratio} is maximized over centers $u\in U$ at $y$. The corresponding maximum of $q(h(y)-k(u))$ is interior to $k(U)$. Strict decrease along rays forces $k(y)=h(y)$. Dividing by the equality at this maximum gives
\begin{equation}
 \frac{p(y-u)}{p(0)}
 =\frac{q(h(y)-h(u))}{q(0)},\qquad u,y\in U . \label{eq:peaks}
\end{equation}

\paragraph{Recovering local distances}
Let $D_V=\diag(V_i)$, $c_V=(\det D_V)^{-1/2}$. The Hessian
\[
 G_p=-\nabla^2\log p(0)=\frac{\E[c_V D_V^{-1}]}{\E c_V}
\]
is positive definite. Write $\|\cdot\|_p$ and $\|\cdot\|_q$ for the norms defined by $G_p$ and its counterpart. A second-order expansion of the logarithms in~\eqref{eq:peaks} gives
\[
 \|h(y)-h(u)\|_q=(1+o(1))\|y-u\|_p .
\]
The remainder is uniform for small increments on compact segments, since the expansion at zero is uniform in direction and $h$ is uniformly continuous on each such segment. Subdivide a segment in $U$ into equal parts, sum the image lengths and take the limit. The distance between the endpoints cannot increase. Choose a ball in $h(U)$ around the image of an interior point and a smaller ball $W\subset U$ around that point whose image lies in the first ball. Segments joining any two images from $W$ remain in $h(U)$. Applying the same bound to $h^{-1}$ on these segments proves equality of distances on $W$.

Fix a point of $W$ and $d$ linearly independent short displacements from it. Polarization identifies the Gram matrix of their images, which are therefore independent. Inner products against this basis determine the image of every other displacement. Thus $h=k=\Psi$ on $W$ for an invertible affine map $\Psi z=Tz+b$.

\paragraph{Continuing in the transition mean}
Fix any $y\in D$ and take the reference center $F(x_0)\in W$. Equation~\eqref{eq:ratio} now gives
\[
 p(y-u)=c_y q(h(y)-\Psi u),\qquad u\in W,
\]
for a positive constant $c_y$. Both sides are analytic in $u$, so equality holds on $\R^d$. Integrating over $u$ gives $c_y=|\det T|$. Comparing the peaks as functions of $u$ gives $h(y)=\Psi y$ on every component of $D$. Varying $u$ yields $p(v)=|\det T|q(Tv)$ for every $v$, hence $\widetilde\epsilon\stackrel d=T\epsilon$. For any $x\in D$, substitution in~\eqref{eq:ratio} gives $q(\Psi y-a(x))=q(\Psi y-\Psi(F(x)))$ on $D$. Uniqueness of translates gives the mean identity. Continuity extends that identity to $\overline D$. Only the innovation densities needed to be analytic.

\subsection{Recovering each partial channel}
Fix a mode $m$ and a bounded continuous test function $\phi$ on its record space. Put $K(y)=w_m(y)\phi(G_m(y))$ and define $\widetilde K$ analogously. At every full predecessor $x\in D$ the two conditional next-record laws agree. Changing variables with $\Psi$ and using the symmetry of $p$ gives
\begin{equation}
 (p*f)(u)=0\quad(u\in F(D)),\qquad f=K-\widetilde K\circ\Psi . \label{eq:convolution}
\end{equation}
The left side vanishes on a ball and is analytic, so it vanishes everywhere. To justify deconvolution for this bounded continuous $f$, note that
\[
 \widehat p(\xi)=\E\exp(-\xi^\top D_V\xi/2)>0 .
\]
Take a smooth compactly supported $\chi$ equal to one near zero. The inverse Fourier transform $\psi_n$ of $\chi(\cdot/n)/\widehat p$ is a Schwartz function. Fubini gives $0=\psi_n*(p*f)=(\psi_n*p)*f$. The last kernel $\psi_n*p$ is a dilation of the inverse transform of $\chi$, an integrable function of integral one. These dilations form an approximate identity. At every continuity point they recover $f$, proving $f=0$.

The test $\phi=1$ identifies $w_m$ on all of $\R^d$. Separating tests identify $G_m$ wherever $w_m>0$. Fix a component $j$ there and abbreviate $P=P_{mj}$. Within an open set of positive access, vary $y$ by a small vector in $\ker P$. Its channel reading stays fixed. Injectivity of $\widetilde g_{mj}$ on the retained coordinates implies $PT(I-P)=0$. This argument uses the individual channels even if several report simultaneously.

\subsection{Which rotations can survive?}\label{app:blocks}
The two innovation covariances give $TT^\top=I$. For every channel, $T$ maps $\ker P$ into itself, hence onto itself by dimension. Orthogonality then preserves its orthogonal complement. Thus $T$ commutes with $P$, so nonzero entries connect only identical visibility signatures.

For $a\ne0$ define $f_a(v)=\exp(-a^2v/2)$. The squared entries $q_{ij}=T_{ij}^2$ form a doubly stochastic matrix. Using the conditional Gaussian law of the first model,
\begin{equation}
 C_a(T\epsilon)=\sum_i\E f_a\!\left(\sum_j q_{ij}V_j\right)
 \ \le\ \sum_{ij}q_{ij}\E f_a(V_j)=C_a(\epsilon).
 \label{eq:contrast}
\end{equation}
Strict convexity makes the inequality strict if any row mixes profiles differing with positive probability. Since $\widetilde\epsilon\stackrel d=T\epsilon$, apply the same argument to $T^\top$ using the \emph{second} model's scale mixture. The reverse inequality forces equality. Thus every row uses columns from a single joint block. The row and column sums imply that a block of $k$ columns supports exactly $k$ rows. Reordering the rows within signatures yields~\eqref{eq:answer}. Weights $1/2,1/2$ give~\eqref{eq:gap}. The characteristic function of $T\epsilon$ is then the Laplace transform of the permuted variance vector at $(\xi_i^2/2)_i$. These arguments cover the nonnegative orthant, so uniqueness identifies the joint variance law up to that permutation.

\paragraph{Construction attaining the bound}
Choose any $T$ in~\eqref{eq:answer} and any $b$. Transform the past law by $\Psi$, set $\widetilde F=\Psi\circ F\circ\Psi^{-1}$ and take $\widetilde\epsilon=T\epsilon$. Equal profiles give a spherical conditional Gaussian within each block, and relabeling permutes the diagonal. Use $\widetilde w_m=w_m\circ\Psi^{-1}$ and, on each projected space, define
\[
 \widetilde g_{mj}(s)=g_{mj}\big(T^\top(s-P_{mj}b)\big).
\]
Because $T$ commutes with $P_{mj}$, the transformed channel at $\Psi z$ returns exactly the original reading at $z$. Coupling the access draws gives identical records. The full domains and mean images transform by the same invertible affine map, preserving the open-overlap condition. This proves Theorem~\ref{thm:main}. Fixing a particular physical readout or a known state-dependent access law can reduce this class.

\subsection{The law of the preceding state}\label{app:past}
After alignment by $\Psi$ the two systems have common observation channels and innovation law. For an event $E$ of the preceding record define
\[
 \lambda_E(B)=\Pr\{O\in E,\,F(Z)\in B\}.
\]
The joint event $O\in E,M^+=\star$, expressed in the full chart, has density $w_\star(y)(p*\lambda_E)(y)$. Divide by the positive weight on $D$. Continuity, analytic continuation, and the nonvanishing Fourier transform of $p$ identify the finite measure $\lambda_E$ globally. Hence the records determine the joint law of the preceding record and the next mean. Conversely, integrating the common next-record kernel against that joint law recovers the observed pair law.

\paragraph{Proof of Corollary~\ref{cor:linear}}
Equality of two affine functions on the open set $D$ gives $\widetilde A T=TA$ and $\widetilde A b=b$. This fixes the transition globally. If $1$ is not an eigenvalue, $b=0$. Taking $E$ to be the entire space identifies the law of $AZ$, and invertibility gives the law of $Z$. The independent innovation then determines the latent pair law. The construction above remains linear exactly when $\widetilde A b=b$.

\paragraph{Why a nonlinear mean may be unidentified outside the full domain}
Take $0<a<1$, standard Gaussian innovations in three dimensions and the stationary law $\mathcal N(0,I/(1-a^2))$. Let $G$ fix coordinate one and rotate the last two by an angle $\psi(x_1)$, a nonzero smooth bump of height less than one supported in $(-2,-1)$. The rotation preserves this law. Compare $F(x)=ax$ with $\widetilde F(x)=aG(x)$. Both means are smooth diffeomorphisms. Observe the entire state with probability $x_1^+/(1+x_1^+)$, using $x_1^+=\max(x_1,0)$ here, and otherwise observe only $x_1$. Couple the first past as $G(Z)$ and the second as $Z$. Past records agree and the next states coincide with shared innovations. The only affine extension of the full-view identity on $D=\{x_1>0\}$ is the identity, yet the two means differ elsewhere on a set of positive mass.

\paragraph{Why the preceding law may remain ambiguous}
Even when $D$ is dense, a mean with multiple preimages can conceal past mass. Take $F(x)=x^2$, standard Gaussian noise, the identity full view with probability $(x^2-1)^2/(1+(x^2-1)^2)$ and an empty record otherwise. Use the same Gaussian component of mass $.9$ in both past laws, with the remaining $.1$ at $1$ in one and $-1$ in the other. Neither atom yields a full view and both predict the same next mean. The two observed pair laws agree.

\subsection{External schedules with memory}\label{app:schedule}
Suppose instead that in both models the mode pair is independent of the entire latent pair, and $\Pr(M=\star,M^+=m)>0$ for each supported mode $m$, including $\star$. Retain the channel, innovation and overlap assumptions with $D=\R^d$. The observed law now directly determines the mode-pair probabilities. Conditional on $(\star,\star)$, Eq.~\eqref{eq:subprob} holds with both weights replaced by one. The proof of affinity is unchanged. Conditional on $(\star,m)$, Eq.~\eqref{eq:convolution} holds with $K=\phi\circ G_m$. This identifies each channel everywhere. The same block argument and construction apply with the original schedule. The support condition concerns pairs of modes, even if their marginal frequencies are known.

\subsection{What is lost by conditioning on consecutive full views?}\label{app:selection}
Consider a stationary Gaussian autoregression with unit innovation variance and coefficient $.8$. The full mode reports the state with probability $\exp(-z^2/2)$ and otherwise gives an empty record. At stationarity the joint precision of consecutive states is
$\left(\begin{smallmatrix}1&-.8\\-.8&1\end{smallmatrix}\right)$.
Conditioning on both records being full adds the identity to this matrix. The resulting precision is
\[
 \begin{pmatrix}2&-.8\\-.8&2\end{pmatrix}.
\]
Now use coefficient $.4$, the same innovation variance, the full reading $z/\sqrt{2}$ and an independent constant access probability $\sqrt{.36/1.36}$. The same precision describes its readings conditional on both views being full. The marginal access rates agree as well. Yet the probabilities of consecutive full views are
$\sqrt{.36/(4-.8^2)}$ and $.36/1.36$, respectively. The observed law retains a distinction that disappears from the conditional distribution used for prediction.

\section{Linear comparisons and the basis objective}\label{app:linear}
\subsection{An alternative with a calibrated full measurement}\label{app:anchor}
A linear calibration experiment gives another way to obtain the block result. It can dispense with the mean-image overlap in~\eqref{eq:overlap}. For this argument let $Z^+=AZ+\epsilon$ with any $A$, assume a nonsingular past covariance and zero conditional innovation mean, and retain~\eqref{eq:gsm} with positive integrable scales of unit mean. We need no uniform bounds on the scales here. Write $m$ for a single measured channel.

\begin{proposition}[Linear calibration]\label{prop:anchor}
Suppose both models contain a full-state measurement $x_*=Cz$ with unknown full-column-rank $C$ and common state dimension $d$. For each channel the joint law of $(x_*,x_m)$ is available, where $x_m=g_m(P_mz)$ is continuous and injective on the retained coordinates and each state support contains an open set. Suppose adjacent full measurements are available on a sample preserving the conditional mean, nonsingular past covariance and innovation law. Equal calibration and adjacent-full laws imply the block restriction~\eqref{eq:answer}.
\end{proposition}
\begin{proof}
The span of the full-measurement support is the column space of $C$. The two column spaces agree, so $T=\widetilde C^\dagger C$ is invertible and matching the full readings couples the states by $\widetilde z=Tz$. Each partial reading is a continuous deterministic function of the full reading. These functions agree almost surely and hence on the support. Varying hidden variables gives~\eqref{eq:zero}. Consecutive full measurements give the same coupling at both times. Conditional means and a nonsingular past covariance imply $\widetilde A=TAT^{-1}$, and the residuals satisfy $\widetilde\epsilon=T\epsilon$ under this coupling. The proof in Appendix~\ref{app:blocks} now applies. Conversely use $\widetilde C=CT^{-1}$ in the construction there, with zero translation.
\end{proof}

\paragraph{Shared emissions}
If all partial channels use the same matrix $C$ and report $CP_mz$, agreement gives $CP_m=CT^{-1}P_mT$. A left inverse of $C$ yields $TP_m=P_mT$. Tying the readouts in this way removes between-signature shears before using innovation statistics. The wheel-sensor calculation allows different readouts.

\subsection{Why the profiled Student loss selects the same blocks}\label{app:student}
The cosine contrast in~\eqref{eq:contrast} characterizes the admissible rotations. The profiled Student loss in the learner selects the same blocks at its population minimum.

Let $\ell_\theta$ be the negative log density of a centered Student distribution with parameters $\theta=(\nu,s)$ in a common compact subset $\Theta$ of $(0,\infty)^2$. The set can encode a standardized scale as a function of $\nu>2$. Let $G\sim\mathcal N(0,1)$ and define
\begin{equation}
 g_\theta(v)=\E_G[\ell_\theta(\sqrt v G)]
 =c_\theta+\frac{\nu+1}{2}\E_G\log\!\left(1+\frac{vG^2}{\nu s^2}\right).
\end{equation}
For $v>0$ this function is strictly concave since $G\ne0$ almost surely. Compactness bounds the parameters away from zero and infinity. Since $\log(1+x)\le x$ for $x\ge0$ and $\E V_j=1$, the expectations below are finite and continuous in $\theta$, so the profile minima are attained.

For an orthogonal $Q$ define $q_{ij}=Q_{ij}^2$ and let $\theta_i^*$ minimize the population loss for row $i$. Conditional Gaussianity gives
\begin{align}
 \min_{\theta}\E\ell_\theta((Q\epsilon)_i)
 &=\E g_{\theta_i^*}\left(\sum_j q_{ij}V_j\right)\nonumber\\
 &\ge\sum_j q_{ij}\E g_{\theta_i^*}(V_j)
 \ \ge\sum_j q_{ij}\min_{\theta}\E g_\theta(V_j).
 \label{eq:jensen}
\end{align}
The first inequality is strict if two positive weights fall on unequal profiles with positive probability. Summing and using the column sums of $q$, we have $F(Q)\ge F(I)$ for the population analog of~\eqref{eq:student}. Equality holds precisely for rows mixing only equal profiles, including arbitrary orthogonal motion within such blocks and row permutations. Restricting $Q$ to equal-signature blocks gives the transformations in~\eqref{eq:answer}. For whitened residuals $u=O\epsilon$ from Proposition~\ref{prop:ols}, the argument applies to $QO$.

\begin{corollary}[Quantitative separation with bounded scales]\label{cor:bound}
Assume additionally that $V_j\le M$ almost surely. Set
\[
 \kappa=\min_{(\nu,s)\in\Theta}\frac{\nu+1}{2}
    \E_G\left[\frac{G^4}{(\nu s^2+M G^2)^2}\right]>0.
\]
Then the population Student gap satisfies
\[
 F(Q)-F(I)\ \ge\
 \frac{\kappa}{2}\sum_i\sum_{j<k}q_{ij}q_{ik}\E[(V_j-V_k)^2].
\]
For a two-dimensional rotation by $\alpha$ the right side is
$\frac{\kappa}{4}\sin^2(2\alpha)\E[(V_1-V_2)^2]$.
\end{corollary}
\begin{proof}
Twice differentiating under the Gaussian expectation gives
$-g_\theta''(v)=\frac{\nu+1}{2}\E[G^4/(\nu s^2+vG^2)^2]\ge\kappa$.
Uniform domination follows from compactness and the Gaussian fourth moment. Strong concavity in the first step of~\eqref{eq:jensen} adds $\kappa/2$ times the weighted variance of the $V_j$ for that row. Expanding this variance as a sum over pairs and then summing over rows proves the result.
\end{proof}
The bound applies only under the additional upper bound on the scales. Neither this bound nor~\eqref{eq:gap} gives a universal finite-sample cutoff for learned residuals.

\subsection{When the transition mean has no interior}\label{app:counter}
Take $A=0$ and two independent coordinates with identical visibility. Let the first be standard Gaussian and the second a mixture of two centered Gaussians with positive unequal variances averaging to one. Draw the pair independently across time. Their variance profiles differ, hence the linear result permits no continuous rotation. For marginal distribution functions $F_i$, let $G_i=\Phi^{-1}\circ F_i$ with $\Phi$ the standard normal distribution function. The map $G$ applied componentwise produces independent standard Gaussians. The smooth invertible transformation
\[
 h=G^{-1}\circ R_{\pi/4}\circ G
\]
mixes both coordinates while preserving the original product law, a construction related to the distribution-preserving transformations of \citet{locatello}. The transformed sequence still has the same i.i.d.\ innovation law. Because the coordinates always occur together, a readout can absorb $h^{-1}$ whenever both appear. All records coincide. Here $F(D)=\{0\}$, so~\eqref{eq:overlap} fails. Even a full view at every step cannot recover the physical axes under these dynamics.

\section{When does a frozen predictor imply affine coordinates?}\label{app:rigidity}

The observation model compares two explanations of a data distribution. Here we fix a single encoder and ask when its prediction errors recover the innovations used in Proposition~\ref{prop:ols}. We give two sufficient conditions for linear state dynamics. The first uses a conditional mean and permits information loss. The second uses independence and assumes an invertible code.

Write $Z^+=AZ+\epsilon$, where $A$ is invertible, $Z$ has full support on $\R^d$, and $\epsilon$ is independent of $Z$. In this appendix $h$ denotes the composition of a fixed complete measurement with the encoder. We use the same deterministic map at both times. For a fixed affine predictor $y\mapsto Cy+b$, let
\[
 Y=h(Z),\qquad Y^+=h(Z^+),\qquad R=Y^+-CY-b.
\]

\subsection{A conditional mean given the physical state}

\begin{proposition}[Affine coordinates from a conditional mean]\label{prop:mean}
Suppose $\rho(A)<1$, $\E\|Z\|^2<\infty$, and $\epsilon$ is a centered diagonal Gaussian scale mixture with all conditional variances in $[c_-,c_+]$, where $0<c_-\le c_+<\infty$. Let $h:\R^d\to\R^q$ be continuous with $\|h(x)\|\le L(1+\|x\|)$. Then
\[
 \E[R\mid Z]=\E R\quad\text{almost surely}
 \quad\Longleftrightarrow\quad
 h(x)=Bx+e\ \text{for all }x,\quad BA=CB .
\]
In this case $R-\E R=B\epsilon$. If $q=d$ and $\cov(Y)$ is nonsingular, $B$ is invertible.
\end{proposition}

\begin{proof}
Set $f=h-h(0)$ and $Pf(x)=\E f(Ax+\epsilon)$. The growth bound gives continuity of $Pf$ by dominated convergence. The conditional mean and full support then give
\[
 Pf(x)=Cf(x)+a\quad(x\in\R^d),\qquad a=Pf(0).
\]
Let $W=\operatorname{span}\{f(x):x\in\R^d\}$. Both $a$ and $Cf(x)$ belong to $W$. If $W=\{0\}$ the claim follows immediately.

We first show that $C_W=C|_W$ is invertible. The innovation density $p$ is even, and the two variance bounds give Gaussian decay of every derivative, so $p$ is a Schwartz function. Writing $V$ for the random diagonal covariance, we have $\widehat p(\xi)=\E\exp(-\xi^\top V\xi/2)>0$. If $CW$ were a proper subspace of $W$, a nonzero linear functional $\ell$ on $W$ would vanish on $CW$. Thus
\[
 (p*(\ell f-\ell a))(Ax)=0
\]
for every $x$. As $A$ is onto, this convolution vanishes everywhere. The growth bound makes $\ell f-\ell a$ a tempered distribution. After Fourier transformation, testing the product against $\varphi/\widehat p$ for each smooth compactly supported $\varphi$ gives $\ell f=\ell a$ as distributions and hence everywhere by continuity. Evaluation at zero gives $\ell a=0$, contradicting the definition of $W$.

Now $G=p*f$ is smooth, and $\|D^kG(v)\|\le L_k(1+\|v\|)$ for each $k\ge1$ by integrating the growth bound against $\|D^kp\|$. Thus $f(x)=C_W^{-1}(G(Ax)-a)$ is smooth. Choose $\rho(A)<r<1$ and $K$ with $\|A^n\|\le Kr^n$. Iterate the operator $P$ using independent copies $\epsilon_j$ of the one-step innovation. For constants $a_n\in W$,
\[
 P^n f(x)=C_W^n f(x)+a_n=\E G(A^nx+\xi_n),
 \qquad \xi_n=\sum_{j=1}^{n-1}A^j\epsilon_j .
\]
The geometric bound implies $\sup_n \E\|\xi_n\|<\infty$. Differentiating under the expectation, justified on compact sets by the bound on $D^kG$, gives
\begin{align*}
 \|D^k f(x)\|
 &\le \|C_W^{-1}\|^n\|A^n\|^k L_k(1+\|A^n x\|+\E\|\xi_n\|)\\
 &\le K_k(1+\|x\|)\big(\|C_W^{-1}\|r^k\big)^n .
\end{align*}
Fix $k\ge2$ large enough that $\|C_W^{-1}\|r^k<1$. Letting $n$ tend to infinity gives $D^kf=0$ everywhere. Taylor's formula makes $f$ a polynomial, and the growth bound limits its degree to one. Substitution gives $BA=CB$, the residual identity and the converse. Finally $\cov(Y)=B\cov(Z)B^\top$ gives the rank claim.
\end{proof}

\paragraph{What the predictor must capture}
The hypothesis requires a constant conditional mean error for every preceding physical state up to null sets. The normal equations for least squares only impose orthogonality to the predictor's regressors. If the code retains the full state through a measurable inverse, conditioning on $Y$ is equivalent to conditioning on $Z$. The following example shows why the distinction matters.

\paragraph{A code can miss a state variable even with nonsingular covariance}
Take $A=\alpha\left(\begin{smallmatrix}0&1\\1&0\end{smallmatrix}\right)$ with $0<\alpha<1$, standard Gaussian innovations and the stationary law $\mathcal N(0,I/(1-\alpha^2))$. The code $h(x)=(x_1,|x_1|)$ has nonsingular covariance. Its next value depends only on $Z_2$ and $\epsilon_1$, both independent of $Z_1$. With $C=0$, even the entire residual is independent of $Y$, yet $\E[R_1\mid Z]=\alpha Z_2-b_1$.

\paragraph{A nonlinear shear with the same prediction loss}
Take independent stationary Gaussian autoregressions $U,W$ with zero means, unit variances and coefficients $\alpha,\alpha^2$, respectively. Use the invertible code
\[
 h(U,W)=\left(U,\frac{W+\lambda(U^2-1)}{\sqrt{1+2\lambda^2}}\right),\qquad 0<\alpha<1 .
\]
Since $\E[(U^+)^2-1\mid U]=\alpha^2(U^2-1)$, the predictor $C=\diag(\alpha,\alpha^2)$, $b=0$ is exact in conditional mean. For every $\lambda$, the code covariance is $I$ and $\E\|R\|^2=2-\alpha^2-\alpha^4$. A sensor that sees only $U$ still reads the first coordinate directly. For $\lambda\ne0$, the second coordinate grows quadratically and its conditional residual variance depends on $U^2$. Replacing $U^2$ by $\min(U^2,M^2)$ yields invertible Lipschitz codes that converge to $h$ in $L^2$ as $M\to\infty$. By contraction of conditional expectation their mean errors approach zero, while their distance to the closed subspace of affine functions stays bounded away from zero. The growth constants vary with $M$.

\paragraph{Stability also matters}
With $A=\diag(1,\exp(-1/2))$ and standard Gaussian noise, take $h(u,w)=(u,w+\sin u)$. Since $\E\sin(u+\epsilon_1)=\exp(-1/2)\sin u$, the nonlinear code has linear growth and satisfies $Ph=Ah$.

\subsection{Independence given an invertible code}

\begin{proposition}[Affine coordinates from independent residuals]\label{prop:indep}
Suppose $h$ is a homeomorphism of $\R^d$ onto $\R^d$ and $\epsilon$ has density $p\in W^{1,1}(\R^d)$, so its weak first derivatives are integrable. If $R$ is independent of $Y$, then $h$ is affine. This statement allows unstable $A$ and places no growth bound on $h$.
\end{proposition}

\begin{proof}
Let $\mu,\nu$ denote the laws of $\epsilon,R$ and $\tau_v$ translation by $v$. Conditioning on $Z$ gives
\[
 h_\#(\tau_u\mu)=\tau_{k(u)}\nu,\qquad
 k(u)=Ch(A^{-1}u)+b .
\]
Weak continuity on both sides and full support extend this identity to every $u$. Distinct translates of a probability measure differ, since its characteristic function is nonzero near zero. Thus $k$ is injective. As $h\circ A^{-1}$ is onto, $C$ must be invertible and $k$ a homeomorphism.

Put $\delta(v)=\operatorname{TV}(\mu,\tau_v\mu)$ and $N(v)=\|v^\top\nabla p\|_1/2$. The latter is a norm. A zero directional derivative would make all smooth mollifications and hence $p$ invariant under translation along that direction. Integrating directional derivatives of smooth approximations and passing to the $W^{1,1}$ limit yields $\delta(v)\le N(v)$ and
\[
 |\delta(v)-N(v)|\le
 \tfrac12\|v\|\sup_{\|w\|\le\|v\|}
 \|\nabla p(\cdot-w)-\nabla p\|_1=o(\|v\|).
\]
The maps $S_a(u)=k^{-1}(k(u)+a)$ preserve $\delta$ on differences by invariance of total variation under bijections. Divide the segment from $x$ to $y$ into $n$ equal steps. The image steps shrink uniformly by continuity. By norm equivalence, their summed $N$-length is at most $(1+o(1))n\delta((y-x)/n)\le(1+o(1))N(y-x)$. Taking limits and applying the inverse $S_{-a}$ proves that each $S_a$ is a surjective $N$-isometry.

The Mazur--Ulam theorem makes each $S_a$ affine. The maps commute and act transitively, so $N(S_a x-x)$ is constant in $x$. Any nonzero linear part of $S_a-I$ would give unbounded displacement. Thus each $S_a$ is a translation, and all translations occur. It follows that $k(x+v)-k(x)=k(v)-k(0)$ for every $x,v$. Continuity implies that $k$ is affine, and its defining equation makes $h$ affine.
\end{proof}

\paragraph{From affine coordinates to groups}
For a retained-code projection $M_m$, suppose $M_m h(x)$ is constant along each fiber of $P_m$ on a nonempty open set. For $h(x)=Bx+e$, variation along hidden coordinates then gives $M_m B(I-P_m)=0$. With a square full-rank code, corresponding projections, unit innovation covariance and exact centered residuals $B\epsilon$, Proposition~\ref{prop:ols} and Appendix~\ref{app:student} give the population basis result. These conditions apply to the transition law used for prediction. Selecting consecutive visible windows can change that law, and different combinations of sensors can induce different complete measurement maps.

\endgroup
\clearpage
\section{Visibility records in external systems}\label{app:transfer}

\subsection{Paired measurements in the Voronoi environments}
The four-factor CITRIS--Voronoi and six-factor BISCUIT--Arm-Voronoi environments share a rendering family \citep{citris,biscuit}. Each supplies five temporal graphs, indexed 42--46. In that order, the graphs have $(10,10,9,10,10)$ and $(18,13,13,16,16)$ lagged edges. We use the graphs to describe the systems and withhold them from the learner.

\paragraph{Sampling}
Each system contributes 512 training, 96 validation and 128 test sequences of 16 frames. For CITRIS--Voronoi we generated new trajectories with each system's original parameters. For Arm-Voronoi we sampled disjoint segments within the original partitions, so the latter evaluation reuses a historical test source. Within each split we kept the target sequences separate from two sets of donor sequences.

\paragraph{Constructing the pair}
Let $z$ be the target values before nonlinear color mixing, $m$ the binary retention mask and $d^{(r)}$ donor values for view $r$. We render each view from
\[
  m\odot z+(1-m)\odot d^{(r)},\qquad r\in\{1,2\}.
\]
Independent componentwise shuffles of donor values break the correspondence between the two views at replaced coordinates. Both views share the retained values. Replacing a measurement leaves the target trajectory and its future unchanged. Rewriting hidden values left all inputs to the color transformation unchanged and produced identical images in every sampled rendering check. Rewriting retained values changed 1,437 of 1,440 four-factor images and 719 of 720 six-factor images.

\paragraph{Access schedule}
We randomly order four blocks of four frames, balancing their positions. One block retains every factor and one retains none. The remaining blocks use complementary masks. For four factors the joint schedule always uses $1100$ and $0011$. The split schedule uses $1010$ and $0101$ on half the sequences and keeps the original pair on the rest. The split schedule changes which factors share a block. Across the full training set this gives all four factors distinct signatures. For six factors we draw a subset of size three and its complement. Every factor appears in eight frames, and the schedules agree on the number of retained factors at every time step. Each sequence contributes exactly three adjacent full-view pairs, giving 1,536 training transitions per system.

\paragraph{Learning from the pair}
We average-pool each $32\times32$ RGB frame to $8\times8$ and encode its 192 entries with a shared network of hidden widths 128 and 64. The normalized code has one scalar per factor. The loss combines reconstruction of both measured images, consistency across the pair (weight .1) and one-step prediction on full-view pairs (weight .03). Identity records apply consistency to the retained coordinates. Count records spread the same weight uniformly across coordinates. All arms know the complete-pair locations and omit measurement updates for fully replaced blocks.

The predictor has 32 hidden units. On Arm-Voronoi its two extra inputs are the action at the arrival frame or two zeros. We train with Adam at .002 for 80 epochs of 512-frame batches (960 updates). We reserve state labels for calibrating and scoring readouts after training. At test time the encoder receives a single image. This adaptation uses the two measured views to constrain which coordinates should agree. Its scores measure the resulting encoder directly, before any change of basis.

\clearpage
\subsection{Matching and system-level effects}\label{app:tfsystems}

We use quadratic ridge probes to read individual factors. The \emph{fixed} score uses the coordinate assigned to a factor before training. For the \emph{matched} score we fit a probe for each factor--coordinate pair on the first 60\% of validation sequences and score it on the remaining 40\%. The Hungarian algorithm maximizes the sum of these $R^2$ values subject to a one-to-one assignment. We freeze the assignment, refit the probes on all validation sequences and score the 2,048 clean test frames in each system. Both scores average over factors. The full-code probe receives all coordinates.

\begin{table}[!ht]
\caption{\textbf{Paired gains by temporal graph.} For four factors, $\Delta_I$ and $\Delta_C$ are split minus joint in matched $R^2$ with identities and counts, respectively. For six factors, the last three columns give identities minus counts in fixed $R^2$ with and without actions and in matched $R^2$ with actions. Each graph row averages paired differences over seeds 91741 and 91742. We then take the median of each column over graphs.}
\label{tab:tfgraphs}
\centering\small\setlength{\tabcolsep}{3pt}\renewcommand{\arraystretch}{1.05}
\begin{tabular*}{\linewidth}{@{\extracolsep{\fill}}lrrrrrr@{}}
\toprule
& \multicolumn{3}{c}{CITRIS--Voronoi} & \multicolumn{3}{c}{Arm-Voronoi} \\
\cmidrule(lr){2-4}\cmidrule(l){5-7}
Graph & $\Delta_I$ & $\Delta_C$ & $\Delta_I-\Delta_C$ & Action & No action & Matched \\
\midrule
42 & .25819 & .04616 & .21203 & .76387 & .78529 & .62369 \\
43 & .11249 & .05573 & .05676 & .57602 & .58356 & .43055 \\
44 & .10587 & $-$.01047 & .11634 & .79027 & .78832 & .62284 \\
45 & .10466 & $-$.00031 & .10497 & .73139 & .73605 & .63614 \\
46 & .30258 & $-$.04193 & .34451 & .68931 & .69066 & .52177 \\
\midrule
Median & .11249 & $-$.00031 & .11634 & .73139 & .73605 & .62284 \\
Excl.\ 42 & .10918 & $-$.00539 & .11066 & .71035 & .71335 & .57231 \\
\bottomrule
\end{tabular*}
\end{table}

The two prespecified contrasts were $\Delta_I$ on CITRIS--Voronoi and the fixed-coordinate gain with actions on Arm-Voronoi. Both were positive in all five systems (Table~\ref{tab:tfgraphs}). We report medians with and without system 42 because we used it for implementation checks. The median paired change in full-code $R^2$ for the first contrast was $+.00085$. An earlier four-factor experiment used a different schedule and training objective. Its mean correlation coefficient (MCC) improved in only three of five systems and declined slightly on average.

\paragraph{Interaction with the record}
We subsequently computed $\Delta_I-\Delta_C$ within each graph to check whether the schedule effect depends on access to identities. All five differences in differences were positive, with median $+.11634$ ($+.11066$ excluding system 42). On Arm-Voronoi the corresponding interaction between actions and identities was $-.00466$, positive in one system. Adding actions when identities were already available changed the fixed score by a paired median of $-.00077$.

\paragraph{Assignment audit}
After scoring the models, we also inspected the factor-to-coordinate permutation selected on validation. Under a fixed cyclic shift of the mask, 20/20 fits (ten split Voronoi and ten action-conditioned Arm-Voronoi) followed $j\mapsto (j+1)\bmod d$, with $d$ factors. In joint Voronoi we undid the shift where applicable. Across the ten correct and ten shifted fits, 80/80 factor assignments remained within the original pairs $\{0,1\}$ and $\{2,3\}$. Under split access all ten fits with correct records matched each factor to its designated coordinate. With correct Arm-Voronoi records the only system--seed pair that departed from the identity mapping was system 46, seed 91742. In both action settings the factor-to-coordinate map was $(0,4,2,3,1,5)$, exchanging indices 1 and 4 in zero-based notation.

\clearpage
\subsection{Readouts and reference models on common frames}\label{app:tfbaselines}

\begin{table}[!ht]
\caption{\textbf{Single-image readout in the two Voronoi environments.} Entries are medians over five systems. Fixed, matched and full are quadratic $R^2$ on clean images. Partial uses the clean-image assignment and probes on the first view of half-visible frames, scoring each factor only when retained (512 frames per factor per system). MCC uses a separate validation match by absolute correlation. A dash indicates no prescribed scalar assignment.}
\label{tab:tfmodels}
\centering\small\setlength{\tabcolsep}{3pt}\renewcommand{\arraystretch}{1.05}
\begin{tabular*}{\linewidth}{@{\extracolsep{\fill}}lrrrrr@{}}
\toprule
Training condition & Fixed & Matched & Full & Partial & MCC \\
\midrule
\multicolumn{6}{@{}l}{\emph{CITRIS--Voronoi, four factors}} \\
Joint, count & .2009 & .5132 & .9327 & .5109 & .6194 \\
Joint, identities & .4476 & .8684 & .9863 & .8659 & .9209 \\
Joint, cyclic shift & .2694 & .7945 & .9869 & .7948 & .8743 \\
Split, count & .3363 & .5247 & .9351 & .5235 & .6183 \\
Split, identities & .9842 & .9842 & .9878 & .9815 & .9891 \\
Split, cyclic shift & .0266 & .9842 & .9872 & .9822 & .9903 \\
\addlinespace
CITRIS-VAE, clean & \na & .9897 & .9936 & .9896 & .9925 \\
CITRIS-VAE, masked & \na & .9674 & .9856 & .9697 & .9833 \\
Split count code + CITRIS-NF & \na & .6543 & .9417 & .6402 & .8060 \\
Split count code + CaRiNG & \na & .2042 & .4580 & .1606 & .3937 \\
\midrule
\multicolumn{6}{@{}l}{\emph{Arm-Voronoi, six factors}} \\
No action, count & .1541 & .3197 & .8117 & .3510 & .4103 \\
No action, identities & .8832 & .8959 & .9544 & .8641 & .9349 \\
Action, count & .1748 & .3182 & .8149 & .3536 & .4101 \\
Action, identities & .8803 & .8967 & .9543 & .8586 & .9348 \\
Action, cyclic shift & .0329 & .9337 & .9640 & .9246 & .9580 \\
\addlinespace
BISCUIT-VAE, clean & \na & .9896 & .9919 & .9879 & .9924 \\
BISCUIT-VAE, masked & \na & .9518 & .9733 & .9545 & .9760 \\
Count code (no action) + BISCUIT-NF & \na & .3688 & .8534 & .3558 & .5789 \\
\bottomrule
\end{tabular*}
\end{table}

Each system contributes two fits per condition. We tested six conditions in Voronoi and five in Arm-Voronoi. Of the 110 fits, 30 use a cyclic shift. Correct minus shifted records gave paired median gains of $.95842$ and $.84787$ on the fixed score for split Voronoi and action-conditioned Arm-Voronoi. With validation matching the differences were $-.000064$ and $-.00128$. The latter varied from $-.04461$ to $+.07708$ across systems. A fixed permutation changes which slot represents a factor while preserving the consistency of that assignment across training sequences.

\paragraph{Training information}
We re-evaluated archived clean and masked VAE checkpoints from the upstream models used in \citet{tco}. CITRIS had intervention targets and BISCUIT had actions. Training sets, capacities and optimization budgets differed from our paired runs. For the shared-code comparisons we used seed 91741 in each system, encoded the first view with the corresponding count model, and trained CITRIS-NF with four arrival targets or BISCUIT-NF with the two action components. The numerical CaRiNG adaptation used the first ten frames of each training sequence in order. These 15 fits use a common input code within each domain. Three CITRIS-NF native factor allocations were empty. The six-coordinate BISCUIT-NF code lacks the extra dimension required for its native grouping rule. Table~\ref{tab:tfmodels} uses the same one-to-one evaluation for all methods.

\clearpage
\subsection{Short histories and observations without a direct carrier}\label{app:tfshort}

In the NG system of \citet{caring}, the current observation has two components for three state variables. A short history can provide evidence about the third variable through the dynamics. We test whether telling the learner which of the two observed components was retained improves the alignment of its three coordinates. The DMS temporal sparsity experiment \citep{lachapelle} addresses a separate question. Given pairs of consecutive measurements, does adding a prediction objective to framewise reconstruction improve single-coordinate readout?

\begin{table}[!ht]
\caption{\textbf{Short-sequence controls.} Each panel fixes one generating system and varies initialization. Values are medians over five runs. Matched and full use quadratic ridge probes. MCC uses validation matching by absolute correlation. The archived models have their original training protocols.}
\label{tab:tfshort}
\centering\small\setlength{\tabcolsep}{4pt}\renewcommand{\arraystretch}{1.05}
\begin{tabular*}{\linewidth}{@{\extracolsep{\fill}}lrrr@{}}
\toprule
Training condition & Matched $R^2$ & Full $R^2$ & MCC \\
\midrule
\multicolumn{4}{@{}l}{\emph{NG, two observed components, three factors}} \\
Clean reconstruction & .5462 & .9188 & .7188 \\
Clean reconstruction + prediction & .6160 & .9241 & .7519 \\
Paired, count & .5739 & .9289 & .7244 \\
Paired, identities & .8290 & .9236 & .8964 \\
Archived CaRiNG & .8415 & .9407 & .9027 \\
\midrule
\multicolumn{4}{@{}l}{\emph{DMS, twenty observed components, ten factors}} \\
Framewise reconstruction & .2822 & .8470 & .5259 \\
Reconstruction + prediction & .2210 & .8497 & .4496 \\
Archived DMS & .6041 & .9890 & .7450 \\
\bottomrule
\end{tabular*}
\end{table}

\paragraph{NG}
We fixed the observation map and dynamics at seed 12 and drew 8,192 training, 1,024 validation and 2,048 test sequences of ten frames. The encoder used the current and preceding observations, so we skipped the initial frame in scoring. At four sampled times per training sequence, we replaced one observed component with two independent donor draws to form a pair. Both learners knew the counts and complete times. The identity loss acted on the retained coordinate, while the count loss distributed the weight across the first two coordinates. Neither applied a pair constraint to the third.

The gains underlying the paired comparison in Table~\ref{tab:tfshort} were $.2679$, $.2551$, $.0038$, $.2484$ and $.3341$. Factor medians were $.9323$, $.9041$ and $.6407$, with the lowest score on the variable that lacked a direct measurement. Adding prediction to clean reconstruction improved three runs, with a paired median gain of $.0077$.

\paragraph{DMS}
We sampled 32,768 training, 4,096 validation and 8,192 test pairs from the corresponding original splits. The encoder saw one frame at a time. We computed prediction loss only within a pair. The changes in matched $R^2$ were $-.0390$, $-.0418$, $-.1103$, $-.0976$ and $+.0148$. No access labels entered either arm. The archived DMS model knew the latent dimension and the number of edges (55). Only one archived run and none of the ten new fits reached the validation criterion for graph scoring, an absolute correlation of at least .5 for every matched factor.

Across both experiments we trained the new models with 64 hidden units, a standardized bottleneck and Adam at .002 for 40 epochs, using batches of 256 sequences. Where applicable, prediction and pair consistency had weights .03 and .1. The five initializations (42--46) provide replication within a single system per domain.

\clearpage
\section{Stable correspondence across trajectories}\label{app:correspondence}

A global label shift preserves the correspondence across trajectories. We compared it with a uniform permutation drawn independently for each training trajectory and fixed across epochs, the correct labels, and the count-only loss.

\paragraph{Paired design}
We used new CITRIS--Voronoi trajectories and disjoint Arm-Voronoi segments, with the split schedule of Appendix~\ref{app:transfer} and actions throughout Arm-Voronoi. The 80 fits shared image pairs, complete transitions, initial parameters and minibatches within each system and seed. Only the weights of the paired consistency loss changed. We matched coordinates once per model on validation data and gave the encoder a single image at test time.

\begin{table}[!ht]
\caption{\textbf{Changing the correspondence in the paired loss.} Test $R^2$ medians over five systems after averaging two initializations. Partial uses the matched coordinate on half-visible frames where the target is retained.}
\label{tab:identitychange}
\centering\small
\begin{tabular*}{\linewidth}{@{\extracolsep{\fill}}llrrrrr@{}}
\toprule
& & \multicolumn{2}{c}{Single coordinate} & \multicolumn{2}{c}{Full code} & \\
\cmidrule(lr){3-4}\cmidrule(lr){5-6}
Environment & Record & Designated & Matched & Linear & Quadratic & Partial \\
\midrule
CITRIS--Voronoi & Correct & .9847 & .9847 & .9831 & .9884 & .9819 \\
& Global shift & .0233 & .9848 & .9805 & .9880 & .9814 \\
& Per trajectory & .1945 & .5578 & .8295 & .9448 & .5680 \\
& Count only & .2270 & .5751 & .8296 & .9438 & .5644 \\
\midrule
Arm-Voronoi & Correct & .9169 & .9169 & .9099 & .9531 & .9025 \\
& Global shift & .0379 & .9278 & .9271 & .9650 & .9250 \\
& Per trajectory & .2017 & .3334 & .7356 & .8388 & .3619 \\
& Count only & .1964 & .3542 & .7307 & .8496 & .3419 \\
\bottomrule
\end{tabular*}
\end{table}

All ten shifted fits in each environment followed the one-place cycle, so a single validation assignment recovered the correspondence. Against per-trajectory permutations the matched gain exceeded the prespecified .05 median margin, with five positive systems against a minimum of four in each environment (two-sided exact sign test, $p=.0625$ each).

\begin{table}[!ht]
\caption{\textbf{Global shift minus per-trajectory permutation.} System means of paired differences in matched and full-code quadratic $R^2$. System 42 served as the pilot.}
\label{tab:identitypaired}
\centering\small\setlength{\tabcolsep}{3pt}
\begin{tabular*}{\linewidth}{@{\extracolsep{\fill}}llrrrrrrr@{}}
\toprule
Environment & Readout & 42 & 43 & 44 & 45 & 46 & Median & Excl.\ 42 \\
\midrule
CITRIS--Voronoi & Matched & .4280 & .4718 & .3923 & .5392 & .3697 & .4280 & .4321 \\
& Full & .0447 & .0636 & .0409 & .0446 & .0275 & .0446 & .0428 \\
Arm-Voronoi & Matched & .5944 & .5870 & .5948 & .4966 & .5425 & .5870 & .5648 \\
& Full & .0969 & .1627 & .1303 & .0905 & .1047 & .1047 & .1175 \\
\bottomrule
\end{tabular*}
\end{table}

Both full-code gains exceeded the .03 tolerance. Stable correspondence thus affected how well a probe could recover the factors even when it had access to every coordinate. With $k$ of $d$ factors visible, uniform permutation assigns each coordinate expected weight $k/d$ and preserves the batch denominator. At fixed parameters the expected loss therefore equals the count loss. Relative to counts, per-trajectory permutation changed matched $R^2$ by a paired median of $-.0064$ on CITRIS--Voronoi and $+.0107$ on Arm-Voronoi.

\clearpage
\section{Selecting axes in frozen Voronoi representations}\label{app:within}

We froze the ten original CITRIS--Voronoi encoders trained with joint visibility of $\{0,1\}$ and $\{2,3\}$ and correct records. After a 12-frame burn-in, each new trajectory contains masks $1111$, $0000$, $1100$ and $0011$ for four frames each in balanced random order. Each system supplies 1,536 fully observed transitions from 512 training trajectories.

\paragraph{Estimating directions}
We fit an affine predictor by least squares using all four preceding coordinates, so lagged effects can cross blocks. We whiten the residuals separately in each block, optimize~\eqref{eq:student} and apply the resulting linear map to the encoded states. The unrestricted fit uses the same residuals for four-dimensional whitening and rotation. For mismatched predecessors we refit the predictor after shifting predecessors by one trajectory within each time and complete mask pattern, keeping arrival frames fixed. The static fit uses just those arrival states. The random control samples one independent uniform angle in $[0,\pi)$ per whitened block.

\begin{table}[!ht]
\caption{\textbf{Native dynamics.} The first two columns of scores use a global assignment or two within-pair assignments. Weak gives the lower of two globally matched single-axis $R^2$ values in each pair. Joint uses the lower of the two readouts from both designated columns, which may lose their original meaning under unrestricted rotation. All entries are five-system medians.}
\label{tab:nativearms}
\centering\small\setlength{\tabcolsep}{3pt}
\begin{tabular*}{\linewidth}{@{\extracolsep{\fill}}lrrrrrr@{}}
\toprule
& \multicolumn{2}{c}{Matching} & \multicolumn{2}{c}{Weak} & \multicolumn{2}{c}{Joint} \\
\cmidrule(lr){2-3}\cmidrule(lr){4-5}\cmidrule(l){6-7}
Transformation & Global & In pairs & 0,1 & 2,3 & 0,1 & 2,3 \\
\midrule
Original coordinates & .8698 & .8698 & .7589 & .7395 & .9793 & .9809 \\
Block whitening & .8649 & .8649 & .7293 & .7794 & .9793 & .9809 \\
Random block rotation & .8411 & .8411 & .7857 & .7279 & .9793 & .9809 \\
Static Student & .8530 & .8530 & .7748 & .6815 & .9793 & .9809 \\
Mismatched predecessors & .8531 & .8531 & .7744 & .6848 & .9793 & .9809 \\
Within-block Student & .9370 & .9370 & .9666 & .9582 & .9793 & .9809 \\
Unrestricted Student & .7978 & .7724 & .6245 & .7134 & .6651 & .7721 \\
Within-block FastICA & .9627 & .9627 & .9738 & .9516 & .9793 & .9809 \\
\bottomrule
\end{tabular*}
\end{table}

\noindent We fit quadratic probes on 57 validation trajectories, choose the assignment on the remaining 39 and refit probes on all 96. Global matching is primary. We average over four factors on 2,048 clean images from 128 test trajectories. Median full-code $R^2$ was .9851 in all eight conditions.

\begin{table}[!ht]
\caption{\textbf{Paired differences in global single-coordinate $R^2$.} We average each difference over two initializations per system. The first three rows are the prespecified primary comparisons.}
\label{tab:nativepaired}
\centering\small\setlength{\tabcolsep}{3pt}
\begin{tabular*}{\linewidth}{@{\extracolsep{\fill}}lrrrrrrr@{}}
\toprule
Contrast & 42 & 43 & 44 & 45 & 46 & Median & Excl.\ 42 \\
\midrule
Student $-$ original & .2090 & .1003 & $-.1300$ & .0604 & .2982 & .1003 & .0803 \\
Student $-$ unrestricted & .1597 & .1977 & $-.0469$ & .1293 & .0448 & .1293 & .0870 \\
Student $-$ mismatched & .0410 & .1882 & $-.1589$ & .0839 & .2967 & .0839 & .1360 \\
\midrule
Student $-$ FastICA & .1616 & $-.0023$ & $-.2119$ & .0120 & .0023 & .0023 & .0000 \\
FastICA $-$ original & .0473 & .1026 & .0819 & .0484 & .2959 & .0819 & .0922 \\
\bottomrule
\end{tabular*}
\end{table}

Within-block Student cleared the three median margins (.02, .02 and .05) with four of five systems improving in each comparison (two-sided exact sign test, $p=.375$ each). Against within-block FastICA, its paired mean was $-.0076$. The last row is descriptive. Appendix~\ref{app:axescontrols} compares other choices of basis.

\clearpage
\subsection{Dependence between exogenous scales}\label{app:scaledependence}

We multiplied the independent Gaussian draws by $(1+2B)/\sqrt{1.8}$, where $B$ is Bernoulli with probability .10. The scale law has unit second moment. Each step drew one switch per pair or one per factor for both ordinary transitions and intervention resets, including burn-in. The two runs shared initial states, base draws, intervention targets and times, donor indices and masks. Instantaneous effects, nonlinear transformations and rendering followed the original generator.

Across 58,880 retained frames per condition, switch agreement within a pair was 1 under shared scales and .8182 under independent scales (expected .82). The corresponding disturbance variances before soft clipping were .17035 and .17026, compared with .17035 in the native generator. Interventions and asymmetric dynamics can still orient the axes under shared scales.

\begin{table}[!ht]
\caption{\textbf{Transfer of directions.} We estimated predictors and axes under shared (S) or independent (I) switches, then evaluated both on native (N) and respective source images. We report median globally matched single-coordinate $R^2$ and the paired gain of within-block Student over whitening.}
\label{tab:scaletransfer}
\centering\small\setlength{\tabcolsep}{3pt}
\begin{tabular*}{\linewidth}{@{\extracolsep{\fill}}lrrrrrrr@{}}
\toprule
& & & \multicolumn{3}{c}{Student} & & \\
\cmidrule(lr){4-6}
Fit $\to$ test & Original & Whitened & Mismatched & Block & Full & FastICA & Gain \\
\midrule
S $\to$ N & .8698 & .8615 & .8646 & .9419 & .7902 & .9418 & .0829 \\
I $\to$ N & .8698 & .8622 & .8844 & .9710 & .9386 & .9546 & .0931 \\
S $\to$ S & .8648 & .8558 & .8661 & .9428 & .7906 & .9426 & .0805 \\
I $\to$ I & .8658 & .8570 & .8857 & .9688 & .9403 & .9503 & .0940 \\
\bottomrule
\end{tabular*}
\end{table}

\begin{table}[!ht]
\caption{\textbf{Incremental value of independent switches on native images.} We subtract gains over whitening within each initialization before averaging the two differences per system.}
\label{tab:scaleinteraction}
\centering\small\setlength{\tabcolsep}{3pt}
\begin{tabular*}{\linewidth}{@{\extracolsep{\fill}}lrrrrrr@{}}
\toprule
Gain over whitening & 42 & 43 & 44 & 45 & 46 & Median \\
\midrule
Shared & .1962 & .0776 & $-.0905$ & .0829 & .2930 & .0829 \\
Independent & .2189 & .0931 & .0890 & .0829 & .3035 & .0931 \\
Independent minus shared & .0227 & .0156 & .1795 & $-.0001$ & .0105 & .0156 \\
\bottomrule
\end{tabular*}
\end{table}

The median interaction fell short of the prespecified .0200 margin despite four positive systems ($p=.375$, two-sided sign test). On each generator's own images it was .0146. Both sets of directions transferred to native images, gaining .0963 and .0949 over the original code. The extra benefit from independent scales remains uncertain.

\paragraph{Direction sensitivity in system 44}
On native trajectories, the first pair's weaker single-axis scores fell to .381 and .425 after Student selection, although its joint scores remained .982 and .980. In each run the fitted degrees of freedom reached the upper bound of 1,000 on both axes. A further $45^\circ$ rotation changed the training cost by only $8.6\times10^{-6}$ and $1.8\times10^{-5}$, compared with about .012 in the second pair. This post hoc check suggests a nearly flat objective in the first pair. FastICA achieved .903 and .943 on its weaker axis.

\paragraph{Numerical checks}
Parallel FastICA used a log-cosh contrast after block whitening and tolerance $10^{-5}$. One of 60 fits reached 1,000 iterations (shared scales, system 46, seed 91741, pair $\{2,3\}$). We kept its last finite estimate. Reusing 20 native readouts left 300 distinct evaluations of ten frozen encoders across the two experiments.

\clearpage
\begingroup
\small
\section{Residuals and measurement modes in frozen encoders}\label{app:frozencheck}

Equation~\eqref{eq:bridge} concerns an unselected transition. We use the simulator to separate the effect of selecting complete transitions from that of changing the record at a fixed physical state.

\paragraph{Sampling}
For all 40 structured models with linear dynamics (four settings, seeds 330--339), we used the stored preprocessing, encoder and post-freeze affine predictor. Parameter and buffer hashes agreed before and after inference. We drew 2,048 independent 100-step trajectories per innovation law, sharing a Gaussian pool across three sensor settings. We examined the transition from step 49 to 50. We forced every device on at both steps for the first 256 trajectories and compared them with the first 256 for which the union of the available devices covered every factor at each step.

\begin{table}[!ht]
\caption{\textbf{Frozen residuals under two sampling rules.} Eligible counts refer to natural coverage. Entries are medians over ten models, with forced and natural samples in that order. Energy is the mean of $\|R\|^2$, differenced within model (natural minus forced).}
\label{tab:checkfrozentwo}
\centering\rsmall
\begin{tabular*}{\linewidth}{@{\extracolsep{\fill}}lrrrr@{}}
\toprule
Setting & Eligible & Kernel alignment & $10^3 J_{\rm gap}$ & Energy change\\
\midrule
Camera, Gaussian & 854 & .0434 / .0462 & $+.147$ / $+.460$ & $-.0180$\\
Camera, shocks & 936 & .0402 / .0430 & $+.018$ / $-.175$ & $+.0167$\\
Speed only, Gaussian & 854 & .0436 / .0385 & $+.150$ / $+.038$ & $-.0101$\\
Joint sensing, Gaussian & 914 & .0443 / .0442 & $+.193$ / $+.437$ & $-.0102$\\
\bottomrule
\end{tabular*}
\end{table}

We resampled entire trajectories from the common pool 2,000 times and repeated both selections in each draw. All 40 percentile intervals (95\%) for the energy difference included zero. When we instead kept the naturally selected transitions fixed and changed only the record, the median differences were zero in both camera settings, $+.00097$ with speed alone and $+.00842$ with joint sensing.

\paragraph{Dependence and conditional means}
For the preceding code $Y$ and residual $R=Y^+-CY-b$, let $K$ and $L$ be centered Gaussian kernel matrices, each with bandwidth equal to the median positive pairwise distance in its sample. We used $\mathrm{HSIC}=\langle K,L\rangle_F/n^2$ and report alignment $\langle K,L\rangle_F/(\|K\|_F\|L\|_F)$. If $k$ of 1,999 random permutations of whole residual vectors gave at least the observed statistic, the one-sided $p$-value was $(1+k)/2000$.

The joint sensor takes exactly half the eligible measurements across the pool. This quota couples the natural records across trajectories, so exchangeability under permutation is uncertain. We report descriptive statistics for those ten samples and reserve their places in the 80-test Holm family with $p=1$. Among the remaining 70 tests (40 forced and 30 natural), the smallest raw $p$ was .0255 and all adjusted values were 1. None rejected independence at the 5\% level. We did not calibrate the power of these tests.

To examine the conditional mean given the physical state directly, we used a centered Gaussian kernel $M$ on $Z$ and a centered linear kernel $T$ on $R$. The descriptive statistic
$J_{\rm gap}=(\langle M,T\rangle_F-\operatorname{tr}(M)\operatorname{tr}(T)/(n-1))/n^2$
subtracts the mean under permutation and can have either sign. Neither diagnostic establishes the population equality in~\eqref{eq:bridge}.

\paragraph{Compatibility across modes}
Flipping unmeasured coordinates at fixed access left the inputs and retained codes unchanged in 35,070 natural and 74,240 constructed comparisons, counting repeated encoders. Switching from a partial to a full record of the same state, however, changed shared coordinates by up to .2414 and .2461 RMS across modes. Thus the generator respects the mask exactly while the learned coordinates depend on context.

At each of 32 full-view states per model, central differences with steps $10^{-3}$ and $10^{-4}$ times $\max(1,|z_j|)$ gave rank six relative to $10^{-4}$ of the largest singular value (1,280 model--state pairs, a local check). Finally, we rotated $(v,p)$ by $45^\circ$ in innovation units, conjugated the dynamics and inverted the rotation at measurement. Over 99 steps on 256 joint-sensing trajectories, all modes agreed and the maximum absolute discrepancies in records, codes and residuals were $1.91$, $3.10$ and $2.92$ times $10^{-6}$.
\clearpage
\section{Nonlinear latent dynamics}\label{app:nd}

We added a nonlinear displacement to the latent transition. Because the predictor remains affine, both prediction errors can inherit this displacement even when the innovations are independent.

\paragraph{Dynamics and sensors}
Let $\sigma_i$ be the unconditional standard deviation of innovation $i$, and $e_i$ its coordinate vector. With $c=.5/\sqrt{2}$, the primary setting uses $(a,b)=(c,c)$ in
\[
 Z^+=AZ+g(v)(a\sigma_v e_v+b\sigma_p e_p)+\epsilon,\qquad
 g(v)=\frac{\sqrt{2}\,[\cos(2v)-e^{-2}]}{1-e^{-4}} .
\]
The linear control uses $(0,0)$. In camera setting S, shocks independently replace the ordinary signal and speed innovations with probability .05 each (shock standard deviation 2). Control N retains signal shocks but gives speed a Gaussian innovation of equal variance. With ordinary Gaussian innovations, a speed-only (U) or joint (J) device supplements the same camera on identical trajectories.

\paragraph{Replication}
Ten worlds shared a graph but differed in measurement maps and trajectories. Each had 512 training, 160 validation and 160 test trajectories of 100 steps after 64 burn-in steps. Two initializations (88101 and 88102) gave 160 fits across both dynamics and four settings. N and J each added 19 primary calibration worlds (76 fits). Four stress tests on S and U added 160 fits, for 396 total. The six-dimensional, four-slot encoder retained both reconstruction losses, prediction weight .2, scale weight .1 and 1,600 updates including 400 warm-up steps. Frozen selection was unchanged.

We split fully visible validation windows 60/40 for quadratic ridge readout and one-to-one matching, then refit on all such windows before test. Scores $G=\joint$ and $W=\weaker$ take the weaker of the two readings for $(v,p)$ using both assigned coordinates or one each. We formed contrasts within initialization, then took medians within and across worlds.

\begin{table}[!ht]
\caption{\textbf{Recovery on new trajectories.} Scores before and after frozen selection. The last column counts worlds with both $G\geq .95$ and $W\geq .90$ after selection.}
\label{tab:ndresults}
\centering\rsmall
\begin{tabular*}{\linewidth}{@{\extracolsep{\fill}}llrrr@{}}
\toprule
Dynamics & Sensor and innovation law & $G$, raw / selected & $W$, raw / selected & Both\\
\midrule
Linear & S, camera shocks & .9826 / .9826 & .5796 / .9800 & 10/10\\
Linear & U, speed only & .9855 / .9855 & .8684 / .9842 & 10/10\\
Primary & S, camera shocks & .9740 / .9796 & .6181 / .9513 & 8/10\\
Primary & U, speed only & .9839 / .9839 & .9597 / .9824 & 10/10\\
Primary & N, Gaussian speed & .9792 / .9792 & .6505 / .8296 & 5/10\\
Primary & J, joint sensing & .9876 / .9876 & .6467 / .8629 & 5/10\\
\bottomrule
\end{tabular*}
\end{table}

\paragraph{Recovery criterion}
Project $g(v)$ on $(1,Z)$ using training states and let $\rho$ be the test variance of the remainder $u$. The residual nonlinear amplitude $\nu=\sqrt{(a^2+b^2)\rho}$ reached .406 in S and .440 in U, above the prespecified .30. Both met the required eight worlds for joint recovery, including when assignment was restricted to the cyclist slot. The two misses in S had $(G,W)=(.9712,.8783)$ and $(.9474,.8642)$.

\paragraph{Evidence for a direction}
On held-out full transitions, subtracting the selected Student cost from the cost at a further $45^\circ$ gave .08463 (S), .00335 (N) and .00048 (J), with directions and tails fixed on training residuals. We ranked S and N against 19 N worlds and J against 19 J worlds. With $k$ calibration values at least as large, $(1+k)/20\leq .10$ flagged all ten S worlds ($p=.05$) and none in N or J (minima .35 and .25), meeting targets of at least eight in S and at most two each in N and J. U uses second moments alone.

Rotating $(v,p)$ by $45^\circ$ in innovation units and conjugating the full system preserved every mode and record in all 156 N and J replays (80 main, 76 calibration fits). All ten primary worlds per control retained $G\geq .95$ under both labelings. Median within-world absolute changes in $W$ were .266 in N and .151 in J.

\clearpage
\subsection{Temporal controls, physical edits and model mismatch}\label{app:ndedit}

For the 20 primary camera-shock encoders we refit the affine predictor after cyclically reassigning predecessors across trajectories within time and endpoint-mask strata. The median weaker-axis score fell from .9513 to .4032. Selection on the same arrival codes alone yielded .4016.

\begin{table}[!ht]
\caption{\textbf{Paired changes in ten worlds.} Intervals use 10,000 whole-world bootstrap draws. All contrasts were positive in 10/10 worlds (one-sided sign $p=2^{-10}$, Holm-adjusted $p=.00488$).}
\label{tab:ndcontrasts}
\centering\rsmall
\begin{tabular*}{\linewidth}{@{\extracolsep{\fill}}llrr@{}}
\toprule
Outcome & Contrast & Median & 95\% interval\\
\midrule
$W$, camera shocks & Selected minus raw & .2973 & [.2028, .4118]\\
$W$, speed only & Selected minus raw & .0228 & [.0189, .0261]\\
Immediate spillover, camera shocks & Raw minus selected & .5500 & [.3469, .6585]\\
Immediate spillover, speed only & Raw minus selected & .2952 & [.2747, .3389]\\
$W$, camera shocks & Correct minus reassigned past & .5223 & [.4660, .5806]\\
\bottomrule
\end{tabular*}
\end{table}

\paragraph{Edits}
We calibrated on full views from the first 80 validation trajectories and took one full camera anchor per test trajectory (160 per fit). We set $v$ or $p$ to $\pm .5$, paired futures by innovation and compared the nonlinear simulator to affine propagation, normalizing errors by RMS intervention dose.

For speed edits in S and U, immediate spillover fell from .6454 to .0775 and .4130 to .1187, respectively. Both ratios of medians (.120 and .287) met the .70 ceiling. For position edits, spillover fell from .3840 to .1628 in S and stayed at .1093 in U. After selection the speed target errors were .1553 and .1434. Under shared calibration the maximum change across both types of edit was $5.56\times10^{-17}$ (tolerance $10^{-6}$). For speed edits, joint effect errors over steps 0--5 fell from .6655 to .3749 in S and .5387 to .3902 in U. Step-10 errors fell from .9094 to .8517 and .9519 to .8697.

The joint criterion also required at least eight positive worlds per contrast in Table~\ref{tab:ndcontrasts} and a median gain of at least .05 in each $W$ contrast. Only the gain in U fell short, despite meeting the recovery criterion. Its unselected median was already .9597, and individual gains ranged from .0112 to .0328.

\paragraph{Shear from an omitted nonlinear term}
In physical coordinates the errors are $\epsilon_v+a\sigma_v u$ and $\epsilon_p+b\sigma_p u$. Since $u$ depends only on the past, the population slope of the latter on the former is $d=(\sigma_p/\sigma_v)ab\rho/(1+a^2\rho)$. We varied $(a,b)$ or replaced $g$ by $\sin(2v)/\sqrt{(1-e^{-8})/2}$ to vary the mismatch.

\begin{table}[!ht]
\caption{\textbf{Stress tests.} Counts use the thresholds in Table~\ref{tab:ndresults}. For U, we compare $d$ with the measured physical residual slope and the slope through the origin of immediate position change on speed dose after selection.}
\label{tab:ndstress}
\centering\rsmall
\begin{tabular*}{\linewidth}{@{\extracolsep{\fill}}lcrrrrrrr@{}}
\toprule
Drift & $(a,b)$ & S count & S $W$ & U count & U $W$ & $d$ & Measured & Response\\
\midrule
Linear & $(0,0)$ & 10/10 & .980 & 10/10 & .984 & .0000 & .0015 & .0094\\
Primary & $(c,c)$ & 8/10 & .951 & 10/10 & .982 & .0790 & .0793 & $-.0010$\\
Reversed & $(c,-c)$ & 9/10 & .979 & 10/10 & .974 & $-.0893$ & $-.0900$ & $-.1093$\\
Speed only & $(.5,0)$ & 10/10 & .979 & 9/10 & .981 & .0000 & $-.0012$ & $-.0825$\\
Doubled & $(2c,2c)$ & 0/10 & .791 & 10/10 & .987 & .2040 & .2063 & .0870\\
Odd & $(c,c)$ & 9/10 & .956 & 10/10 & .988 & .0763 & .0775 & .0490\\
\bottomrule
\end{tabular*}
\end{table}

The formula tracks the physical residual slope, including its sign reversal. The learned response also depends on the encoder and calibration. With $b=0$, for instance, it was negative in nine worlds despite a predicted slope of zero. Doubling the drift left the pair readable in S ($G=.966$) while no world met both thresholds. U retained high single-axis accuracy, yet its step-10 effect error reached 1.332.
\endgroup

\clearpage
\section{Numerical protocols and additional comparisons}\label{app:grid}
\paragraph{Sampling and optimization}
The two-variable benchmark fixes the data (seed 742061, 192 training and 64 validation trajectories of 60 windows) and varies the initialization (602610--602619). Its camera reveals a nonlinear mixture of both factors or neither, independently of state. The auxiliary device supplies speed every window or two mixtures half the time. In Figure~\ref{fig:idea}C the speed innovation variance takes values .25 and 7.75 with probabilities .9 and .1. Dense seeds 330--339 vary the data and encoder initialization (offset 88237). Probe splits keep trajectories intact.

We run Adam for 1,600 updates and reset its state after step 400. We refit the affine predictor on complete training transitions and retain the lowest validation MSE on the fit half (10--120 epochs, .001 relative improvement, patience eight). We center the training residuals and refine each angular optimum within $\pm 0.5^\circ$. The sample-size study uses nested prefixes and adds an independent batch to reach 1,024 trajectories.

\begin{table}[htbp]
\caption{\textbf{The nine recovery criteria for the structured model.} $G$ scores the weakest group under natural partial visibility in dense data and the cyclist pair on camera-complete windows for two variables. $W$ is the weaker axis on fully observed windows. Group requires $G\ge .95$. The dual criterion adds $W\ge .90$.}
\label{tab:nine}\centering\rsmall
\setlength{\tabcolsep}{3pt}
\begin{tabular*}{\linewidth}{@{\extracolsep{\fill}}llcccc@{}}
\toprule
Condition & Criterion & Median $G$ & Min.\ $G$ & Median $W$ & Passes\\
\midrule
\multicolumn{6}{@{}l}{\emph{Two variables, fixed data}}\\
Camera, Gaussian & Group & .9884 & .9865 & .9410 & 10/10\\
Joint, Gaussian & Group & .9744 & .9725 & .6044 & 10/10\\
Speed only, Gaussian & Both & .9878 & .9785 & .9859 & 10/10\\
Camera, shocks & Both & .9788 & .9775 & .9781 & 10/10\\
Speed only, shocks & Both & .9841 & .9811 & .9818 & 10/10\\
\addlinespace[2pt]
\multicolumn{6}{@{}l}{\emph{Six variables, dense sensors}}\\
Camera, Gaussian & Group & .9790 & .9778 & .4654 & 10/10\\
Joint, Gaussian & Group & .9771 & .9697 & .3615 & 10/10\\
Speed only, Gaussian & Both & .9745 & .9647 & .9797 & 10/10\\
Camera, shocks & Both & .9790 & .9735 & .9752 & 10/10\\
\bottomrule
\end{tabular*}
\end{table}

Searching the unrestricted six-dimensional control code under camera shocks recovers the light and speed individually in 10/10 and 9/10 runs. Position shares a Gaussian subspace with $u,x,b$ and never passes alone. Using those four directions gives .954 for position, with 8/10 passes against a required 10/10.

\paragraph{Role of one-step prediction}
Without an encoder gradient from prediction, six of nine conditions passed. Restoring it in the two-variable camera-shock setting raised median pair $R^2$ from .932 to .979, with 10/10 passes versus 0/10. Table~\ref{tab:nine} combines 30 fits from this study with 60 new fits. The five additional sensor mixtures provide independent confirmation.

\paragraph{Speed-only access in the sparse model}
For Xu's two-variable model, the standard deviation of the position coordinate under speed-only access was .0061 times its full-access value with Gaussian innovations and .0032 with shocks. The corresponding ratios for true position were 1.0649 and 1.0748. Zero filling and the sparsity penalty could both contribute to the near-constant output.

\paragraph{Numerical baseline computation}
We used 7,457.4 CPU core-hours plus 18.9 for an excluded Xu run that folded time into the features. Eight Yao fits finished on CPUs. We reran 32 timeouts on an A100 with unchanged seeds and budget (19.64 GPU-hours). All scoring used CPUs.

\clearpage
\subsection{Information available to each numerical baseline}\label{app:baselines}
All 110 numerical baseline fits (40 Yao, 70 Xu) completed with verified input hashes and no algorithmic failures. We fit quadratic ridge probes on the first half of validation trajectories and score the second half on camera-complete windows.

\begin{table}[htbp]
\caption{\textbf{Seven matched conditions.} Each row has ten runs. $G$ measures the pair in Eq.~\eqref{eq:score}, $W$ the weaker axis and $v$ the matched speed coordinate. The cutoffs are .95, .90 and .90, respectively. In dense data $G$ here differs from the weakest group in Table~\ref{tab:nine}. Yao requires two views.}
\label{tab:fullbaseline}\centering
\small\renewcommand{\arraystretch}{1.02}\setlength{\tabcolsep}{3pt}
\begin{tabular*}{\linewidth}{@{\extracolsep{\fill}}llcccccc@{}}
\toprule
&&\multicolumn{3}{c}{Median $R^2$}&\multicolumn{3}{c}{Passes out of 10}\\
\cmidrule(lr){3-5}\cmidrule(l){6-8}
Condition & Method & $G$ & $W$ & $v$ & $G$ & $W$ & $v$\\
\midrule
\multicolumn{8}{@{}l}{\emph{Two variables}}\\
Camera, Gaussian & Ours & .9884 & .9410 & .9410 & 10 & 7 & 7\\
 & Xu & .9605 & .8836 & .8836 & 10 & 2 & 2\\
\addlinespace[3pt]
Joint, Gaussian & Ours & .9744 & .6044 & .6904 & 10 & 0 & 0\\
 & Yao & .8653 & .5066 & .7253 & 1 & 0 & 1\\
 & Xu & .8811 & .8192 & .8192 & 0 & 0 & 0\\
\addlinespace[3pt]
Speed only, Gaussian & Ours & .9878 & .9859 & .9959 & 10 & 10 & 10\\
 & Yao & .0771 & .0605 & .9545 & 0 & 0 & 10\\
 & Xu & .9679 & .9524 & .9524 & 10 & 10 & 10\\
\addlinespace[3pt]
Camera, shocks & Ours & .9788 & .9781 & .9781 & 10 & 10 & 10\\
 & Xu & .9477 & .8765 & .8765 & 0 & 1 & 1\\
\addlinespace[3pt]
Speed only, shocks & Ours & .9841 & .9818 & .9830 & 10 & 10 & 10\\
 & Yao & .0759 & .0624 & .9252 & 0 & 0 & 9\\
 & Xu & .9546 & .9360 & .9360 & 10 & 10 & 10\\
\addlinespace[3pt]
\midrule
\multicolumn{8}{@{}l}{\emph{Six variables, dense sensors}}\\
Camera, shocks & Ours & .9802 & .9752 & .9762 & 10 & 10 & 10\\
 & Xu & .5375 & .3607 & .5495 & 0 & 0 & 0\\
\addlinespace[3pt]
Speed only, Gaussian & Ours & .9807 & .9797 & .9917 & 10 & 10 & 10\\
 & Yao & .3052 & .2686 & .9980 & 0 & 0 & 10\\
 & Xu & .4020 & .2121 & .4187 & 0 & 0 & 0\\
\bottomrule
\end{tabular*}
\end{table}

\paragraph{Simultaneous views}
Yao uses only simultaneous complete readings, with shared dimension one for speed alone and two for joint sensing (100,001 updates, batch 4,096). We score the camera code. The registered target is shared speed or the shared pair, respectively. The shared-content result places no requirement on private position.

\paragraph{Sparse codes}
Xu's linear implementation uses single concatenated records without mask labels or temporal order (20,001 ExtraAdam steps, batch 6,144). Missing devices are zero-filled, a possible access cue. The piecewise-linear interface requires mask categories. Both the two-variable inverse hyperbolic sine and dense nonlinear sensors fall outside linear mixing. We targeted speed for the speed-only device and the pair otherwise.

\paragraph{Yao by training device}
For the dense setting, median speed / weaker axis / pair scores were .9980 / .2686 / .3052 for eight CPU fits and .9902 / .2647 / .3407 for two GPU fits. The two sets used different seeds, so the scores cannot isolate hardware effects.

\clearpage
\begingroup
\setlength{\intextsep}{6pt}\small
\section{Edits, forecasts and cross-object links}\label{app:use}
\paragraph{Physical edits}
We scale each edit by the slope of a shared affine readout along the chosen direction. Because all directions reach the same requested value under that readout, the error in the target change depends only on the initial readout error. With speed-only sensing, shear correction leaves the position-edit direction unchanged.

\begin{table}[!ht]
\caption{\textbf{Edits in the linear simulator.} Medians over ten seeds with 160 anchors each, normalized by the RMS true target change. The extra $45^\circ$ rotation changes the selected axes. The last two rows instead compare two equivalent ground truths under joint Gaussian sensing at fixed observations.}
\centering\small\setlength{\tabcolsep}{2pt}\renewcommand{\arraystretch}{1.02}\label{tab:moreedits}
\begin{tabular*}{\linewidth}{@{\extracolsep{\fill}}llrrrrrrr@{}}
\toprule
& & \multicolumn{2}{c}{Target error} & \multicolumn{3}{c}{Immediate spillover} & \multicolumn{2}{c}{Effect error, 0--5}\\
\cmidrule(lr){3-4}\cmidrule(lr){5-7}\cmidrule(lr){8-9}
Condition & Edit & Raw & Selected & Raw & Selected & Extra $45^\circ$ & Raw & Selected\\
\midrule
Camera, shocks & $v$ & .131 & .131 & .333 & .051 & .964 & .296 & .118\\
Camera, shocks & $p$ & .137 & .137 & .557 & .042 & 1.010 & .481 & .123\\
Speed only, Gaussian & $v$ & .073 & .073 & .490 & .075 & .970 & .409 & .088\\
Speed only, Gaussian & $p$ & .133 & .133 & .043 & .043 & 1.002 & .120 & .120\\
\midrule
Joint, original truth & $v$ & .127 & .127 & .177 & .674 & .366 & .192 & .553\\
Joint, rotated truth & $v$ & .127 & .127 & .845 & .134 & 1.134 & .753 & .157\\
\bottomrule
\end{tabular*}
\end{table}

\paragraph{Open-loop prediction}
For each of 30 condition--seed pairs, we use 256 calibration and 256 test trajectories with at most one fully visible start each. Both predictors propagate the full code over 30 unobserved steps. For each factor and horizon, the $\lceil.90(n+1)\rceil$-th smallest absolute error across $n$ calibration trajectories gives a marginal interval radius.

\begin{table}[htbp]
\caption{\textbf{Three-step position forecasts.} Structured / selected \np{} in validation SDs except coverage. Object interval score equals width plus 20 times the distance outside.}
\centering\rsmall\setlength{\tabcolsep}{2.8pt}
\begin{tabular*}{\linewidth}{@{\extracolsep{\fill}}lccccc@{}}
\toprule
Condition & Object RMSE & Full RMSE & Coverage & Width & Score\\
\midrule
Shocks & .424 / .579 & .423 / .441 & .895 / .906 & 1.410 / 1.924 & 1.776 / 2.469\\
Speed only & .537 / .670 & .535 / .545 & .898 / .906 & 1.795 / 2.252 & 2.239 / 2.819\\
Joint & .529 / .587 & .529 / .533 & .906 / .902 & 1.749 / 2.000 & 2.163 / 2.439\\
\bottomrule
\end{tabular*}
\end{table}

At step three, holding position fixed gives RMSE .501, .594 and .588 in row order, versus .399, .514 and .514 with true states and dynamics. At step 30 the object RMSE pairs are .949/.967, .987/.986 and .985/.982. Natural gaps in position measurements last under ten steps. Under joint sensing, $(v,p)$ balls of radii 1.236, 1.738 and 2.209 in standardized units cover .928, .896 and .891 at steps 3, 10 and 30.

\paragraph{Ranking links}
For each seed and condition we generate 512 fresh trajectories, replacing hidden cyclist readings using the truck's history. We calibrate on fully visible validation records and rank 12 directed links by lagged coefficients on complete pairs. The top-two rule uses the known edge count. The true edges are light to cyclist and cyclist to oncoming vehicle. A .15 cutoff missed all 60 true links even with true states.

\begin{table}[htbp]
\caption{\textbf{Median average precision over ten seeds.} Random sampling matches the complete-pair count.}
\centering\rsmall
\begin{tabular*}{\linewidth}{@{\extracolsep{\fill}}lcccc@{}}
\toprule
&\multicolumn{2}{c}{Complete pairs} & Random pairs & Top two correct\\
\cmidrule(lr){2-3}
Condition & Structured & \np{} & Structured & Structured / \np{}\\
\midrule
Camera, shocks & 1.000 & .833 & .583 & 10/10 \,/\, 4/10\\
Speed only, Gaussian & 1.000 & .542 & .833 & 10/10 \,/\, 1/10\\
Joint sensor, Gaussian & 1.000 & 1.000 & 1.000 & 10/10 \,/\, 6/10\\
\bottomrule
\end{tabular*}
\end{table}

\clearpage
\endgroup
\section{Image training, readouts and controls}\label{app:implementation}
\paragraph{Crossing-R}
We stack two RGB exposures as six channels and train for 200 epochs (Adam, .001, batch 128, seeds 760--763). We give unit weight to both the difference image and the paired objective and weight .1 to the covariance penalty. The prediction weight equals one tenth the initial reconstruction-to-prediction loss ratio over eight fixed batches. The seven access bits include truck lane in addition to the six evaluated factors. Appendix~\ref{app:examples} gives the window filters and object masks.

\paragraph{Eligibility}
Training frames with clear backgrounds supply the pixels for erasure. The stationary light never qualifies. All 110,021 moving-object rewrites that preserved eligibility left the erased records byte-identical (83,857 training and 26,164 validation). However, 41.65\% of truck rewrites lost eligibility. The median cyclist box measured $12\times9$ pixels, below the intended 12-pixel short side.

\paragraph{Readout}
We train one-dimensional MLP probes (two hidden layers of width 128, 100 epochs) on half the validation trajectories, assign dimensions on the other half and refit final probes on all 10,220 fully visible validation windows. We score 9,800 fully visible test windows. The scoring-set mean defines the zero of $R^2$, so an inaccurate probe can give a negative score. Finite probes can read a subset better than the full code. A second 24-dimensional design with decoder switches increased outside readout during development, whereas a six-dimensional code often misplaced truck position. We retained the original 24-dimensional design.

\begin{table}[htbp]
\caption{\textbf{All six Crossing-R factors under common assignment.} Each cell gives within / outside $R^2$ on the locked test windows, rounded to three decimals. Superscripts give available within-group scores when fewer than four. Outside scores use all four seeds.}
\centering\rsmall\setlength{\tabcolsep}{3pt}
\begin{tabular*}{\linewidth}{@{\extracolsep{\fill}}llccc@{}}
\toprule
Variable & Encoder & Jump & Do & Click\\
\midrule
Light $s$ & Structured & .928 / .317 & $.970^{3}$ / .449 & .948 / .446\\
 & \np{} & $.286^{2}$ / .732 & $.219^{2}$ / .884 & $.297^{1}$ / .901\\
Cyclist $v$ & Structured & .960 / .292 & .988 / .362 & .985 / .297\\
 & \np{} & .825 / .732 & .456 / .810 & .860 / .859\\
Cyclist $p$ & Structured & .990 / .369 & .994 / .278 & .992 / .387\\
 & \np{} & .965 / .753 & .789 / .771 & .977 / .855\\
Oncoming $u$ & Structured & .972 / .375 & .971 / .303 & .974 / .227\\
 & \np{} & .817 / .629 & .733 / .676 & .862 / .831\\
Oncoming $x$ & Structured & .988 / .265 & .991 / .291 & .990 / .361\\
 & \np{} & .923 / .620 & .734 / .666 & .937 / .668\\
Truck $b$ & Structured & .998 / .442 & .994 / .500 & .996 / .542\\
 & \np{} & .990 / .847 & .997 / .413 & .997 / .843\\
\bottomrule
\end{tabular*}
\end{table}

\paragraph{Validation ablation}
On Jump validation trajectories, assigned cyclist speed scored .8104 for \np{}, .8753 with natural gating alone and .9563 after adding erasure. Gating alone improved two of four pairs, whereas adding erasure improved all four (paired median $+.0904$). Section~\ref{sec:region} compares erasure and region supervision on independent trajectories.

\clearpage
\subsection{Speed readout with click actions}\label{app:click}
Click has 51,200 training and 16,000 validation windows (50,688 and 15,840 transitions). Each click aligns with the next window. Of 2,193 effective training clicks, 689 affect the light, 680 cyclist speed and 824 oncoming speed. All seven checks passed, including unchanged states, targets, actions and visibility after rendering. Training supplied 33,060 eligible erasures each for the cyclist and oncoming vehicle and 30,185 for the truck.

\begin{table}[htbp]
\caption{\textbf{Click scores on all six factors.} Medians use available scores and the common assignment unless marked as designed or native. Only seed 762 of \np{} assigns any dimension to the light. No completed BISCUIT-NF model assigns a native group to the truck.}
\label{tab:clickfull}
\centering\small\renewcommand{\arraystretch}{1.06}\setlength{\tabcolsep}{2pt}
\begin{tabular*}{\linewidth}{@{\extracolsep{\fill}}lrrrrrr@{}}
\toprule
Readout & Light $s$ & Speed $v$ & Position $p$ & Speed $u$ & Position $x$ & Truck $b$\\
\midrule
\multicolumn{7}{@{}l}{\emph{Structured encoder, four runs}}\\
Full & .9903 & .9896 & .9940 & .9765 & .9904 & .9982\\
Within & .9482 & .9854 & .9924 & .9743 & .9902 & .9964\\
Outside & .4457 & .2967 & .3872 & .2274 & .3607 & .5419\\
Designed, within & .9721 & .9873 & .9924 & .9732 & .9887 & .9968\\
Designed, outside & .1918 & .3108 & .4546 & .1919 & .2817 & .5733\\
\addlinespace[3pt]
\multicolumn{7}{@{}l}{\emph{Unstructured encoder \np{}, four runs}}\\
Full & .9819 & .9925 & .9939 & .9741 & .9893 & .9995\\
Within & .2965 & .8603 & .9775 & .8622 & .9372 & .9968\\
Outside & .9009 & .8590 & .8549 & .8314 & .6685 & .8428\\
\addlinespace[3pt]
\multicolumn{7}{@{}l}{\emph{Frozen \np{} with BISCUIT-NF, three completed runs out of four}}\\
Full & .8956 & .9542 & .9711 & .9171 & .9445 & .9948\\
Within & .1489 & .7570 & .7656 & .7949 & .7482 & .9883\\
Outside & .4990 & .3138 & .1605 & .1503 & .2416 & .2784\\
Native, within & .4621 & .6198 & .6601 & .6150 & .6130 & \na\\
Native, outside & .2388 & .2353 & .1373 & .3549 & .4894 & .9615\\
\bottomrule
\end{tabular*}
\end{table}

\begin{table}[htbp]
\caption{\textbf{Matched Click comparison for cyclist speed.} Seeds 760, 762 and 763 completed for all methods. Differences are medians of structured minus comparator within seed.}
\label{tab:clickpaired}\centering\rsmall\setlength{\tabcolsep}{3pt}
\begin{tabular*}{\linewidth}{@{\extracolsep{\fill}}lccccc@{}}
\toprule
Method & Full & Within & Outside & $\Delta$ within & $\Delta$ outside\\
\midrule
Structured & .9863 & .9851 & .3052 & \na & \na\\
\np{} & .9929 & .8715 & .7946 & $+.1136$ & $-.4894$\\
\np{} + BISCUIT-NF & .9542 & .7570 & .3138 & $+.2256$ & $+.0628$\\
\bottomrule
\end{tabular*}
\end{table}

Native BISCUIT-NF allocation in Table~\ref{tab:clickfull} uses the validation permutation callback. Despite full-code scores above .89 for every factor, the native speed allocation scores .6198 versus .7570 under common assignment. In the seed order of Table~\ref{tab:clickpaired}, the structured encoder improves the assigned score by $+.2256$, $+.3653$ and $+.2081$, while the outside changes are $+.0628$, $+.1474$ and $-.0912$. The median paired outside change has the opposite sign to the difference of medians ($-.0086$).

\paragraph{Inversion}
BISCUIT-NF seed 761 stopped at a singular matrix after completing validation at epoch 10. The other three fits selected epoch 200 and had maximum relative round-trip error $5.46\times10^{-7}$. Lower probe scores alone therefore cannot show loss of information. The four runs used 11.66 allocated A100 hours, including the failed fit. Probes and original-domain checks ran on CPUs.

\clearpage
\section{Paired controls and their units of analysis}\label{app:updates}
\subsection{Fixed representations and different predecessors}
The five sensor mixtures (731201--731205) and two initializations (88101--88102) are reused from Table~\ref{tab:worlds}. Within each split we group transitions by time and the two-window access pattern. We exclude singleton strata in all arms. A nonzero cyclic shift within each stratum supplies the mismatched predecessor. Both predictive arms have the same initialization, optimization budget and validation rules. The static arm bypasses prediction during selection. Ordinary prediction in encoder training is common to all arms.

\begin{table}[htbp]
\caption{\textbf{One selector evaluated against distinct truths.} Each triplet is pair $R^2$, weaker-axis $R^2$ and immediate speed spillover. Pass counts use the two readout thresholds. The left column of estimates pools ten fits. The right takes the median of two fits per world before summarizing across five worlds.}
\label{tab:pairing}\centering\rsmall
\setlength{\tabcolsep}{3pt}
\begin{tabular*}{\linewidth}{@{\extracolsep{\fill}}lcccc@{}}
\toprule
Source & Fit medians & Pass & World medians & Pass\\
\midrule
\multicolumn{5}{@{}l}{\emph{Camera shocks, original system}}\\
Adjacent & .986 / .982 / .045 & 10/10 & .986 / .981 / .043 & 5/5\\
Mismatched & .986 / .842 / .267 & 0/10 & .986 / .823 / .269 & 0/5\\
Current only & .986 / .841 / .267 & 0/10 & .986 / .825 / .269 & 0/5\\
\addlinespace
\multicolumn{5}{@{}l}{\emph{Joint Gaussian, original system}}\\
Adjacent & .991 / .872 / .337 & 3/10 & .991 / .843 / .302 & 0/5\\
Mismatched & .991 / .515 / .517 & 0/10 & .991 / .428 / .517 & 0/5\\
Current only & .991 / .517 / .517 & 0/10 & .991 / .435 / .517 & 0/5\\
\addlinespace
\multicolumn{5}{@{}l}{\emph{Joint Gaussian, observationally equivalent rotation}}\\
Adjacent & .984 / .644 / .431 & 1/10 & .984 / .602 / .450 & 0/5\\
Mismatched & .984 / .887 / .522 & 4/10 & .984 / .911 / .391 & 3/5\\
Current only & .984 / .885 / .527 & 4/10 & .984 / .911 / .392 & 3/5\\
\bottomrule
\end{tabular*}
\end{table}

Under shocks, using the true predecessor instead of a mismatched one improves the weaker axis by .159 and reduces spillover by .226 (paired medians). Joint readout changes by less than $2\times10^{-5}$. The final six rows reuse identical fits under two labelings.

\paragraph{Calibration}
The original 19 joint-sensor Gaussian worlds give $p_{\rm rank}=.05$ for each shock world and .45--.85 for joint sensing. To match the camera-only setup, we used 19 separate Gaussian camera worlds to calibrate the same five shock worlds and five new Gaussian controls. All shocks were flagged and the control ranks ranged from .15 to 1.00.

\paragraph{Reading separate coordinate scores}
Table~\ref{tab:axesdense} gives ten-fit medians. Joint pass counts appear in Table~\ref{tab:fullbaseline}.

\begin{table}[htbp]
\centering\rsmall
\caption{\textbf{Dense single-axis readouts.} Positions and speeds use distinct matched coordinates. Scores come from camera-complete windows.}
\label{tab:axesdense}
\begin{tabular*}{\linewidth}{@{\extracolsep{\fill}}lcccc@{}}
\toprule
Dense condition & Our speed & Our position & Xu speed & Xu position\\
\midrule
Camera, shocks & .9762 & .9772 & .5495 & .4581\\
Speed only, Gaussian & .9917 & .9797 & .4187 & .3661\\
\bottomrule
\end{tabular*}
\end{table}

\clearpage
\begingroup
\setlength{\intextsep}{8pt}
\setlength{\floatsep}{8pt}
\subsection{Object correspondence and target coverage}\label{app:objects}
We train for 200 epochs on identical erasure targets. Within-batch shuffling preserves 34.24--34.31\% of Jump and 22.30--22.37\% of Pong assignments. Validation probes score fresh Jump (seed 914601) and Pong trajectories (seeds 914001--914032, 128 frames each).

\begin{table}[htbp]
\caption{\textbf{Object-weighted scores on fresh trajectories.} We average over factors within each object, then over objects, and report seed medians. A fit passes if every factor reaches .90 in its designed slot.}
\centering\rsmall\label{tab:object-holdout}
\begin{tabular*}{\linewidth}{@{\extracolsep{\fill}}llcrrc@{}}
\toprule
Domain & Objective & Fits & Full code & Own slot & All pass\\
\midrule
Crossing-R & Aligned & 5 & .979 & .976 & 4/5\\
& Shuffled & 5 & .873 & .666 & 0/5\\
& \np{} & 4 & .969 & \na & \na\\
& Region, three objects & 4 & .686 & .742 & 0/4\\
& Region, four objects & 4 & .985 & .986 & 4/4\\
\midrule
Pong & Aligned & 5 & .895 & .915 & 0/5\\
& Shuffled & 5 & .901 & .880 & 0/5\\
& \np{} & 4 & .845 & \na & \na\\
\bottomrule
\end{tabular*}
\end{table}

\begin{table}[htbp]
\caption{\textbf{Aligned minus shuffled for each initialization.} Road denotes Jump. The last column isolates cyclist speed in its slot (post hoc). Seed 764 is new in both arms.}
\centering\rsmall\label{tab:object-seeds}
\begin{tabular*}{\linewidth}{@{\extracolsep{\fill}}lrrrrr@{}}
\toprule
Seed & Road full & Road slot & Pong full & Pong slot & Road speed\\
\midrule
760 & +.1051 & +.2472 & $-$.0144 & +.0087 & +.0045\\
761 & +.0230 & +.0359 & +.0134 & +.2726 & +.0114\\
762 & +.0036 & +.4510 & +.0267 & +.0391 & +.0758\\
763 & +.1243 & +.3337 & $-$.0153 & +.0353 & +.0155\\
764 & +.2054 & +.2792 & +.0102 & +.0513 & +.8902\\
\bottomrule
\end{tabular*}
\end{table}
\begin{figure}[htbp]
\centering\includegraphics[width=.81\linewidth]{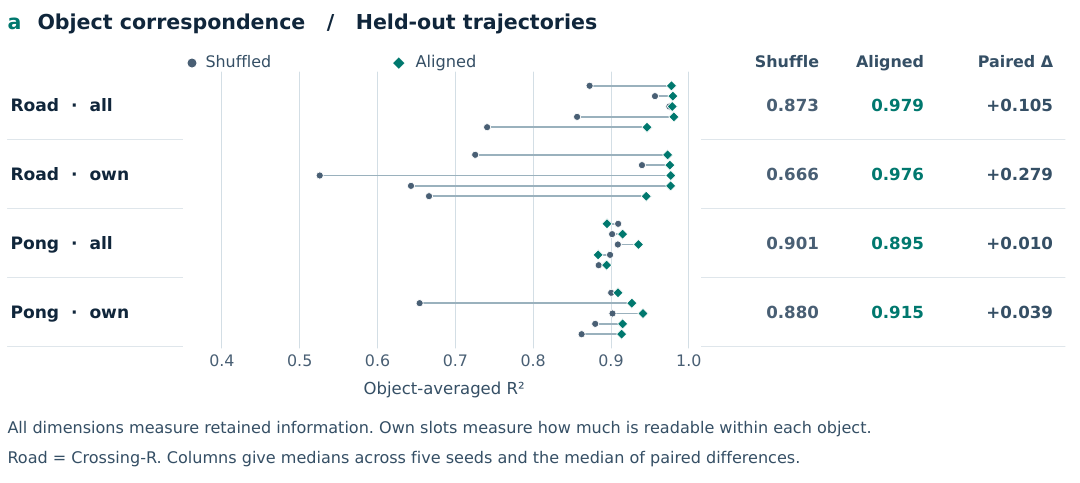}
\caption{\textbf{Object correspondence.} Lines connect runs with the same seed. \emph{Own} uses designed slots.}
\label{fig:correspond}
\end{figure}

One aligned Jump fit missed .90 on oncoming speed (.797 in its slot, .779 overall). Slot gains were .477 for the truck, .397 for the oncoming vehicle, .086 for the light and .009 for the cyclist. The speed gain alone was $+.016$ (Table~\ref{tab:object-seeds}). The full-code gain on Jump was .105. On Pong all five slot gains were positive, but the median of .039 missed the .05 criterion.

\clearpage
\endgroup
\subsection{Object coverage and slot gating}
For seeds 760--763 we expanded the region targets to include the light, sampling one eligible object uniformly per anchor. Across designed slots and the full code, the respective gains were .244 and .299 over moving objects alone, and .009 and .006 over aligned erasure. The moving-object mean changed by less than .0008 in every pair. In a separate control we kept erasure pairs fixed and varied gating on naturally incomplete records. The median change in designed-slot readout was $+.0004$ with two gains in four runs. Appendix~\ref{app:implementation} instead fixes gating and measures the effect of adding pairs on assigned speed.

\subsection{Frozen camera readout with auxiliary measurements}
Each device provides 51,200 training scalars for the same four frozen encoders trained without shocks. The 42,180 scalars coincident with a visible cyclist span 42,180 windows for the speed sensor and 21,090 for joint sensing. Physical speed is nonlinear in simulator state. After anchoring this direction and decorrelating innovations we retain the complementary direction of greatest state variance. For joint sensing we fit two directions to the mixed standardized state and whiten their innovations symmetrically. Validation labels name the axes. Test input comprises 11,160 fully visible camera windows.

\begin{table}[htbp]
\caption{\textbf{Image sensor holdout.} Quadratic scores per seed after correction. The first pair uses the entire eight-dimensional slot. Each device then retains two coordinates. Pair denotes the lower of two joint readouts. The median of the weaker axis per fit is .8187 or .5280, respectively.}
\label{tab:sensors}\centering\rsmall\setlength{\tabcolsep}{2.5pt}
\begin{tabular*}{\linewidth}{@{\extracolsep{\fill}}lrrrrrrrr@{}}
\toprule
 &\multicolumn{2}{c}{Full slot}&\multicolumn{3}{c}{Speed only}&\multicolumn{3}{c}{Joint sensor}\\
\cmidrule(lr){2-3}\cmidrule(lr){4-6}\cmidrule(l){7-9}
Seed & $v$ & $p$ & $v$ & $p$ & Pair & $v$ & $p$ & Pair\\
\midrule
760 & .9375 & .9875 & .8471 & .9253 & .8469 & .6136 & .5501 & .8489\\
761 & .9577 & .9830 & .8430 & .8671 & .8660 & .6063 & .4586 & .8653\\
762 & .9476 & .9712 & .9534 & $-.0080$ & .1480 & .6936 & .5058 & .9579\\
763 & .9768 & .9841 & .7943 & .9413 & .8312 & .5660 & .5691 & .8311\\
\midrule
Median & .9527 & .9835 & .8451 & .8962 & .8390 & .6100 & .5280 & .8571\\
\bottomrule
\end{tabular*}
\end{table}

For Table~\ref{tab:imglinear} we choose the linear ridge penalty on an 80/80 validation split and refit on all 160 trajectories. The median weaker-axis linear scores are .8183 and .5283 for speed-only and joint sensing. Image-only selection failed in all eight fits across two designs. Rotating the state with a fixed renderer changed all 128 audited $64\times64$ images per split, whereas the equivalent systems in Section~\ref{sec:edits} also transform the sensors.

\begin{table}[!ht]
\caption{\textbf{Linear and quadratic readout of a frozen cyclist slot.} Median $R^2$ over four runs. Each probe receives all listed dimensions, unlike the single axes in Table~\ref{tab:sensors}. The last two rows use the device-guided pair after correction.}
\label{tab:imglinear}\centering\rsmall
\begin{tabular*}{.93\linewidth}{@{\extracolsep{\fill}}lrrrr@{}}
\toprule
&\multicolumn{2}{c}{Linear}&\multicolumn{2}{c}{Quadratic}\\
\cmidrule(lr){2-3}\cmidrule(l){4-5}
Input & Speed & Position & Speed & Position\\
\midrule
Full slot (8) & .8854 & .9518 & .9527 & .9835\\
Principal components (2) & .3001 & .9336 & .3397 & .9449\\
Speed-only device (2) & .8436 & .9058 & .8564 & .9149\\
Joint device (2) & .8442 & .9431 & .8571 & .9522\\
\bottomrule
\end{tabular*}
\end{table}

\clearpage
\subsection{Pong at fixed state}
We sample 32 trajectories (913001--913032), yielding 4,064 adjacent windows. In each pair of renderings one other object disappears from both exposures. The target remains visible. Probes retain their validation assignments. We average over other objects within a trajectory and over trajectories before taking seed medians. The intervention uses the same layer-removal operation as training. Thus the test measures robustness to this specified operation.

\begin{table}[htbp]
\caption{\textbf{Readout when another object disappears.} Each cell gives clean $R^2$ / absolute drift / error under masking. The last two quantities use radians for direction, pixels for position and points for scores. The structured and no-slot encoders each have four fits and masked CITRIS has three. The right score for \np{} has one assigned fit. Its poor clean score limits interpretation of its drift.}
\centering\rsmall
\setlength{\tabcolsep}{2pt}
\begin{tabular*}{\linewidth}{@{\extracolsep{\fill}}lccc@{}}
\toprule
Factor & Structured & \np{} & Masked CITRIS\\
\midrule
Direction & .616 / .191 / .515 & .547 / .324 / .590 & .740 / .338 / .445\\
Ball $x$ & .826 / .727 / 1.620 & .713 / 1.082 / 2.030 & .948 / .618 / .907\\
Ball $y$ & .851 / .841 / 1.904 & .727 / 1.429 / 2.463 & .978 / .657 / .810\\
Left paddle & .981 / .249 / .430 & .901 / .992 / 1.441 & .992 / .240 / .357\\
Right paddle & .983 / .223 / .457 & .917 / .947 / 1.290 & .989 / .240 / .491\\
Left score & .968 / .065 / .126 & \na & .861 / .471 / .535\\
Right score & .971 / .055 / .113 & $-.036$ / .143 / .166 & .065 / .296 / 1.080\\
\bottomrule
\end{tabular*}
\end{table}

\paragraph{Direction from one frame}
The fourth channel encodes a projected point. Together with the ball center it specifies the current direction. On 2,674 fully visible validation windows a local centroid rule applied to the original images yields $R^2=.9996$. Applied to decoder reconstructions the same rule gives medians .4407 for the structured encoder and .3599 for \np{}. This check uses reconstructed pixels and a different readout from Table~\ref{tab:pong}.

\begin{figure}[htbp]
\centering\includegraphics[width=.79\linewidth]{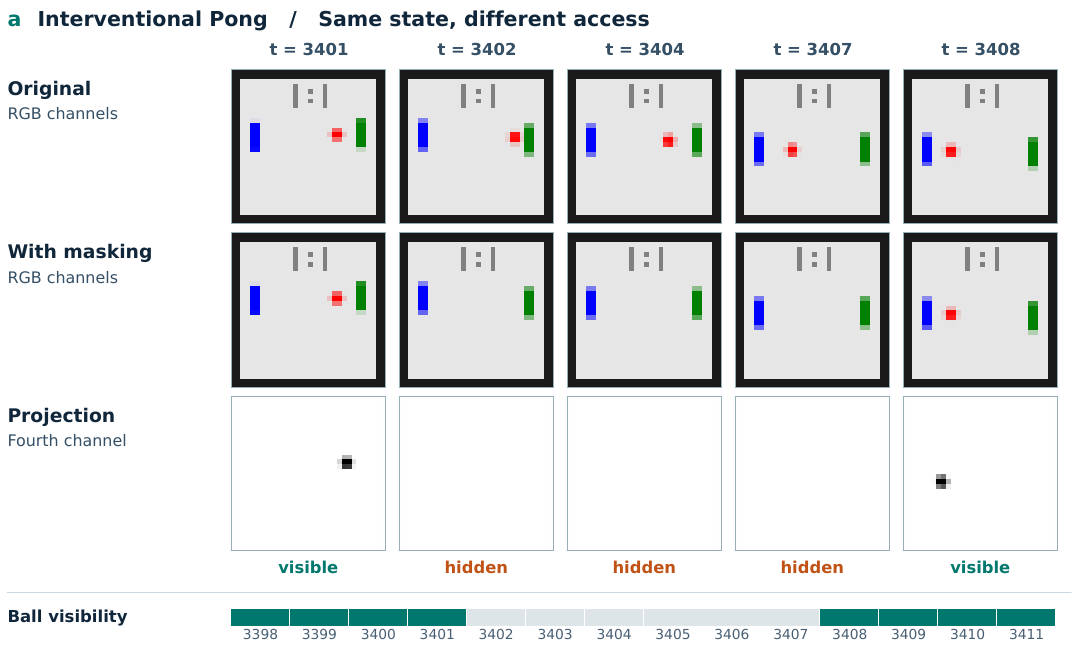}
\caption{\textbf{Interventional Pong.} Masking the ball also removes its projection from the fourth channel. The strip shows the full schedule surrounding the sampled validation frames.}
\end{figure}

\clearpage
\subsection{Pong readout and baseline checks}
The original training sequence has 100,000 frames. Validation and test each have 10,000 frames. Independent object schedules hide each object for 3--10 frames between visible stretches of 14--38 frames. The ball-projection channel is edited together with RGB. The slot widths are 16 for the ball and 4 each for the two paddles and two scores. Ball direction uses the joint $R^2$ of sine and cosine. The two paddle positions are predictable from other simultaneous true object variables at .682 each, so a high outside score can partly reflect real dependencies. A separate clean CITRIS reproduction on the independent evaluation protocol obtained a median aggregate diagonal score of .7213 across four fits, below the reported value of about .99. This aggregate uses a different evaluation protocol from the same-window results in Table~\ref{tab:pong}. The masked fit with seed 761 failed with a singular matrix.

The two additional methods in Table~\ref{tab:pong} start from the same 32-dimensional \np{} features. CITRIS-NF uses five intervention targets and CaRiNG takes sequences of ten codes and returns seven coordinates. All eight fits completed. The two scoring displays lack assigned coordinates under the flow in all four runs even though the full code retains readable scores. For CaRiNG, two of four fits have a ball group and the full-code readout is already low. The resulting comparison depends on the representation, output dimension and supervision available to each method.

\begin{table}[htbp]
\caption{\textbf{Full-code $R^2$ on 2,701 common Pong windows.} Median over four fits, or three for masked CITRIS. Compare with assigned-group results in Table~\ref{tab:pong}. All columns use the same late-frame targets.}
\centering\rsmall
\begin{tabular*}{\linewidth}{@{\extracolsep{\fill}}lrrrrrrr@{}}
\toprule
Method & Direction & Ball $x$ & Ball $y$ & L paddle & R paddle & L score & R score\\
\midrule
Structured & .567 & .881 & .890 & .978 & .981 & .906 & .932\\
\np{} & .551 & .842 & .861 & .979 & .981 & .733 & .806\\
Masked CITRIS & .820 & .941 & .982 & .994 & .994 & .750 & .480\\
\np{} + CITRIS-NF & .584 & .820 & .844 & .979 & .980 & .710 & .791\\
\np{} + CaRiNG & .048 & .145 & .226 & .415 & .417 & $-$.095 & .004\\
\bottomrule
\end{tabular*}
\end{table}

\subsection{Physical coordinates in new MOVi-C scenes}\label{app:movi}
We trained a contour-supervised encoder on 94 three-object Kubric MOVi-C videos \citep{kubric}. The encoder had three 16-dimensional slots. We fit readout probes on 224 fully visible windows from 16 development videos, then evaluated the same assignments and probes on 477 fully visible windows in 32 new three-object videos. The two fits gave designated-slot position $R^2$ of $-.833$ and $-.753$ and velocity $R^2$ of $-1.678$ and $-1.538$. The error exceeded the held-out target variance in all four cases. Even with supervision on contours, the physical readouts failed to transfer to new scenes within this renderer.

\clearpage
\section{Crossing-R measurements and erasures}\label{app:examples}
\begin{figure}[!ht]
\centering
\includegraphics[width=.70\linewidth]{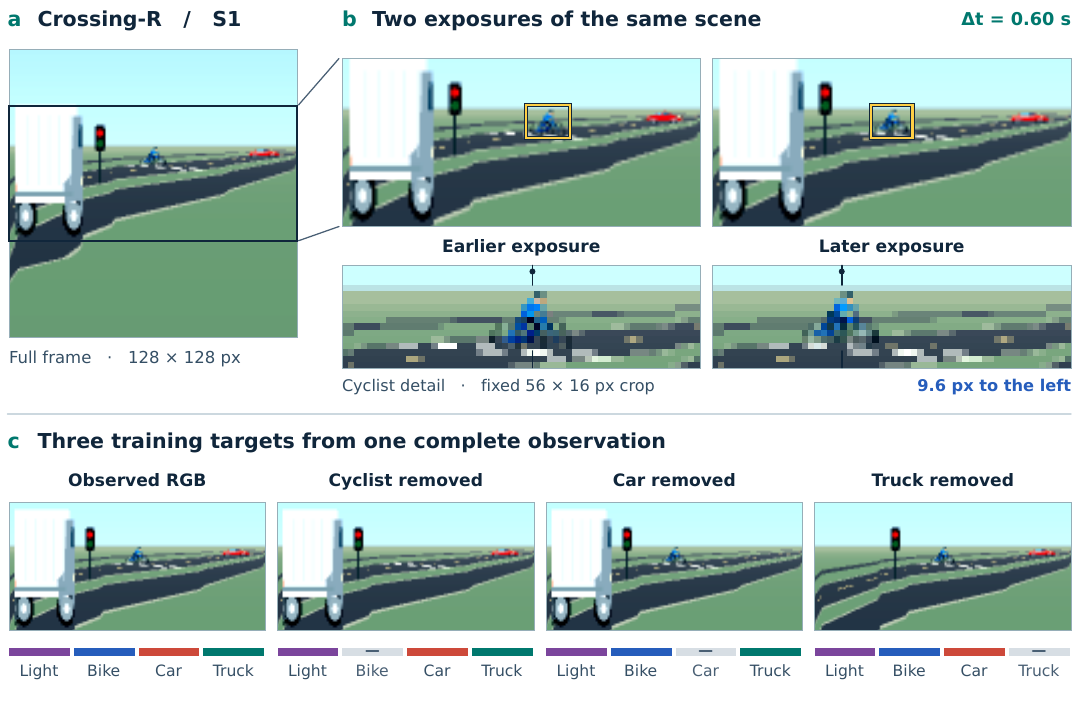}\par\vspace{10pt}
\includegraphics[width=.74\linewidth]{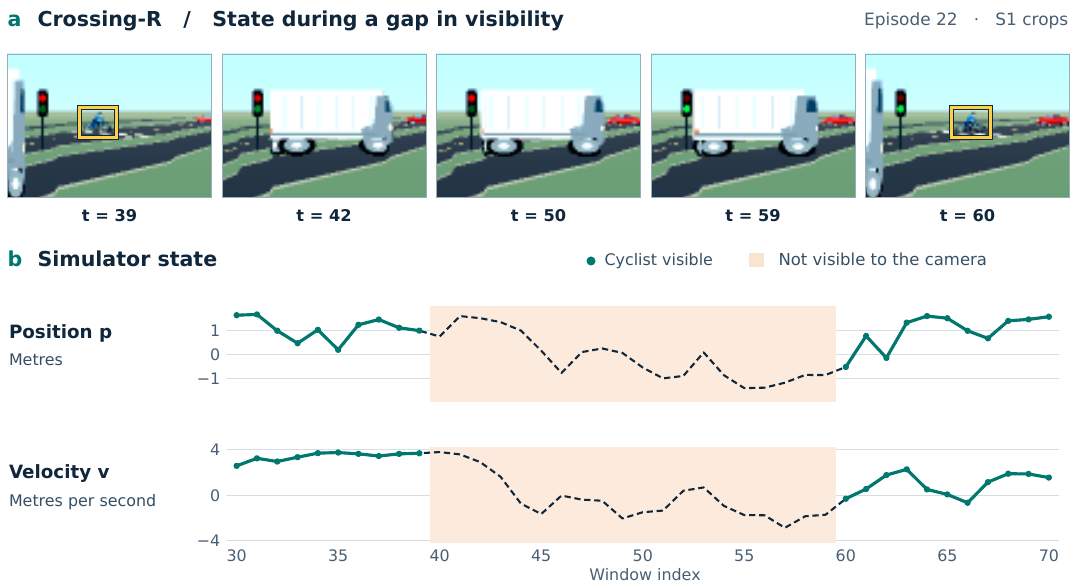}
\caption{\textbf{Paired erasure and a natural gap in the same sequence.} Top, the two exposures at window 39 of Jump validation episode 22 and the three targets constructed by removing one object at a time. Bottom, the same cyclist passes behind the truck. From windows 40 through 59 the camera has no measurement of the cyclist. Dashed lines show the hidden simulator state for evaluation only.}
\label{fig:pair}
\end{figure}

Each regime has 512 training, 160 validation and 160 test trajectories of 100 windows. A fully visible window shows at least 30\% of each object in both exposures. The cyclist, light, oncoming vehicle and truck occupy 8, 4, 8 and 4 dimensions. We dilate masks by two pixels and exclude contact with other objects.

We fit probes on 80 validation trajectories and use the other 80 to assign dimensions to objects (Table~\ref{tab:extra-vision}). Median cyclist group widths (structured / control) are 8 / 8.5 in Jump, 7.5 / 2.5 in Do and 8 / 4.5 in Click.

In Jump both models use 32,495 eligible prediction pairs. In Do and Click the control uses all 50,688 pairs and 51,200 scale windows, while the structured model uses 32,495 pairs and 33,060 scale windows.

\clearpage
\section{Action supervision and external visual tests}\label{app:interfaces}
\subsection{Speed readout with actions or intervention targets}\label{sec:actions}
For Do we give the same 24-dimensional \np{} code to CITRIS-NF with intervention targets for $s,v,p,u,x$ and to non-Gaussian CaRiNG with temporal order. The latter reduces the code to six dimensions. For Click we give BISCUIT-NF the corresponding code and a two-dimensional action. We train the structured reference separately on the same images and compare methods within each regime.

\begin{table}[htbp]
\caption{\textbf{Cyclist speed with different training information.} Assigned and Outside use the common probe rule. Native object pools learned intervention targets or uses the eight designed dimensions. Target $v$ uses the CITRIS speed allocation or the BISCUIT permutation callback on validation data. Dashes denote unavailable scores. BISCUIT-NF uses the three completed fits (Appendix~\ref{app:click}).}
\label{tab:nf}\centering\rsmall\setlength{\tabcolsep}{3.1pt}
\begin{tabular*}{\linewidth}{@{\extracolsep{\fill}}lcccccc@{}}
\toprule
Method & Runs & Full & Assigned & Outside & Native object & Target $v$\\
\midrule
\multicolumn{7}{@{}l}{\emph{Do}}\\
Structured &4/4& .9913 & .9885 & .3622 & .9882 & \na\\
\np{} &4/4& .9881 & .4561 & .8101 & \na & \na\\
\np{} + CITRIS-NF &4/4& .9897 & .9174 & .8567 & .8802 & .2795\\
\np{} + CaRiNG &4/4& .2317 & .0457 (1) & \na & \na & \na\\
\addlinespace[2pt]
\multicolumn{7}{@{}l}{\emph{Click}}\\
Structured &4/4& .9896 & .9854 & .2967 & .9873 & \na\\
\np{} &4/4& .9925 & .8603 & .8590 & \na & \na\\
\np{} + BISCUIT-NF &3/4& .9542 & .7570 & .3138 & \na & .6198\\
\bottomrule
\end{tabular*}
\end{table}

\paragraph{Intervention targets}
In Do (Table~\ref{tab:nf}), CITRIS-NF improves assigned speed over its input in all four fits (median gain $+.3940$). The structured model exceeds CITRIS-NF in three pairs ($+.0711$). The exception is seed 762 (.9159 versus .9278). No CITRIS-NF fit reaches .90 on all five individual targets. For CaRiNG only one fit assigns a cyclist group, and full-code $R^2<.50$ precludes interpreting outside readout.

\paragraph{Click actions}
All four structured fits recover every factor in its designed slot at $R^2\ge .90$. Under common assignment, \np{} has higher median outside scores on all six factors. The structured encoder has higher within-group scores on five, with both encoders exceeding .99 for the truck. All three comparisons with BISCUIT-NF favor the structured model on assigned speed (Table~\ref{tab:clickpaired}). Different training signals preclude isolating the value of clicks relative to visibility.

\paragraph{Checks on baseline implementations}
Direct supervision on the exposures yields speed scores of .991 at 128 pixels and .989 at 64. End-to-end CITRIS at 64 pixels yields a median full-code score of .0881. All four RGB CaRiNG fits became unstable after one update. In the original non-Gaussian setting the port attained .9065 mean correlation versus .9061 for the reference checkpoint. In dense numerical data after 30,450 steps (five fits each), CaRiNG's pair / weaker-axis medians were .5643 / .4607 for speed-only Gaussian and .6013 / .3439 for camera shocks. Adding masks and pairs gave .5521 / .3879 and .5974 / .4149.

Across five original Arm-Voronoi BISCUIT-VAE checkpoints from \citet{tco}, mean within-target $R^2$ was .988722 versus .988789 originally, with identical interaction F1 (.992908). This check covers the VAE evaluation pipeline. Click uses a flow.

\clearpage
\subsection{External visual tests}
\paragraph{Interventional Pong}
We impose artificial hiding on five objects in the $32\times32$ Interventional Pong data of \citet{citris}, including the extra ball-projection channel. The renderer uses simulator state to create paired erasures by suppressing object layers. The learner receives the resulting records without numerical state labels. Our model and \np{} receive adjacent frames. CITRIS-VAE encodes the later frame and has intervention targets during training. All methods predict the same late-frame state on 2,701 fully visible frame pairs. Table~\ref{tab:pong} distinguishes common object assignment from the native allocation. Ball speed magnitude is constant and has no $R^2$.

\begin{table}[htbp]
\caption{\textbf{All seven varying Pong factors on the same test windows.} Median $R^2$. Superscripts give the number of nonempty allocations when smaller than the completed runs $n$. CITRIS-VAE shares an untargeted group for the scores. The flow has no dedicated score targets. Clean denotes training without artificial hiding.}
\label{tab:pong}\centering\rsmall
\setlength{\tabcolsep}{2.2pt}
\begin{tabular*}{\linewidth}{@{\extracolsep{\fill}}lcrrrrrrr@{}}
\toprule
& & \multicolumn{3}{c}{Ball} & \multicolumn{2}{c}{Paddles} & \multicolumn{2}{c}{Scores}\\
\cmidrule(lr){3-5}\cmidrule(lr){6-7}\cmidrule(l){8-9}
Method & $n$ & Dir. & $x$ & $y$ & Left & Right & Left & Right\\
\midrule
\multicolumn{9}{@{}l}{\emph{Common assignment from validation probes}}\\
Structured &4& .629 & .832 & .859 & .984 & .983 & .963 & .977\\
\np{} &4& .569 & .706 & .727 & .901 & .920 & \na & $-.017^{1}$\\
CITRIS, masked &3& .766 & .948 & .979 & .993 & .990 & .835 & .099\\
\np{} + CITRIS-NF &4& .476 & .695 & .707 & .858 & .882 & \na & \na\\
\np{} + CaRiNG &4& $.010^{2}$ & $.037^{2}$ & $.044^{2}$ & .249 & $.338^{2}$ & \na & $.027^{1}$\\
CITRIS, clean &4& .951 & .994 & .994 & .996 & .995 & $.910^{3}$ & $.876^{2}$\\
\addlinespace[3pt]
\multicolumn{9}{@{}l}{\emph{Designed slots or native learned allocations}}\\
Structured &4& .621 & .771 & .756 & .994 & .989 & .948 & .948\\
CITRIS, masked &3& $.517^{1}$ & $.947^{2}$ & .985 & $.994^{2}$ & .992 & .791 & .597\\
\np{} + CITRIS-NF &4& .099 & .495 & .466 & .562 & .752 & \na & \na\\
CITRIS, clean &4& .474 & .995 & .997 & .849 & $.846^{2}$ & .357 & .559\\
\bottomrule
\end{tabular*}
\end{table}

The two paddle positions and two scores all exceed .90 in the designed slots in 4/4 runs. No run reaches this criterion for all seven factors. Under the common assignment the structured model improves over \np{} for ball direction and both paddles in every paired run. Masked CITRIS has higher medians for ball location and direction and lower medians for both scores. One masked CITRIS run fails numerically. These results support partial object grouping. Appendix~\ref{app:updates} details the frozen-code comparisons and the projection channel.

On a separate set of 32 trajectories we keep the target visible and hide another object at the same physical state. The assigned left and right paddle readouts drift by .249 and .223 pixels, versus .992 and .947 for \np{}. Both comparisons favor the structured model in all four pairs. The training control in Figure~\ref{fig:correspond} uses different trajectories.

\paragraph{Physical readout across scenes}
Appendix~\ref{app:movi} reports a separate test on rendered multi-object scenes. Position and velocity readouts trained on Kubric MOVi-C development clips failed to generalize to new three-object scenes in both runs. This comparison probes a fixed representation, without a tracker or test-time identity corrections.

\clearpage
\section{Precision of the paired comparisons}\label{app:precision}
\begingroup\small
We report median scores and compute paired changes within each seed or world before aggregation. The median change can differ from the difference of medians.

\begin{table}[!ht]
\caption{\textbf{Numerical comparisons.} A run passes if $\joint\ge .95$ and $\weaker\ge .90$. In the top panel all runs met the pair threshold before and after selection. Intervals use the paired bootstrap.}
\centering\small\setlength{\tabcolsep}{3pt}\renewcommand{\arraystretch}{1.03}
\label{tab:extra-num}
\begin{tabular*}{\linewidth}{@{\extracolsep{\fill}}llll@{}}
\toprule
\multicolumn{4}{@{}l}{\emph{Frozen basis selection, raw $\to$ selected, ten seeds}}\\
Condition & Weaker axis & Runs passing & Mean gain [95\% interval]\\
Camera, shocks & $.5413\to .9752$ & $0/10\to 10/10$ & $.3890\ [ .2655,.5106 ]$\\
Speed only, Gaussian & $.8745\to .9797$ & $0/10\to 10/10$ & $.1058\ [ .0994,.1124 ]$\\
\midrule
\multicolumn{4}{@{}l}{\emph{Dense Gaussian settings, original $\to$ directly rotated labels, ten seeds}}\\
Condition & Pair & \multicolumn{2}{l}{Weaker axis}\\
Camera & $.9801\to .9722$ & \multicolumn{2}{l}{$.4654\to .9110$}\\
Joint sensor & $.9852\to .9793$ & \multicolumn{2}{l}{$.3615\to .9637$}\\
\midrule
\multicolumn{4}{@{}l}{\emph{Two variables, original $\to$ equivalent rotation, ten paired runs}}\\
Method & Pair & \multicolumn{2}{l}{Weaker axis ($\mathrm{median}\,|\Delta W|$)}\\
Simultaneous views & $.8653\to .8640$ & \multicolumn{2}{l}{$.5066\to .5975\quad(.2913)$}\\
Sparse code & $.8811\to .8835$ & \multicolumn{2}{l}{$.8192\to .5037\quad(.3155)$}\\
Structured & $.9744\to .9769$ & \multicolumn{2}{l}{$.6044\to .9439\quad(.3396)$}\\
\midrule
\multicolumn{4}{@{}l}{\emph{Five new worlds, raw $\to$ selected, two initializations per world}}\\
Condition (selected pair) & Weaker axis & \multicolumn{2}{l}{Speed edit spillover}\\
Camera, shocks (.9850) & $.7428\to .9800$ & \multicolumn{2}{l}{$.3836\to .0423$}\\
Speed only, Gaussian (.9865) & $.8806\to .9857$ & \multicolumn{2}{l}{$.5445\to .0617$}\\
Joint sensor, Gaussian (.9911) & $.6590\to .8538$ & \multicolumn{2}{l}{$.4301\to .3126$}\\
\bottomrule
\end{tabular*}
\end{table}
In the last row, the equivalent rotation changes the selected pair and weaker axis to .9832 and .6289. The median held-out directional gains per transition are .11234 with camera shocks and .00020 with the joint Gaussian sensor. Tables~\ref{tab:fullbaseline} and~\ref{tab:axesdense} cover the dense baselines.

\begin{table}[!ht]
\caption{\textbf{Crossing-R.} The upper panel gives structured / control scores, then the median paired difference in the assigned cyclist group. The lower panel compares the three training objectives on a separate Jump holdout. Each panel uses four seeds.}
\centering\small\setlength{\tabcolsep}{3pt}\renewcommand{\arraystretch}{1.02}
\label{tab:extra-vision}
\begin{tabular*}{\linewidth}{@{\extracolsep{\fill}}llllr@{}}
\toprule
Regime & Full speed & Within & Outside & Paired gain\\
Jump & .9558 / .9531 & .9600 / .8254 & .2919 / .7317 & +.1376\\
Do & .9913 / .9881 & .9885 / .4561 & .3622 / .8101 & +.5324\\
Click & .9896 / .9925 & .9854 / .8603 & .2967 / .8590 & +.1251\\
\midrule
Objective & Full speed & Within & Outside & Full light\\
\np{} & .9568 & .8305 & .7470 & .9331\\
Erasure & .9598 & .9637 & .3151 & .9585\\
Region & .9736 & .9770 & .2595 & $-.1822$\\
\bottomrule
\end{tabular*}
\end{table}
After subtracting the full-code gain within each seed, the three paired gains are .1352, .5275 and .1284. Selecting eight dimensions by speed on validation gives .9859 / .7272 in Do and .9872 / .9336 in Click. In the lower panel, the median paired speed difference between erasure and region supervision is $-.0133$ against a prespecified gain of $.05$. Assigned light readouts are .2849 for \np{} (two nonempty groups), .9367 for erasure (four) and undefined for region supervision (zero). Designed light scores are .9475 for erasure and $-.0011$ for region supervision. Fully visible and occluded windows occupy disjoint four-pixel bins of truck position, so we cannot compare them at a fixed truck position.
\endgroup

\clearpage\section{Choosing coordinates in a frozen representation}\label{app:axescontrols}
We vary the source of variation used to estimate an axis, the set of coordinates that may mix and the objective used to select a basis. These diagnostics reuse the encoders, trajectories and probe splits of the original comparisons.

\paragraph{Transformations}
We fit each transformation on complete training transitions, using either the current code $y_t$ or its one-step residual $r_t$, and apply the fitted linear map to the \emph{state}. Whitening uses the symmetric inverse square root of the residual covariance. The random control rotates this whitened code by a fixed random angle. PCA uses state covariance. The two ordered regressions subtract $\widehat{\cov}(x_2,x_1)y_1/\widehat{\Var}(x_1)$ from $y_2$, using centered states or residuals for $x$. Only the speed-only sensor licenses the order $v$ then $p$. In that case the method uses residual OLS, even with shocks. Otherwise it uses the Student contrast on whitened residuals.

We run parallel FastICA \citep{fastica} with the log-cosh contrast, symmetric sample whitening performed externally, a tolerance of $10^{-5}$ and at most 1,000 iterations. The random seed is 917001 plus the encoder initialization. We retain final iterates without restarts. ICA within the pair is unordered, including when the sensor supplies an order.

\subsection{A fixed two-variable system}
For each fit, validation assigns two axes one-to-one to speed and position. We report the lower of the two quadratic-probe scores using individual axes ($W=\weaker$) or using both coordinates for each readout ($G=\joint$). A pass requires $W\geq .90$ and $G\geq .95$ on the same unit. The joint Gaussian columns rescore identical fits against two sets of labels.

\begin{table}[!ht]
\caption{\textbf{Two variables, ten initializations per condition.} Entries give median $W$ with the number of passes in parentheses. Median $G$ agrees to three decimals across all rows. Data realization 742061 is fixed for seeds 602610--602619.}
\label{tab:fixedaxes}\centering\footnotesize\setlength{\tabcolsep}{2pt}\renewcommand{\arraystretch}{1.13}
\begin{tabular*}{\linewidth}{@{\extracolsep{\fill}}lrrrrrr@{}}
\toprule
&\multicolumn{2}{c}{Camera}&\multicolumn{2}{c}{Speed-only sensor}&\multicolumn{2}{c}{Joint sensor, Gaussian}\\
\cmidrule(lr){2-3}\cmidrule(lr){4-5}\cmidrule(l){6-7}
Transformation & Gaussian & Shocks & Gaussian & Shocks & Original & $45^\circ$\\
\midrule
Raw & .7418 (1) & .7824 (2) & .7890 (0) & .7908 (0) & .7143 (0) & .6513 (3) \\
Whitened & .9350 (6) & .9327 (6) & .9091 (7) & .8993 (5) & .7560 (1) & .8104 (3) \\
Random rotation & .6982 (2) & .7069 (2) & .9222 (6) & .9162 (6) & .8381 (5) & .7608 (3) \\
State PCA & .5545 (0) & .5347 (0) & .5046 (0) & .5028 (0) & .5593 (0) & .9057 (7) \\
State OLS & .6139 (0) & .7169 (0) & .8530 (0) & .8423 (0) & .6113 (1) & .8648 (4) \\
Residual OLS & .8165 (3) & .8447 (4) & .9859 (10) & .9818 (10) & .6700 (2) & .8961 (5) \\
State Student & .8950 (1) & .9053 (7) & .8109 (1) & .8732 (1) & .8897 (0) & .5835 (0) \\
State ICA & .4530 (0) & .8982 (5) & .6572 (0) & .8557 (3) & .4625 (1) & .9311 (9) \\
Residual ICA & .4894 (1) & .9760 (10) & .5674 (0) & .9831 (10) & .7668 (0) & .8501 (0) \\
Registered & .9410 (7) & .9781 (10) & .9859 (10) & .9818 (10) & .6044 (0) & .9439 (10) \\
\midrule
Pair score $G$ & .988 & .979 & .988 & .984 & .974 & .977 \\
\bottomrule
\end{tabular*}
\end{table}

With camera shocks, residual ICA and the registered rule both pass ten times. The median paired advantage of the registered rule in $W$ is .0010 (range .0003 to .0026). Under joint Gaussian sensing, its median paired difference from residual ICA changes from $-.1555$ to $+.0961$ when the evaluation axes rotate. The ordering reverses in all ten fits. An axis score can thus reward a choice of coordinates even when the records admit other choices.

\clearpage
\subsection{Five observation mixtures and targeted edits}
Worlds 731201--731205 vary sensor mixtures and trajectories at fixed topology. We average two fits per world, then report medians of scores and within-world differences. At complete anchors, $S_j$ measures immediate spillover of a calibrated edit of $j$ as the joint RMS change of other factors divided by the RMS change of $j$. Full residual ICA rematches all six coordinates before scoring the pair.

\begin{table}[!ht]
\caption{\textbf{Reading and editing the same frozen representations.} $k$ counts worlds passing both thresholds. The lower panel compares joint Gaussian labels before and after rotation in standardized innovation units.}
\label{tab:mixtureaxes}\centering\footnotesize\setlength{\tabcolsep}{1.5pt}\renewcommand{\arraystretch}{1.07}
\begin{tabular*}{\linewidth}{@{\extracolsep{\fill}}lrrrrrrrrrr@{}}
\toprule
&\multicolumn{5}{c}{Camera, shocks}&\multicolumn{5}{c}{Speed-only sensor, Gaussian}\\
\cmidrule(lr){2-6}\cmidrule(l){7-11}
Transformation & $W$ & $G$ & $S_v$ & $S_p$ & $k$ & $W$ & $G$ & $S_v$ & $S_p$ & $k$ \\
\midrule
Raw & .7428 & .9850 & .3836 & .4536 & 0 & .8806 & .9865 & .5445 & .0606 & 0 \\
Whitened & .8565 & .9850 & .1825 & .2936 & 2 & .9289 & .9865 & .2110 & .2740 & 4 \\
Random rotation & .9008 & .9850 & .1815 & .3730 & 3 & .7693 & .9865 & .3295 & .4002 & 1 \\
State PCA & .3815 & .9850 & .3610 & .7789 & 0 & .3992 & .9865 & .8449 & .5665 & 0 \\
State OLS & .6690 & .9850 & .3727 & .3631 & 0 & .7474 & .9865 & .5249 & .0606 & 0 \\
Residual OLS & .7725 & .9850 & .2217 & .4509 & 2 & .9857 & .9865 & .0617 & .0606 & 5 \\
State Student & .8241 & .9850 & .2592 & .3867 & 0 & .5674 & .9865 & .4569 & .4278 & 0 \\
State ICA & .8173 & .9850 & .2648 & .3759 & 0 & .5503 & .9865 & .4408 & .4482 & 0 \\
Residual ICA & .9805 & .9850 & .0459 & .0581 & 5 & .9850 & .9865 & .0772 & .0763 & 4 \\
Full residual ICA & .7671 & .8008 & .0326 & .8969 & 0 & .6344 & .8064 & .5403 & 1.5528 & 0 \\
Registered & .9800 & .9850 & .0423 & .0510 & 5 & .9857 & .9865 & .0617 & .0606 & 5 \\
\midrule
&\multicolumn{5}{c}{Joint sensor, original}&\multicolumn{5}{c}{Joint sensor, $45^\circ$}\\
\cmidrule(lr){2-6}\cmidrule(l){7-11}
Transformation & $W$ & $G$ & $S_v$ & $S_p$ & $k$ & $W$ & $G$ & $S_v$ & $S_p$ & $k$ \\
\midrule
Raw & .6590 & .9911 & .4301 & .5021 & 0 & .6904 & .9832 & .6497 & .3564 & 0 \\
Whitened & .7443 & .9911 & .4024 & .4929 & 1 & .5952 & .9832 & .4417 & .5126 & 0 \\
Random rotation & .7042 & .9911 & .3719 & .4699 & 1 & .6025 & .9832 & .4075 & .4741 & 0 \\
State PCA & .3028 & .9911 & .7379 & .9079 & 0 & .9542 & .9832 & .0998 & .1197 & 5 \\
State OLS & .5622 & .9911 & .4301 & .5851 & 0 & .7668 & .9832 & .6497 & .2862 & 0 \\
Residual OLS & .8005 & .9911 & .4008 & .4911 & 0 & .6565 & .9832 & .3515 & .4355 & 0 \\
State Student & .4589 & .9911 & .5128 & .4727 & 0 & .9055 & .9832 & .3815 & .1772 & 3 \\
State ICA & .3653 & .9911 & .6888 & .7571 & 0 & .9436 & .9832 & .2234 & .1172 & 3 \\
Residual ICA & .9035 & .9911 & .2683 & .3165 & 3 & .5890 & .9832 & .5218 & .6132 & 0 \\
Full residual ICA & .5738 & .8105 & .7095 & .8788 & 0 & .4813 & .6697 & .8052 & .9676 & 0 \\
Registered & .8538 & .9911 & .3126 & .3738 & 0 & .6289 & .9832 & .4550 & .5630 & 0 \\
\bottomrule
\end{tabular*}
\end{table}

\paragraph{Holding the objective fixed}
With shocks, restricting residual ICA to the pair raises $W$ in every world (median paired gain .2134, range .0588 to .3072). Full residual ICA reads speed well (.9816) with low edit spillover (.0326), yet reads position less accurately (.7671) with substantial spillover (.8969).

\paragraph{Holding the pair fixed}
The median paired difference in $W$ (registered minus residual ICA) is $-.00004$ for shocks (positive in two worlds, range $-.00050$ to $+.00142$) and $+.00084$ for the speed sensor (positive in five). Median paired changes in $S_v$ are $-.0021$ and $-.0098$, respectively. In the shock setting, both objectives produce accurate axes when applied to residuals within the pair.

\clearpage
\subsection{Unrestricted transformations on synthetic benchmarks}\label{app:unrestricted}
We use the original trajectories of Appendix~\ref{app:transfer}. In contrast with the within-pair test on fresh trajectories (Appendix~\ref{app:within}), every transformation here can mix all four Voronoi coordinates. We fit an affine predictor on complete training transitions of the frozen code. The wrong-time control cycles predecessors across trajectories at fixed time and access pattern, keeping arrival actions in place. We average clean test $R^2$ over matched axes, then average two fits per system before taking medians over systems 42--46. NG and DMS use five fits of one system each.

\begin{table}[!ht]
\caption{\textbf{Mean matched single-axis $R^2$ after unrestricted transformations.} White denotes residual whitening. Dashes indicate unevaluated variants. Failure counts give unconverged state and residual ICA fits, respectively, each out of ten for Voronoi and Arm or five for NG and DMS.}
\label{tab:externalaxes}\centering\footnotesize\setlength{\tabcolsep}{1.75pt}\renewcommand{\arraystretch}{1.07}
\begin{tabular*}{\linewidth}{@{\extracolsep{\fill}}lrrrrrrrr@{}}
\toprule
&&&\multicolumn{3}{c}{Student}&\multicolumn{2}{c}{FastICA}&\\
\cmidrule(lr){4-6}\cmidrule(lr){7-8}
Training condition & Raw & White & State & Wrong & Adjacent & State & Residual & Failures\\
\midrule
\multicolumn{9}{@{}l}{\textit{CITRIS--Voronoi, four factors}}\\
Joint, count & .5132 & .5268 & .5396 & .5315 & .5236 & .4990 & .5223 & 1, 0 \\
Joint, IDs & .8684 & .8658 & .5972 & .5937 & .8374 & .6627 & .8114 & 2, 1 \\
Joint, shifted & .7945 & .7939 & .6062 & .6017 & .8642 & .6339 & .7991 & 2, 1 \\
Split, count & .5247 & .5657 & .5454 & .5516 & .5993 & .5174 & .5341 & 2, 0 \\
Split, IDs & .9842 & .9731 & .5749 & .5764 & .7689 & .6621 & .8190 & 2, 1 \\
Split, shifted & .9842 & .9738 & .5812 & .5825 & .8076 & .6364 & .7938 & 1, 0 \\
\midrule
\multicolumn{9}{@{}l}{\textit{Arm-Voronoi, six factors}}\\
Time, count & .3197 & .3794 & .3983 & .4000 & .4350 & .3855 & .4597 & 7, 5 \\
Time, IDs & .8959 & .8749 & .6059 & .6066 & .5739 & .5872 & .5812 & 4, 5 \\
Action, count & .3182 & .3802 & .3895 & .4010 & .4534 & .4013 & .4273 & 7, 6 \\
Action, IDs & .8967 & .8695 & .6044 & .6042 & .5626 & .5709 & .5943 & 6, 5 \\
Action, shifted & .9337 & .9166 & .6381 & .6252 & .5532 & .5279 & .5805 & 6, 6 \\
\midrule
\multicolumn{9}{@{}l}{\textit{CaRiNG NG, three factors}}\\
Reconstruction & .5462 & .5607 & \na & \na & .5858 & .8095 & .5877 & 2, 0 \\
With prediction & .6160 & .5629 & \na & \na & .5038 & .6762 & .5034 & 4, 0 \\
Paired, count & .5739 & .4819 & \na & \na & .5040 & .5513 & .5005 & 0, 0 \\
Paired, IDs & .8290 & .7659 & \na & \na & .5018 & .5579 & .5404 & 1, 0 \\
\midrule
\multicolumn{9}{@{}l}{\textit{DMS, ten factors}}\\
Reconstruction & .2822 & \na & \na & \na & \na & .4719 & .3130 & 4, 0 \\
With prediction & .2210 & \na & \na & \na & \na & .4167 & .3118 & 2, 0 \\
\bottomrule
\end{tabular*}
\end{table}

We compared Student rotations post hoc in Voronoi with correct IDs. Under joint visibility, using true predecessors improved matched $R^2$ over the wrong-time control in all five systems (median paired gain $+.2019$). Only two improved over the raw coordinates (median change $-.0235$). Under split visibility, all five improved over the wrong-time control ($+.2070$), yet all five scored below the raw axes ($-.2161$).

With correct IDs, both residual methods reduced readout in every action-conditioned Arm system and every NG fit. Residual ICA also reduced scores in all five split Voronoi systems. Its median paired losses were .1634 for split Voronoi, .3126 for Arm and .2438 for NG. On DMS with prediction, residual ICA improved all five fits (median gain .0589).

\paragraph{Convergence}
ICA failed to converge in 85 of 470 fits (two variables 0/100, five mixtures 2/90, Voronoi 13/120, Arm 57/100, NG 7/40, DMS 6/20). We count each fit once across label rotations. The high failure rate on Arm limits interpretation.

\end{document}